# Graph Descriptors and Scaling Laws for Electrospun Nanofibrous Membranes

Dickson Owuor[1,2,3,4], Isaac Beas[5], Basadi Ncube[5], Stephanus H. Coetzee[5], Samuel Chigome[5, *], and Nicholas Kotov[1,2,3, *]

[1] Center of Complex Particle Systems (COMPASS), University of Michigan, Ann Arbor, Michigan 48109 USA.
[2] Biointerfaces Institute, University of Michigan, Ann Arbor, Michigan 48109, USA.
[3] Department of Chemical Engineering, University of Michigan, Ann Arbor, Michigan 48109, USA
[4] Strathmore University, School of Computing and Engineering Sciences (SCES), Madaraka Estate, Nairobi, Kenya.
[5] Nanomaterials Division, Department of Natural Resources and Materials, Botswana Institute for Technology Research and Innovation, Machel Drive, Gaborone, Botswana.

## Abstract

Electrospun membranes composed of nanoscale fibers exhibit a large surface area, tunable porosity, and high mechanical strength, making them attractive for a diverse range of applications. The structural pattern of electrospun membranes is essential for their properties, but it is seemingly impossible to quantify and predict. The description of membrane organization is fundamentally challenging due to the large amount of disorder generated during electrodynamic fibrillation of polymer solutions, which renders previously used approaches, predominantly relying on capturing structural periodicity, inapplicable. This study demonstrates a validated methodology for quantitatively differentiating the structural organization of electrospun membranes via GT scaling laws. We investigated four membrane types: polyacrylonitrile (PAN), PAN/coal graphene oxide (CGO), carbonized PAN, and carbonized PAN/CGO. We applied graph theory (GT) to analyze the two-dimensional organization of nanofibers visualized by scanning electron microscopy (SEM). GT structural descriptors/parameters were extracted from SEM images using the *StructuralGT* 2.0 software package. It was found that a simple set of GT parameters cannot differentiate them giving an identical set for all tested samples, including carbonized and non-carbonized membranes. However, the structural patterns of all four membranes can be distinguished via scaling laws, i.e., the dependences of GT parameters on progressively increasing SEM image areas. Similar conclusions also emerge from the Topological Data Analysis of membrane structural characteristics via persistent homology. By fitting the scaling behavior to multiple statistical models, we established that the stretched power-law for centrality measures is foundational to the structural patterns of electrospun membranes. This work establishes a precedent for the quantitative description of membranes with correlated disorder that can be applied to other network-like materials.

# Introduction

Electrospun nanofibrous membranes (ENMs) are a versatile class of materials renowned for their exceptional versatility, tunable porosity, and straightforward manufacturing process. Many of them also exhibit a high surface-area-to-volume ratio, mechanical strength, and solvent flux, making ENMs central in addressing pressing needs of humanity, including clean water and air [1–3]. Functionalized ENMs with a network structure resembling biological tissues, also enable rapid wound healing[4,5] and drug delivery[6]. Following carbonization, ENMs from insulating polymers become suitable for transporting charge and serving as electrodes in various devices. These ENMs whose conductivity depends both on the material and the connectivity of nanofibers, are implemented in high-capacity energy storage [1–11], supercapacitors, and fuel cells[7–9].

One of the key problems in ENMs is their complex structural optimization[10–18] that is difficult to predict due to the stochasticity and instability of the electrodynamic flow of polymer solutions. The stochastic placement of the nanofibers and morphological heterogeneity are central architectural limitations for the design-to-function mapping and functional reproducibility of ENMs[13,15–18]. This problem is fundamentally difficult due to the complex, seemingly random organization of the nanofiber mats. The mesoscale patterns produced by intersecting nanofibers in the process of electrospinning combine both order and disorder, with structural stochasticity originating from whipping instability of the charged viscoelastic streams[19,20] moderated by the regularity of the nanofiber diameter and characteristic oscillatory motions of the nanofiber during the deposition [21]. Although the hidden structural ‘rules’ of electrospun membranes can be visually recognized in different ENMs, pinpointing them using traditional order parameters developed predominantly for perfectly organized crystalline lattices is not possible.

Note that this problem is not singular to ENMs but is also found in many materials. The non-random disorder is characteristic of many nanostructured tissues, such as cartilage[22–24], pericellular matrix[25], extracellular matrix[26], skin dermis[27], joint ligaments[28],glomerular[29] and basement membranes[30]. The fact that their organizational patterns were optimized over millions of years of evolution indicates that the clear functional advantages of such organization and the generality of the membrane design with complex organization are associated with non-random disorder.

To address these challenges, we utilize Graph Theory (GT) implementing topological graph descriptors to capture both order and disorder in complex materials[31]. The goals of this manuscript are: (**1**) to develop the methodology for structural description of complex materials using ENM as a nearly perfect example of highly functional materials with non-random disorder, and (**2**) to find appropriate GT descriptors that aid in the accurate capturing of differences and similarities in the organization of different membranes. We also expect that this knowledge will help the engineering of membranes. Specifically, we aim to establish foundational methods for applying GT to accurately describe the microstructural organization of ENMs across multiple spatial scales. We also want to highlight the fact that the focus of the manuscript is understanding the structure of the membranes and methods for their adequate description, while the graph-property relationships for EMNs will be the subsequent effort. The necessity of this point and for such delineation is that description of properties becomes more difficult and tenuous if the methodology to describe the organization of fibrils in the EMNs has not been properly established.

We found that classical GT parameters/descriptors[32] derived from widely accessible scanning electron microscopy (SEM) images, may provide useful insights into membrane connectivity, consistent with prior studies on complex materials[33,34]. However, they can hardly distinguish the ENM made from a polymer and its composite. The structural effects of ENM carbonization, which are expected to alter the structural patterns, cannot be quantified by the classical GT descriptors even when taken collectively. Therefore, we propose a GT-based framework based on the identification of scaling behavior in graph features.

This approach begins with multi-scale image segmentation, where we extract image kernels (i.e., square patches of the larger SEM images. The kernels vary in size and are randomly sampled over the entire image. Statistical analysis of the gradually increasing square patches cut from the larger image allows the analysis of graph metrics with respect to the size of the kernel. Each patch is then skeletonized and modeled as a graph (which we refer to as a mini-graph) using the *StructuralGT* software[32], representing the fiber network as interconnected nodes and edges. This process allows us to probe the membrane architecture at multiple physical scales without altering the original image resolution. We computed a suite of GT descriptors for each mini-graph and examined how these properties vary with the number of nodes in the graph (for more details, see section Scaling Law Methodology in *Experimental and Computational Methods*). The resulting trends clearly distinguish between pristine and composite membranes, as well as between carbonized and non-carbonized ENMs.

The identification of scaling laws provides scientists and engineers with a new tool for morphological analysis. We also found that several GT descriptors exhibit scaling behaviors following *Stretched Power-Law*. Observing such dependencies in ENMs reveals the presence of hierarchical organization and scale-free connectivity—key hallmarks of self-organized systems, which are consistent with their preparative process. The power law behavior also indicates that a few highly connected nodes dominate mechanical or transport networks, controlling the propagation of stress, ion diffusion, or failure dynamics, which simplifies their subsequent design. The deviation from the simple *Power Law* reflects finite-size or energetic constraints in real materials, balancing robustness, and efficiency, much like in biological tissues.

# Results and Discussions

## Model Membranes

The common precursor for ENMs with multiple functionalities is polyacrylonitrile (PAN)[35]. These polymers can be used to prepare high-strength, surface-modified, and conductive carbonized membranes, which motivated us to utilize them in this pilot study. Specifically, we investigate the fiber network structures of four types of ENMs[36]—PAN, PAN doped with coal-derived graphene oxide (CGO) (PAN/CGO), carbonized PAN, and carbonized PAN/CGO—through the lens of graph theory (GT)[32]. Note that GT predominantly refers to area of discrete mathematics establishing structural relationships within sets of nodes and edges, while network science[37,38] applies these mathematical principles to analyze and model complex systems like social, biological, or financial networks and some physical complex systems.

The SEM images of these membranes are given in **Figure 1** and **Figure S2** in Supplementary Information. Overall, the electrospinning process produces nanofibers with relatively rough surface. Exposure to high temperatures results in the loss of outer fiber layers through thermal decomposition and volatilization leading to smoother fiber surfaces and reduced fiber diameters **(Figure 1b** and **Figure 1d)**. Importantly, the interconnected nanofiber network remains preserved despite these morphological changes. One might hypothesize that graphitization maintains the overall network architecture, which can be tested using organization using GT and persistent homology analyses.

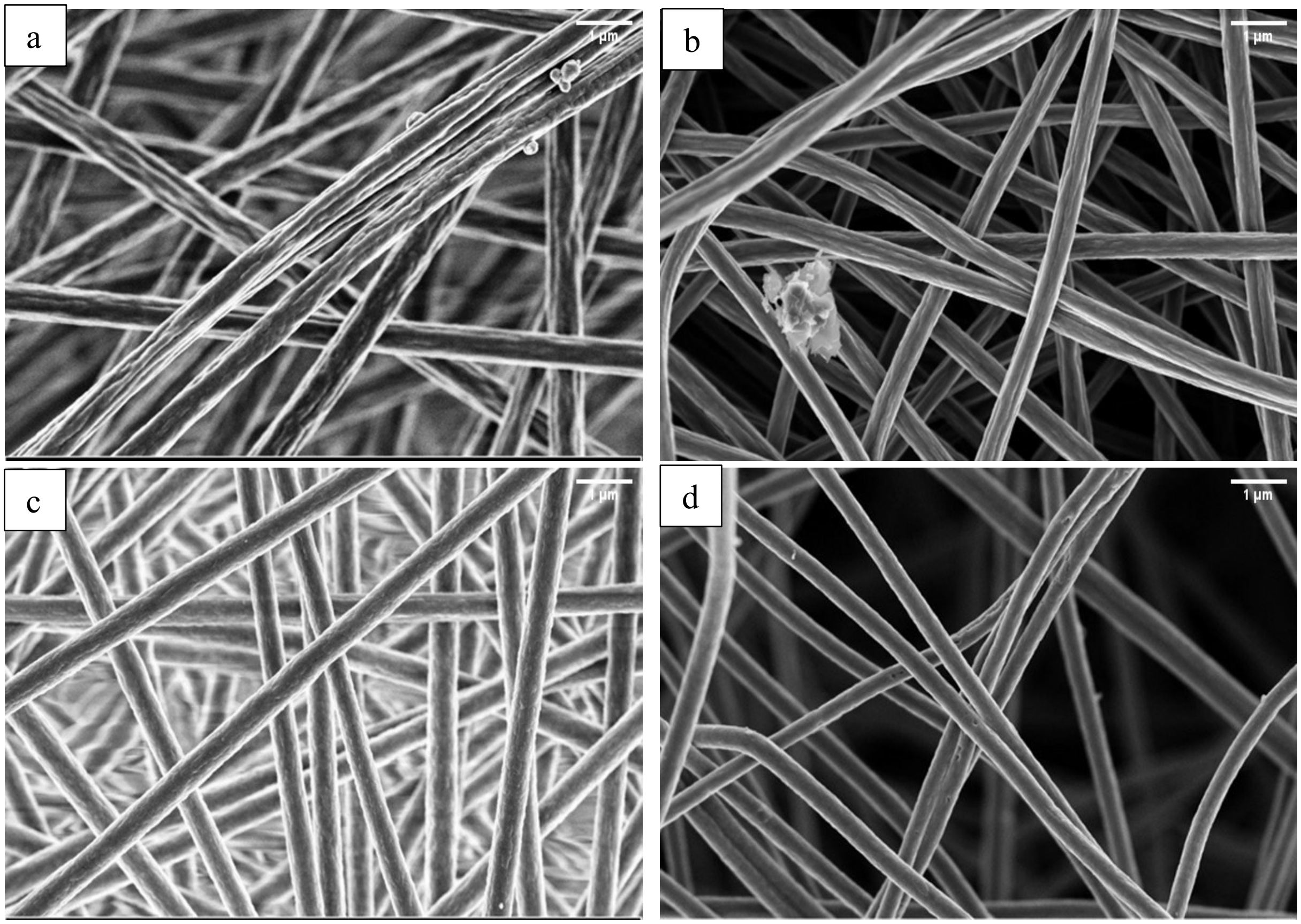

***Figure 1.*** *SEM images of electrospun nanofiber membranes (each with a scale bar width of $1\mu m$): (a) PAN/CGO fibers at 10k scale, (b) Carbonized PAN/CGO fibers at 10k scale, (c) PAN fibers at 10k scale, (d) Carbonized PAN fibers at 10k scale.*

The physical and chemical transformations that occur during carbonization may be well understood at the molecular scale[39] but not at the scale of the overall structure. As a result, predicting the most effective way to enhance the performance of ENMs for specific applications stays challenging. This underscores the value of GT analysis, which offers a rare possibility to deepen our understanding of well-studied materials for which relationships between the nanoscale structure and macroscale function remain predominantly empirical.

## GT Description of Membranes

Within the GT framework, ENMs are described as a set of nodes (aka vertices) and edges (aka links) corresponding to the intersections of the nanofibers and linear segments interconnecting them, respectively, which follows the $K_2$-formalism assigning randomly sized rods and fibers to universal representation by fully connected $K_2$ graphs[40]. In addition to the classical GT descriptors that we used in the past for structural description of nanofibers[32–34,41], we also calculate their variations in relation to the size of the network, specifically the total number of nodes in the graph representing a particular type of membrane. The scaling behavior of the GT parameters are extracted from high-resolution SEM images that are segmented into square kernels of varying sizes. For each kernel size, multiple image patches are randomly sampled, allowing analysis across a wide range of spatial resolutions. Each patch is then skeletonized and modeled as a graph using the *StructuralGT* software [32], capturing the fiber network as nodes and edges. This process allows us to probe the structural patterns at multiple physical scales, without altering the original image resolution. The number and size of kernels are user-defined and follow a scaling scheme (e.g., linear or exponential decay), allowing for targeted multiscale analysis of the fiber network (for more details, see section Scaling Law Methodology in *Experimental and Computational Methods*).

### *Image Processing*

Image processing was performed using the *StructuralGT* 2.0 software[32,42] which extracts the desirable GT descriptors that reflect the material's structural topology. The process follows three key steps: (1) SEM images (**Figure 2a, c, e, g**) were denoised using a global threshold (value = 128), gamma correction ($\gamma = 1.0$), and an auto-level filter (7-bit kernel); (2) the filtered binary images were skeletonized and converted into undirected graphs $G(n, e)$, where nodes and edges represent fiber junctions and connections, respectively (**Figure 2b, d, f, h**); (3) GT descriptors were computed for each graph. The filtered binary images were then skeletonized and converted into undirected graphs ($G(n, e)$), where nodes and edges represent fiber junctions and fiber connections, respectively. When needed, for instance for Topological Data Analysis (see below), we also extracted point cloud datasets using only the node coordinates after removing the graph edges, forming a finite metric space, as illustrated **Figure S3c** in *Supporting Information*.

### *Spider-Plot Analysis*

Based on the visual inspection of SEM images (**Figure 2**), one might initially conclude that PAN and PAN/CGO membranes are structurally similar. Previous studies[39] demonstrated that PAN-based carbon fibers undergo a structural transformation from a linear configuration to a more ordered, graphite-like structure with increasing carbonization temperature. Additionally, it is also known that carbonization deforms PAN nanofibers[43–45]. The same is true for ENMs made from blending PAN with zinc oxide before and after carbonization [43].

These observations indicate that carbonization should make a considerable impact not only on molecular, but also on mesoscale and microscale structure of the ENM, which could be applicable to many other fiber-based materials and carbonization processes. However, quantifying the precise effect for the latter remains a challenge. One of the approaches suggested before for complex material with large degree of stochasticity [46–50] is to use the classical GT descriptors, such as *Node Count, Edge Count, Graph Density* (GD)*, Average Degree* (AD)*, Network Diameter* (ND), *Average Betweenness Centrality* ($\mathrm{BC_{avg}}$)*, Average Closeness Centrality* ($\mathrm{CC_{avg}}$)*,* and *Average Eigenvector Centrality* ($\mathrm{EC_{avg}}$). Cumulatively, the GT descriptors can quantify short-, medium-, and long-range structural patterns in biological and synthetic complex materials.

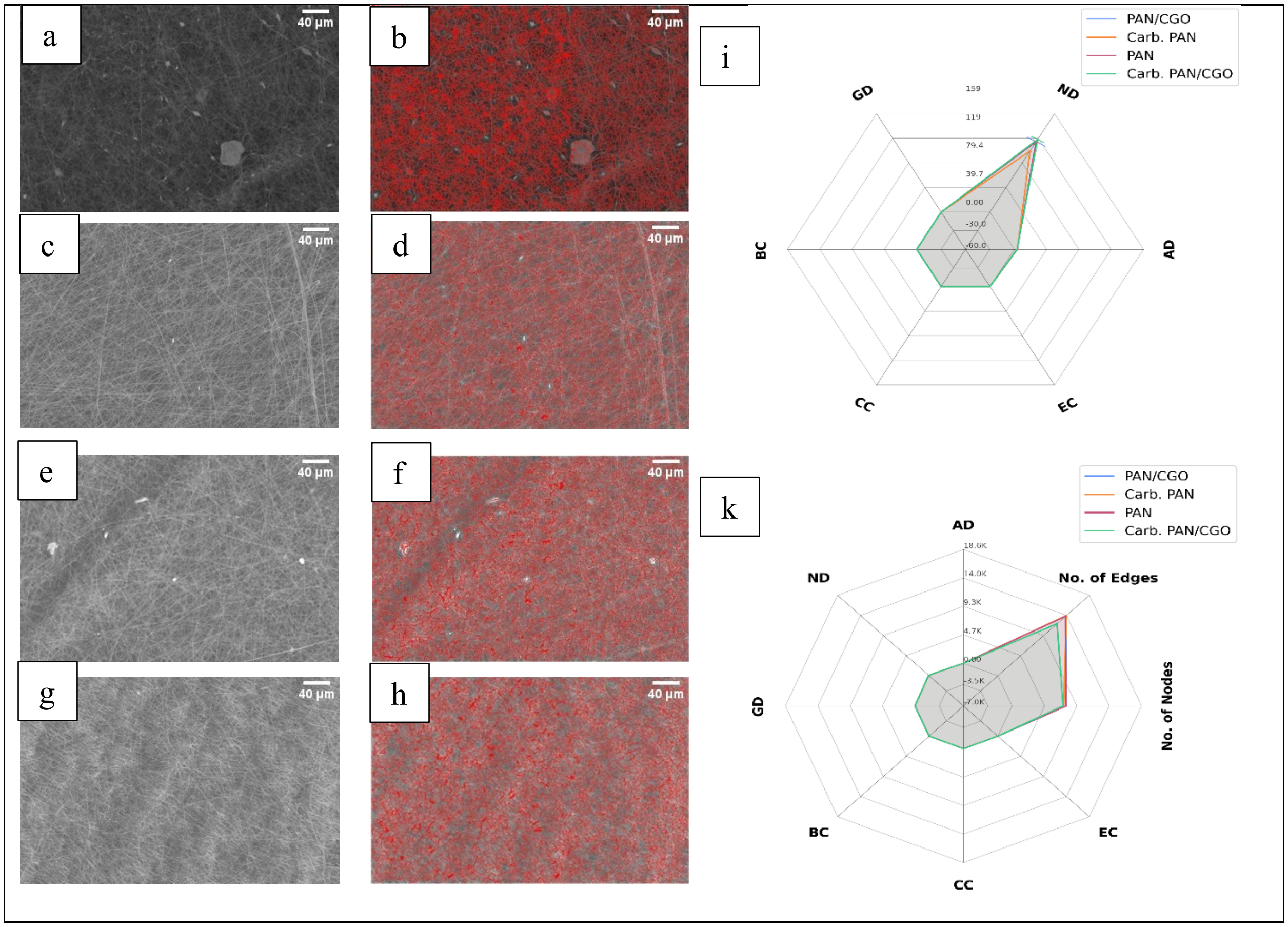

***Figure 2.*** *Spider plots with selected GT descriptors derived from SEM images of four ENMs (each with a scale bar width of* $40\mu m$*). (a—h) Original SEM images (a, c, e, g) and their corresponding graph representations (b, d, f, h) for Carbonized PAN, PAN/CGO, PAN and Carbonized PAN/CGO, respectively. (i) A comparative spider plot of five normalized GT descriptors—Network Diameter (ND), Graph Density (GD), Average Betweenness Centrality (*$BC_{avg}$*), Average Closeness Centrality (*$CC_{avg}$*), and Average Eigenvector Centrality (*$EC_{avg}$*)—highlighting that structural differences are almost identical. (k) An extended spider plot including seven GT descriptors by adding Node Count and Edge Count. Due to the significantly larger magnitude of Node and Edge Count values, their inclusion skews the plot in (i), reducing visibility of the remaining features.*

Detailed mathematical definitions of the GT descriptors can be found elsewhere [32,51–53]. In brief, *Node Count* and *Edge Count* represent the total number of nodes and edges found in each kernel, respectively. AD quantifies the mean number of edges connected to each node in the graph, serving as a measure of local connectivity. ND, aka maximum eccentricity, corresponds to the longest shortest path within the graph. It describes the maximum number of edge traversals required to connect the most distant pair of nodes in the network, thereby offering insight into the global structure of the graph [32].

$\mathrm{CC_{avg}}$ averages the values of *closeness centrality* (CC) of all individual nodes in a graph. This parameter measures the efficiency with which a node can reach all other nodes via the network’s shortest paths. For a node $v$, CC is defined as the inverse of the mean shortest-path distance from $v$ to all other reachable nodes.

$$CC(v) = \frac{n-1}{\sum_{u=1}^{n-1} d(u,v)}, \tag{[1]}$$

where $d(u,v)$ is the shortest-path distance between $u$ and $v$, and $n-1$ is the number of nodes reachable from $v$.

$$CC_{avg} = \frac{\sum_{v \in N} CC(v)}{|N|}. \tag{[2]}$$

$\mathrm{BC_{avg}}$ averages the values of *betweenness centrality* (BC) of all individual nodes in a graph, where BC quantifies the extent to which a node lies on the shortest paths between other nodes. For a given node $v$, BC is defined as the sum of the fractions of all-pairs shortest paths that pass via $v$:

$$BC(v) = \sum_{s,t \in V} \frac{\sigma(s,t|v)}{\sigma(s,t)}, \tag{[3]}$$

where $V$ is the set of nodes, $\sigma(s,t)$ is the number of the shortest $(s,t)$-paths, and $\sigma(s,t|v)$ is the number of those paths passing through some node $v$ other than $s,t$.

$$BC_{avg} = \frac{\sum_{v \in N} BC(v)}{|N|}, \tag{[4]}$$

where $N$ is the set of nodes in the entire graph.

$\mathrm{EC_{avg}}$ averages the values of *eigenvector centrality* of all individual nodes in a graph. This GT descriptor quantifies the influence of a node within a network by assigning higher scores to nodes connected to other highly central nodes. Mathematically, *EC* is derived as the principal eigenvector of the network’s adjacency matrix, where each node’s score is proportional to the sum of the centralities of its neighbors.

$$\lambda x_i = \sum_{j \to i} x_j, \tag{[5]}$$

where node $i$ is the $i$-th element of a left eigenvector associated with the eigenvalue $\lambda$ of maximum modulus that is positive.

$$EC_{avg} = \frac{\sum_{v \in N} EC(v)}{|N|}. \quad [6]$$

The key GT descriptors for ENMs, such as GD, AD, $\mathrm{BC_{avg}}$, $\mathrm{CC_{avg}}$, and $\mathrm{EC_{avg}}$, are extracted from their representative SEM images. Taken for the same kernel size (i.e., for the same image area and *Node Count*), these topological parameters of graphs representing the membranes can be simultaneously compared using, so called ‘spider plots’ when the multiple parameters are plotted along the axes radiating from a common center (**Figure 2i**, **Figure 2k**). However, the resulting multiparameter curves reveal little to no differences among the membrane types examined here despite the large chemical difference between the nanofibers that should affect the viscoelastic behavior of the electrodynamic streams and the connectivity of the final stochastic network. Note also that image kernels used for this spider plot analysis are sufficiently large, namely 8619, 8615, 8269, and 8165 nodes, for PAN, PAN/CGO, carbonized PAN, and carbonized PAN/CGO membranes, respectively. In fact, most GT descriptors—including GD, AD, $\mathrm{BC_{avg}}$, $\mathrm{CC_{avg}}$, and $\mathrm{EC_{avg}}$—exhibit minimal variation across the four membrane types (**Figure 2i, Figure 2k**). *Edge Count* is the only descriptor that shows a notable deviation, but even this result is inconclusive for the spider plot framework: only the Carbonized PAN/CGO membrane shows a distinctly lower *Edge Count*, while the remaining three samples exhibit nearly identical values, suggesting comparable levels of network connectivity.

As such, spider plot analysis compilation is insufficient for drawing definitive conclusions regarding the effects of carbonization on ENM structure, particularly given the near-topological equivalence observed across the graphs. For comparison, spider plots for similarly complex structures from gold distinguished various nanodendrimers even for systems composed of a few hundred nodes [50,54].

## Topological Data Analysis and Persistent Homology

The structure of EMN and other membranes can also be evaluated using Topological Data Analysis (TDA), which is a new area of applied mathematics that uses concepts of algebraic topology to characterize the “shape” of complex, high-dimensional, and noisy datasets[55–57]. Raw data in TDA are represented as geometric objects or point clouds, defined as finite sets of points in a two-dimensional $\mathbb{R}^2$ or three-dimensional $\mathbb{R}^3$ metric space. The points are then connected into graphs or simplicial complexes, by evaluating their pairwise proximity across multiple spatial resolutions. After that one can analyze the topological structure of the obtained graphs, including connected components, loops, and higher-dimensional cavities. In course of TDA, one often employs *Persistent Homology* (PH) to provide a compact signature of the dataset. PH analyzes the evolution of topological structures across multiple spatial scales by progressively increasing the distance in metric space. During this process, topological features such as connected components and loops are tracked according to their “birth” and “death” scales. Features that persist over a broad range of scales are considered meaningful structural characteristics, whereas short-lived features are typically interpreted as noise[56,57]. For example, a set in $\mathbb{R}^3$ may contain $\beta_0$ connected components, $\beta_1$ tunnels, and $\beta_2$ voids. These quantities, referred to as Betti numbers, provide a compact description of the topological complexity of the set[55]. Also, TDA also involves a scale parameter, $\varepsilon_{critical}$, when the graph representing a point cloud becomes fully connected, yielding only one connected component $(\beta_0 = 1)$. Beyond this value, all disconnected components have merged into a single structure, while persistent loops may remain alive until their corresponding death scales $\varepsilon_{death}$.

In this study, we apply PH to four ENMs: PAN, PAN doped with coal-derived graphene oxide (CGO) (PAN/CGO), carbonized PAN, and carbonized PAN/CGO, in order to identify topological differences among them. Specifically, we tracked the evolution of two topological invariants: $\beta_0$ (connected components) and $\beta_1$ (tunnels/loops). For each of them we analyze persistence diagrams that provide visual summaries of PH by representing the birth and death of topological features. Features farther from the diagonal correspond to structures with higher persistence and greater topological significance.

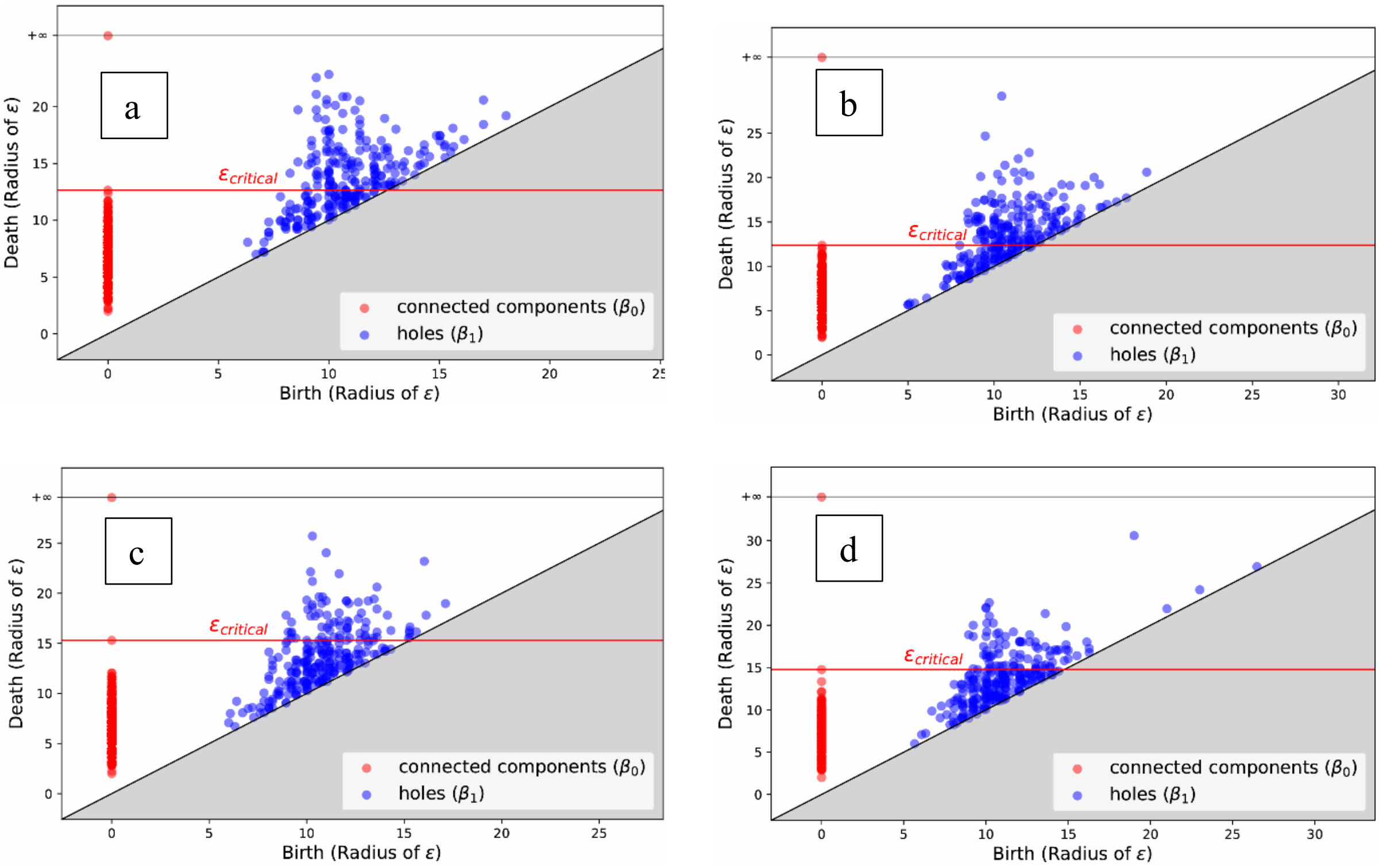

***Figure 3.*** *Persistence diagrams tracking connected components and loops according to their birth and death scales: (a) PAN sample and (b) PAN/CGO sample, (c) Carbonized PAN sample and (d) Carbonized PAN/CGO sample. The red horizontal line indicates the critical epsilon value ($\varepsilon_{critical}$).*

## *Persistent Homology Analysis Using Vietoris–Rips Complexes*

For each point cloud dataset corresponding to the four ENM samples, simplicial complexes were iteratively constructed across multiple spatial scales. We employed the Vietoris–Rips complex[58], a simplicial complex that generalizes proximity (ε-ball) graphs to higher dimensions. In this construction, vertices correspond to the input points, and a simplex is formed whenever the diameter between all participating vertices is smaller than a specified parameter α. By varying α, a filtered simplicial complex is generated in which each simplex is assigned a filtration value equal to its diameter.

The $\varepsilon_{critical}$ values are 12.6 and 12.4 for the PAN and PAN/CGO samples, respectively (**Figure 3a**, and **Figure 3b**). The number of active holes/loops ($\beta_0$) at these scales is 116 for PAN and 113 for PAN/CGO. the $\varepsilon_{critical}$ value increased to 15.3 for Carbonized PAN and 14.8 for Carbonized PAN/CGO, while the number of active holes/loops decreased to 67 and 72, respectively (**Figure 3c**, and **Figure 3d**).

These results suggest that differentiating PAN ENMs using PH is possible but challenging because values of critical scale parameters are close. Nevertheless, carbonization slightly increases the range of ε required for all topological features to merge into a single connected structure while simultaneously reducing the number of surviving loops at $\varepsilon_{critical}$. For example, the number of active loops decreases from 116 to 67 between PAN and Carbonized PAN samples. Similar behavior is observed for the doped samples. This observation is consistent with previous reports in the literature and our findings presented in next sections, which indicate that carbonization substantially alters not only the molecular structure of ENMs, but also their mesoscale and microscale organization [43–45,58].

## Scaling Law Analysis

### *Image Processing for Scaling Behavior*

Image processing was performed using a modified *StructuralGT* 2.0 software[42] to extract graph-theoretic (GT) descriptors that characterize the structural topology of the membranes. The workflow consisted of four steps:

1. **Image Sampling:** Each SEM image (**Figure 2a, c, e, g**) was segmented into square image patches using kernels of varying sizes. For each kernel size, 10 filters were applied to randomly sample 10 image patches from different locations within the image.
2. **Image Preprocessing:** The sampled image patches were denoised using a global threshold (value = 128), gamma correction ($\gamma = 1.0$), and an auto-level filter (7-bit kernel).
3. **Graph Extraction:** The filtered binary images were skeletonized and converted into undirected mini-graphs, ($G(n, e)$), in which nodes and edges represent fiber junctions and fiber connections, respectively. Here, a mini-graph refers to the graph extracted from an individual image patch.
4. **GT Analysis:** GT descriptors were computed for each mini-graph and subsequently analyzed to determine their scaling behavior with image size.

A detailed description of the scaling-law methodology is provided in the *Scaling Law Methodology* section.

## *Scaling Law Analysis for Nodes and Edges*

The scaling behavior of GT descriptors was examined with respect to *Node Count* as the independent variable, representing the size of the SEM image and the nanofiber network being examined. The experimental dependence of the GT parameter on the *Node Count* was established and fit into several statistical distributions (also known as models), such as Power *Law, Gamma, Exponential, Pareto,* or *Log-Normal* distribution. This approach allows consistent assessment protocol across different types of ENMs specifically, while capturing the details of their multiscale organization combining order and disorder.

Perhaps expectedly, the dependences of *Edge Count* on *Node Count* are approximately linear for ENMs (**Figure 4a, b)**. Carbonized PAN increases fastest, followed by PAN and PAN/CGO, while Carbonized PAN/CGO increases the slowest. Carbonization increases the number of edges in non-doped PAN samples but reduces *Edge Count* in PAN with CGO. Notably, this simple scaling relationship is already sufficient to quantitatively differentiate all four membrane types, whereas the GT descriptors shown in **Figure 2i, k** are unable to clearly distinguish between them.

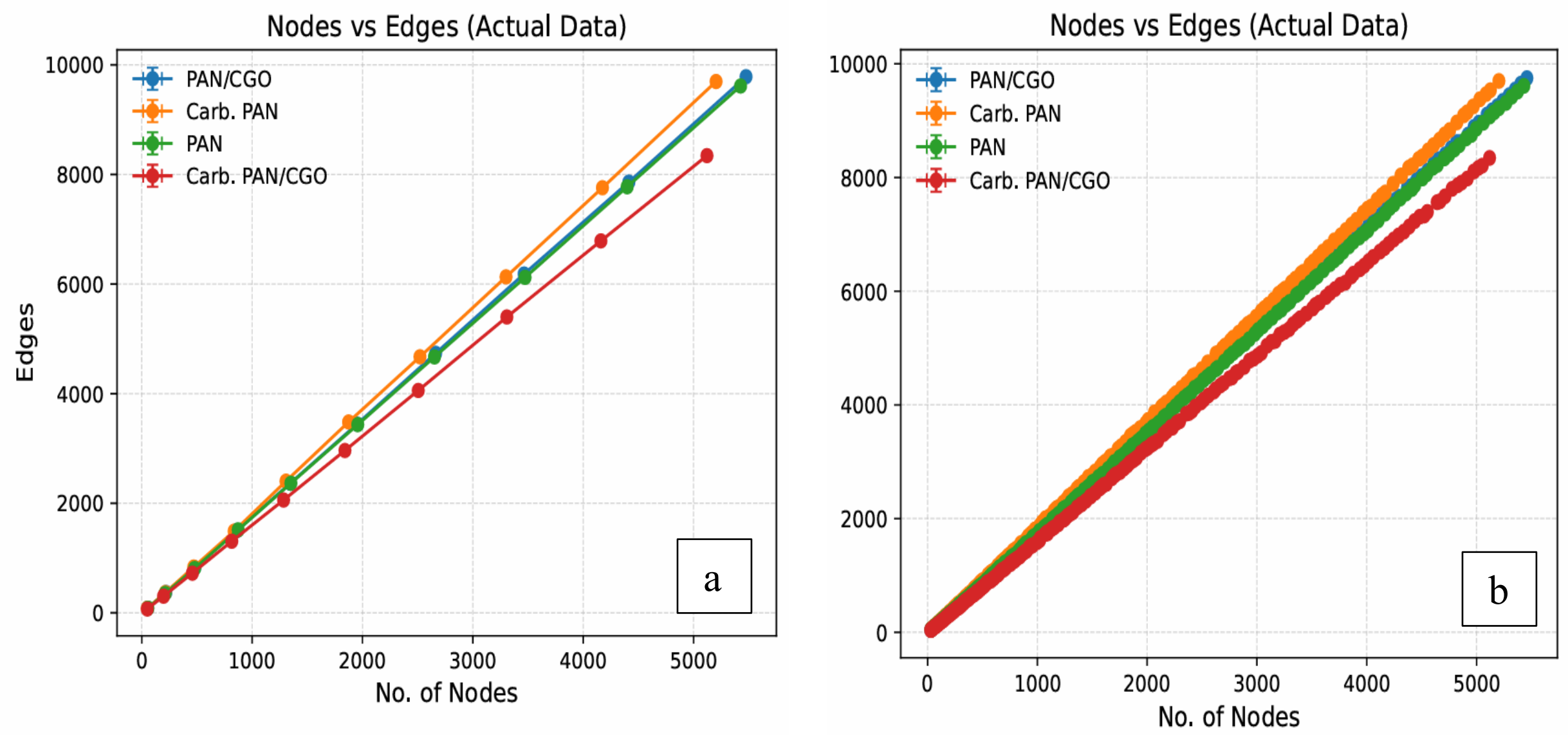

***Figure 4**. Scaling curves with error bars of the Edge Count versus Node Count for the four electrospun nanofibrous membranes (ENMs). (a) Scaling curves based on 10 data points, (b) Scaling curves based on 200 data points. By visual observation, the curves seem to follow a linear distribution. This observation suggests that as the graph becomes larger, the number of nodes is directly proportional to the number of edges.*

In contrast to *Edge Count*, the curves for ND vs. *Node Count* in **Figure 5a,** display a dependence resembling an inverse *Power-Law*. Carbonized PAN has the heaviest tail, indicating slower decay, followed by PAN and PAN/CGO, which have moderately heavy tails. Carbonized PAN/CGO with the thinnest tail, reflecting faster decay. The observed scaling dependence for ND correlates well with that for *Edge Count*—a reduction in edges decreases interconnectivity, thereby increasing the longest shortest path between nodes, whereas an increase in edges enhances connectivity, shortening the maximum node-to-node distance. This highlights how carbonization differentially affects network connectivity in doped versus non-doped ENMs.

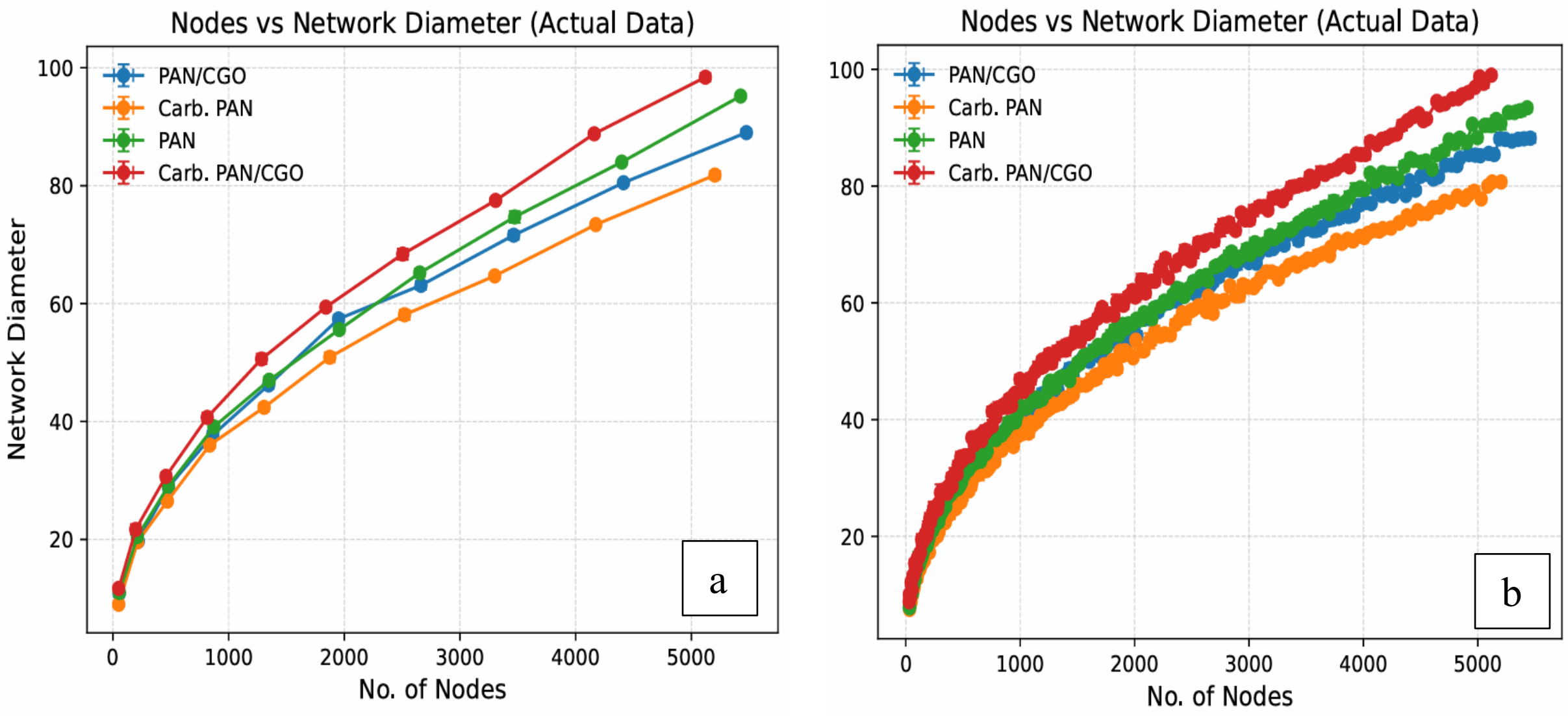

***Figure 5**. Scaling curves with error bars of the Network Diameter (ND) versus Node Count for the four ENMs. (a) Scaling curves based on 10 data points, (b) Scaling curves based on 200 data points. From visual inspection, the curves may follow either an inverted power-law or log-normal distribution.*

AD and $\mathrm{CC}_{\mathrm{avg}}$ exhibit scaling trends similar to those of *Edge Count* (**Figure 6** and **Figure 8**), further differentiating the samples. Specifically, carbonization increases both AD and $\mathrm{CC}_{\mathrm{avg}}$ in non-doped PAN, while it decreases them in doped PAN/CGO. Scaling of other GT descriptors may be less regular and are provided in *Supplementary Text 3* of the *Supporting Information*.

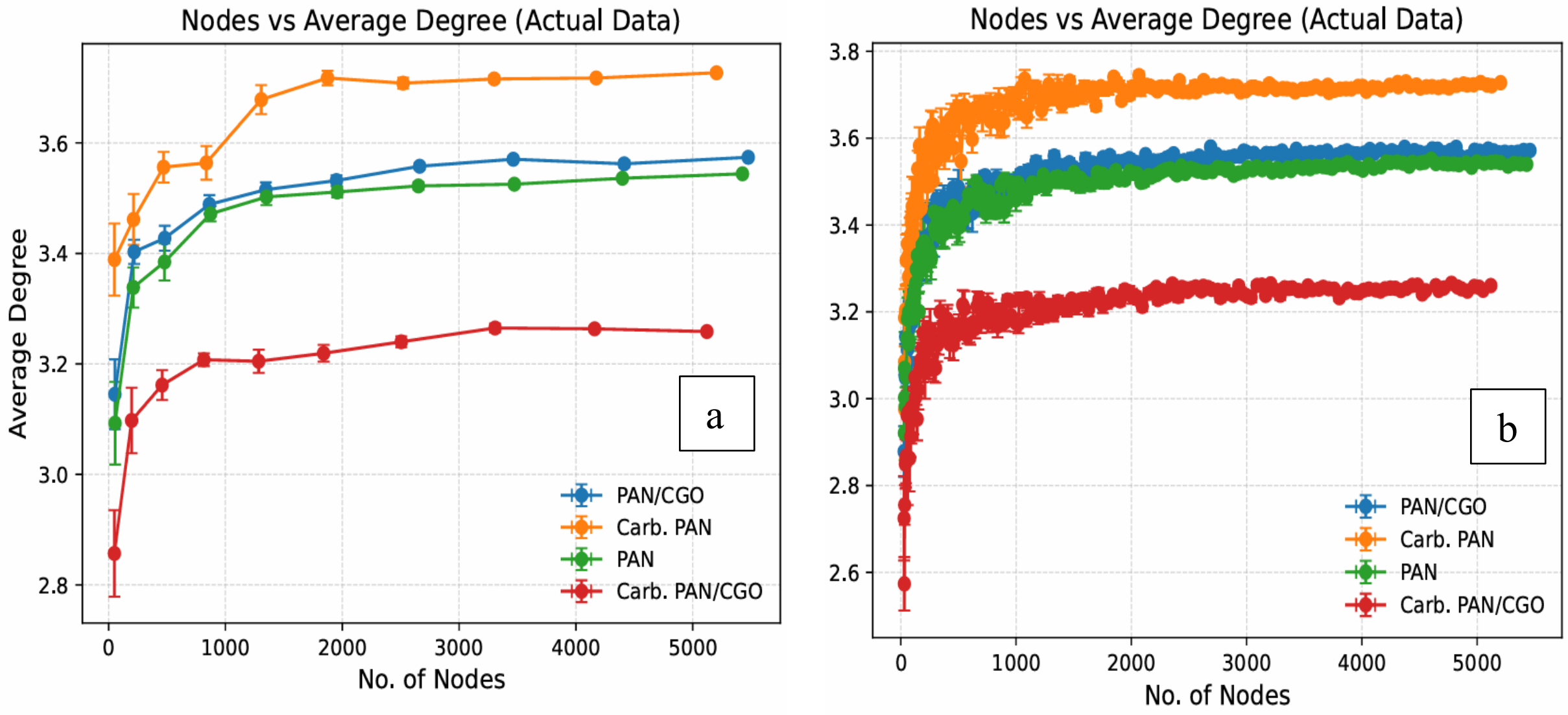

***Figure 6.** Scaling curves with error bars of the Average Degree (AD) versus Node Count for the four ENMs. (a) Curves based on 10 data points, (b) Scaling curves based on 200 data points. From visual inspection the curves may follow either an inverted power-law or log-normal distribution. AD increases only gradually as Node Count grows, indicating a stagnation of AD beyond a certain kernel, suggesting that additional nodes primarily replicate existing connectivity patterns rather than introduce new structural relationships.*

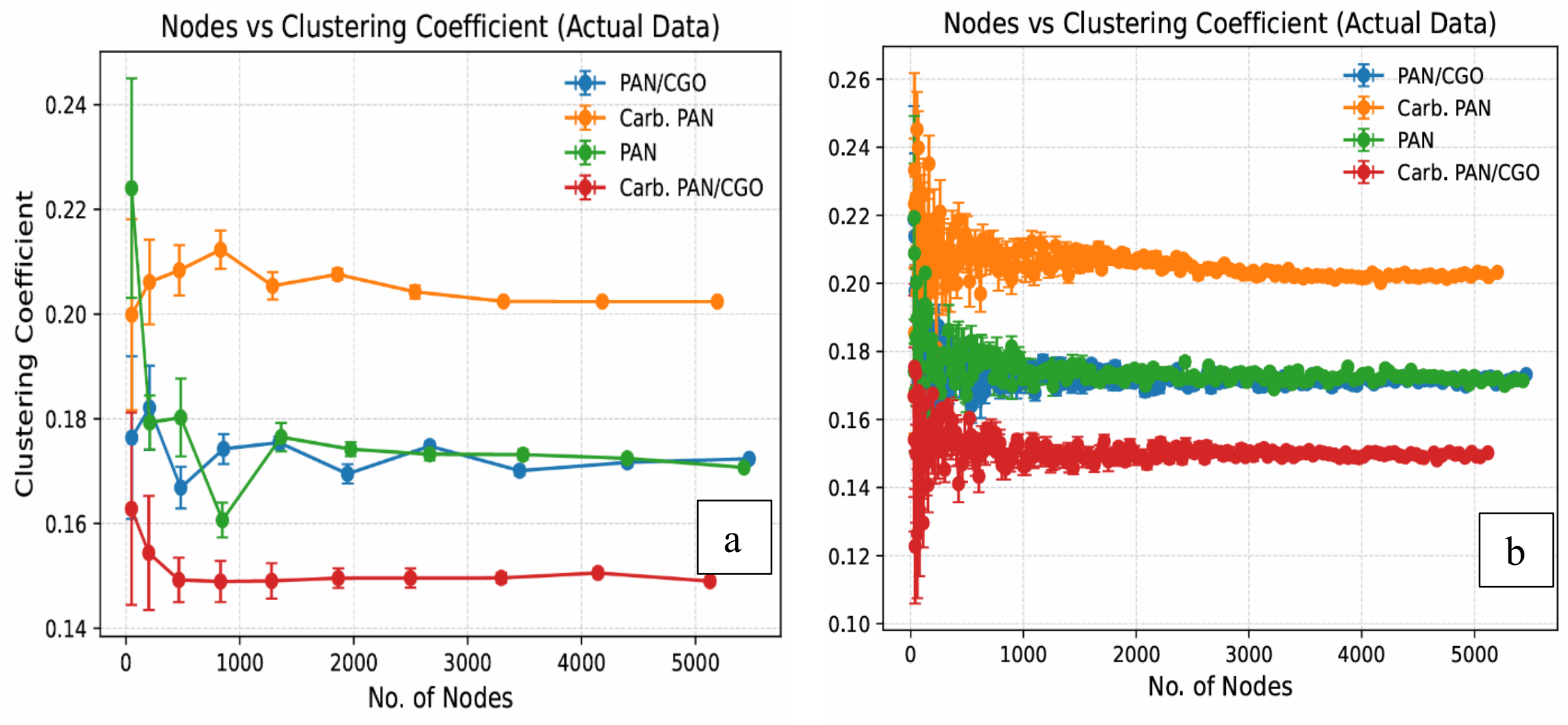

***Figure 7**. Scaling curves with error bars of the Average Clustering Coefficient (ACC) versus Node Count for the four electrospun nanofibrous membranes (ENMs). (a) Curves based on 10 data points, (b) Scaling curves based on 200 data points. The absence of a consistent distribution fit (i.e., log-normal or power-law) indicates partial disorder in the scaling relationship between ACC and Node Count.*

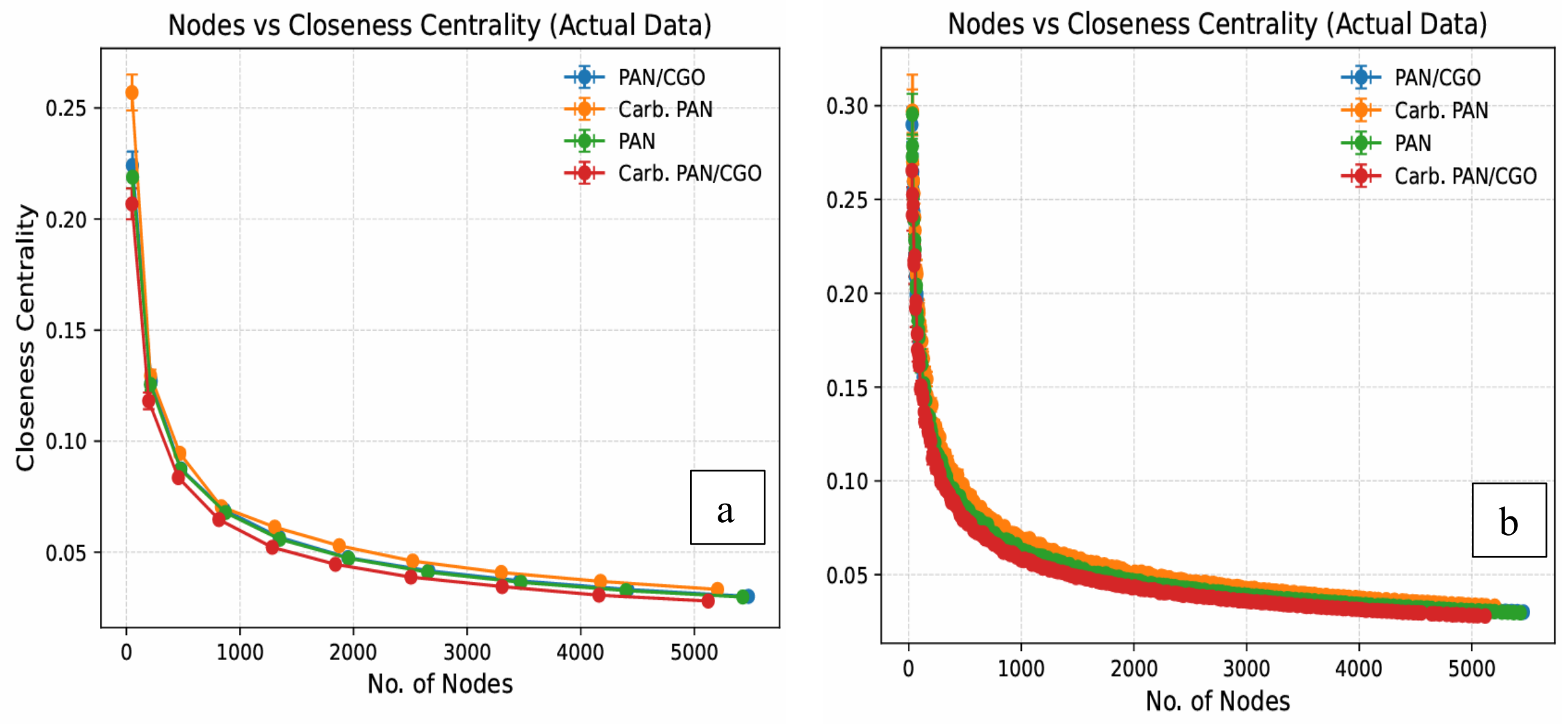

***Figure 8**. Scaling curves with error bars of the Average Closeness Centrality ($CC_{avg}$) versus Node Count for the four electrospun nanofibrous membranes (ENMs). (a) Scaling curves based on 10 data points, (b) Scaling curves based on 200 data points. From visual inspection the curves may follow either a power-law or a log-normal distribution. $CC_{avg}$ decreases only gradually as Node Count grows, indicating a stagnation of $CC_{avg}$ beyond a certain kernel size—suggesting that additional nodes primarily replicate existing connectivity patterns rather than introduce new structural relationships.*

### *Scaling Law Analysis for Centrality Measures*

Addressing the problem of finding the parameter sets for complex materials, we pay specific attention to $\mathrm{BC_{avg}}$, $\mathrm{CC_{avg}}$, and $\mathrm{EC_{avg}}$, because these GT descriptors characterize the long-range order of the nanofiber networks. We found that their scaling behavior (see **Figure 8** and **Figures S6**, **S7** in *Supplementary Text 3* of the *Supporting Information*) resembles a power law, which could be particularly interesting because this relationship can inform us about the network formation and, thus, capture new aspects of the nanofiber structure. Power law suggests that a few highly connected nodes can significantly influence mechanical or transport networks, controlling stress propagation, ion diffusion, or failure dynamics, which can facilitate their design.

To identify the most suitable statistical model for our scaling curves, we employed the *Maximum Likelihood Estimation* (MLE) and *Levenberg–Marquardt Algorithm* (LMA), both recognized as more robust methods than graphical assessment, such as log–log linear fitting[59–61]. Candidate distributions identified through the goodness-of-fit tests were further evaluated using MLE and LMA. These approaches enabled rigorous parameter estimation and provided deeper insight into tail behavior than the Kolmogorov–Smirnov test alone.

We tested whether the GT descriptors responsible for the long-range structural patterns—specifically the $BC_{avg}$, $CC_{avg}$, and $EC_{avg}$ values—follow a specific statistical distribution, e.g., *Power-Law, Log-Normal,* or *Gamma*. This assessment was accomplished using the MLE, which can also be referred to as unconditional fitting because the fitting is performed directly on the empirical data without conditioning on another variable, such as *Node Count*[60,62]. In contrast, conditional fitting using LMA involves examining whether the relationship between centrality measures and *Node Count* follows a theoretical distribution when conditioned on that variable. This approach helps determine whether the scaling behavior observed across different graph sizes conforms to a specific mathematical form[59]. To visually assess the goodness of fit, we use quantile–quantile (Q–Q) plots, which compare the quantiles of the data obtained from *StructuralGT* against those of the theoretical distributions to identify systematic deviations or tail mismatches.

**Figure 9*Figure* 12** present the log-scaled Q–Q plots for the theoretical *Gamma*, *Log-Normal*, and *Power-Law distributions* fitted to the scaling curves of $CC_{avg}$. The Q–Q plots were generated using the following procedure: (1) the parameters of each theoretical distribution (e.g., α for the *Power-Law* probability distribution $p(x) = Cx^{-\alpha}, x \geq x_{min}$) were estimated using the $CC_{avg}$ values via MLE; (2) the theoretical quantiles were computed from the fitted parameters using the inverse cumulative distribution function (CDF); and (3) the empirical $CC_{avg}$ values were plotted against the corresponding theoretical quantiles on a logarithmic scale to assess the degree of agreement between the empirical and theoretical distributions.

**Figure 9** and **Figure 10** show S-shaped Q–Q plots with pronounced curvature away from the identity line, indicating that the *Gamma* and *Log-Normal* distributions are poor fits for the $CC_{avg}$ data. The upward deviation in the upper quantiles suggests a heavier tail than those distributions, implying that a *Power-Law model* may provide a better fit. In **Figure 11**, the log-scaled Q–Q curve is notably straighter than in **Figure 10** but exhibits a downward deviation in the upper quantiles, suggesting that while the $CC_{avg}$ follows *Power-Law* behavior in the body, its tail decays faster—lighter than a true *Power-Law*. This rules out the *Exponential* and *Weibull* distributions, which have even lighter tails, and motivates testing a distribution with a *Power-Law* body and a lighter tail, such as the *Stretched Power-Law* (aka *Power-Law with Stretched Exponential*), which has been widely used to model such tail behaviors[63,64].

In **Figure 12**, the log-scaled Q–Q plot aligns closely with the identity line, providing strong evidence that the $CC_{avg}$ follows a *Stretched Power-Law*. Similar behavior is observed for $BC_{avg}$ and $EC_{avg}$, as shown in the Q–Q plots in *Supplementary Text 4* of the *Supporting Information*.

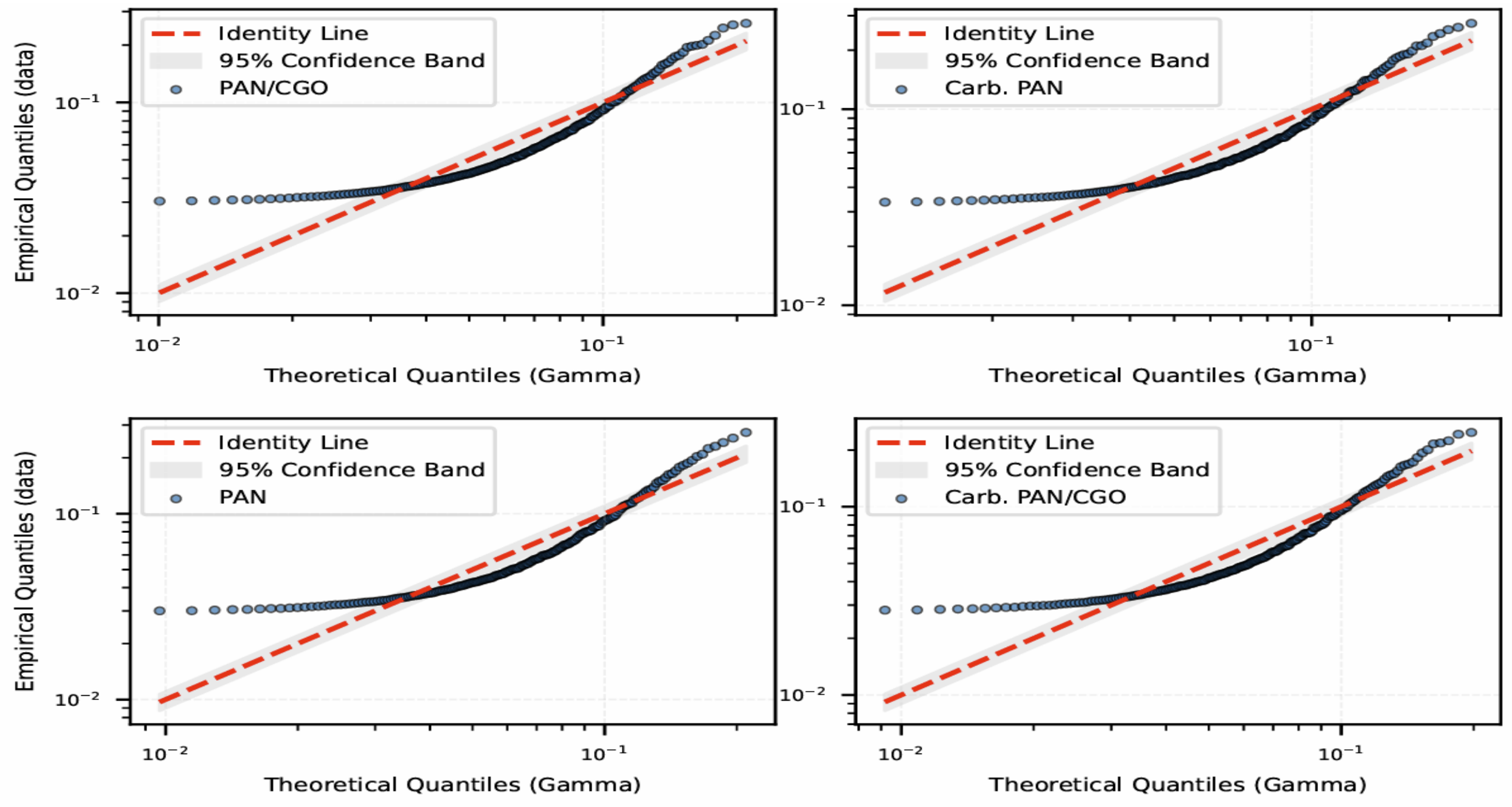

***Figure 9.*** *Log Q–Q plots for the Gamma distribution fitted to the scaling curves of Average Closeness Centrality for the four ENMs.*

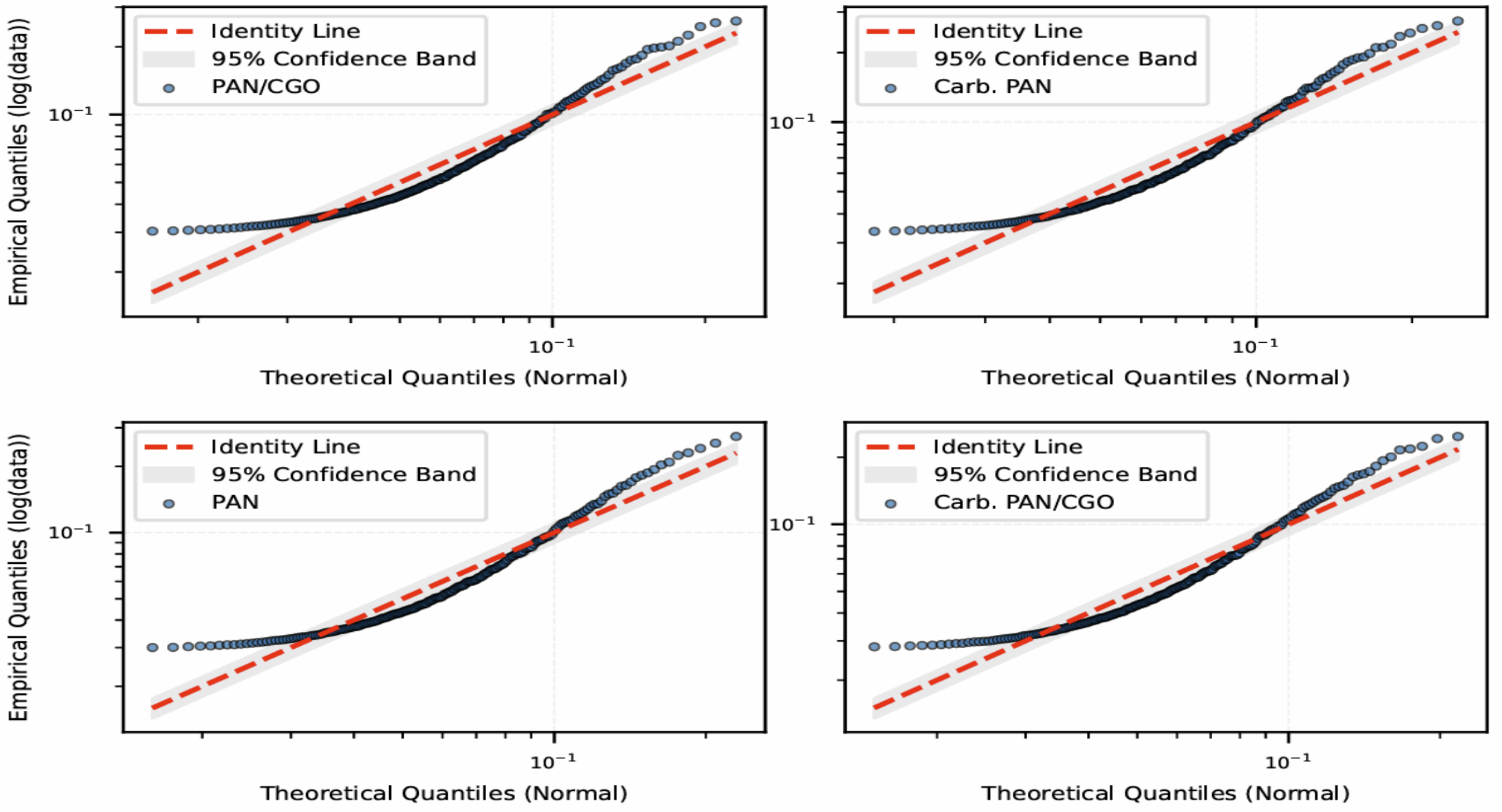

***Figure 10.*** *Log Q–Q plots for the Log-Normal distribution fitted to the scaling curves of Average Closeness Centrality for the four ENMs.*

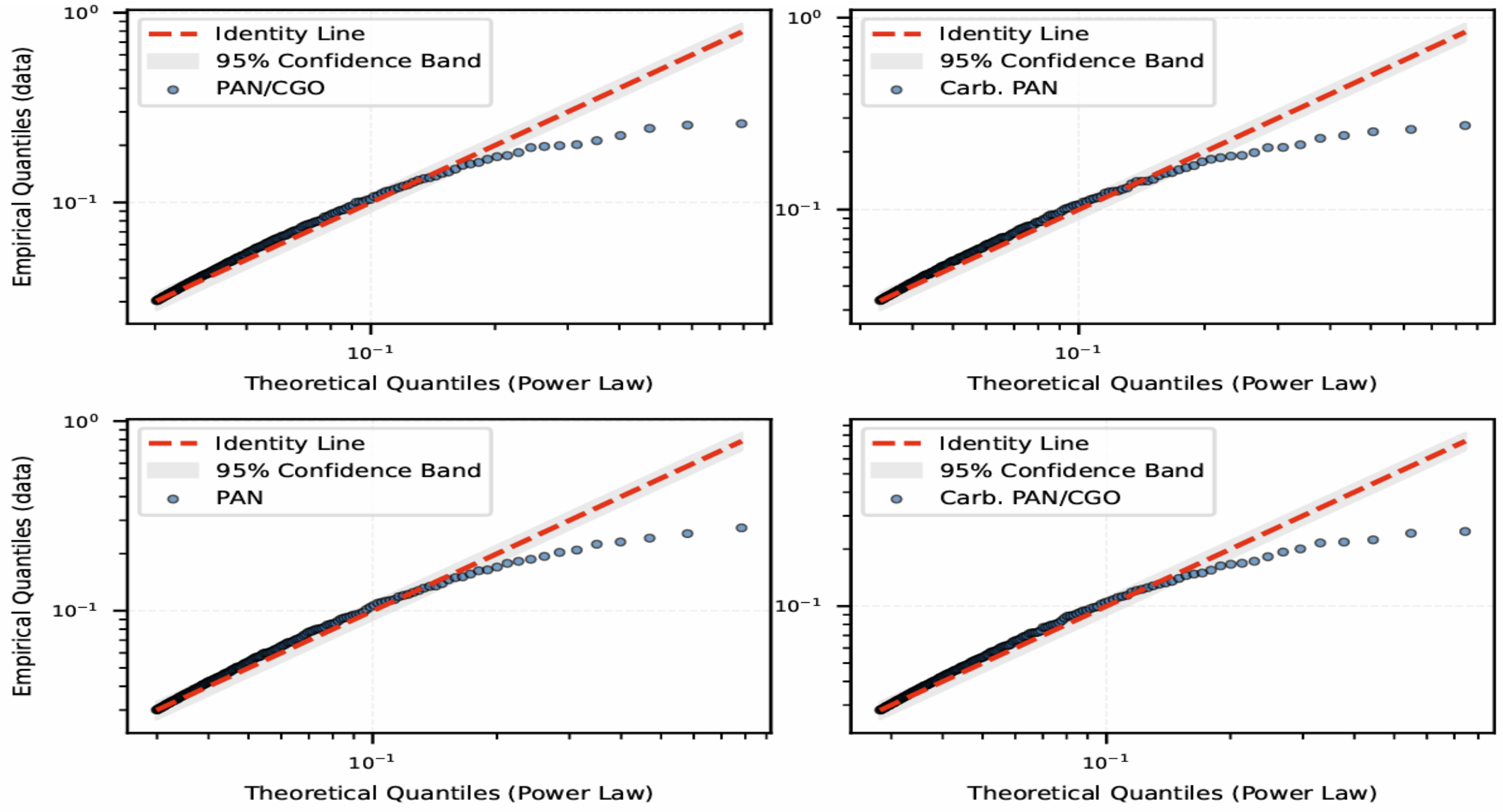

***Figure 11.*** *Log Q–Q plots for the Power Law distribution fitted to the scaling curves of Average Closeness Centrality for the four ENMs.*

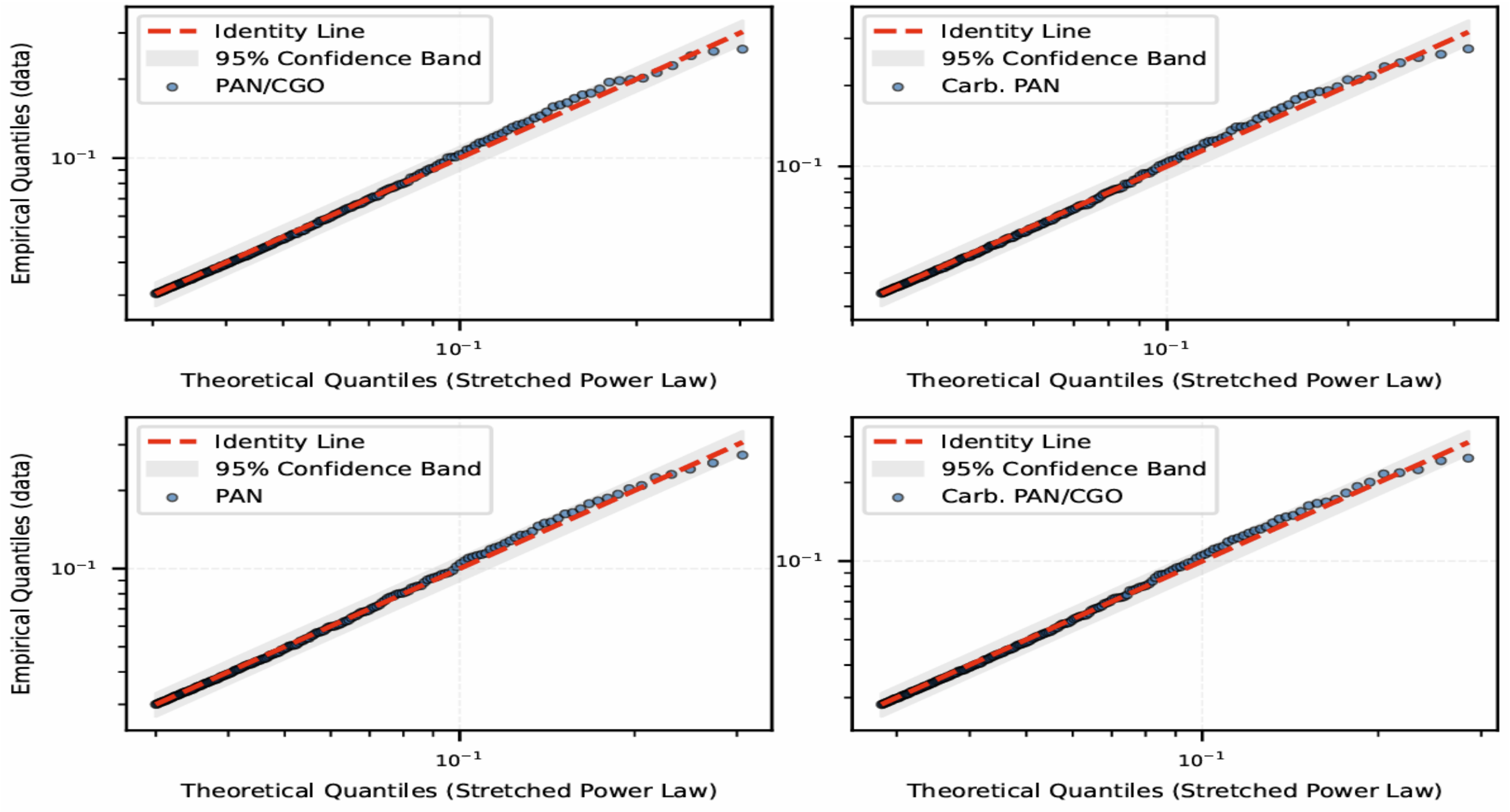

***Figure 12.*** *Log Q–Q plots for the Power Law with Stretched Exponential distribution (or Stretched Power Law distribution) fitted to the scaling curves of Average Closeness Centrality for the four ENMs.*

**Figure 13*Figure* 16** show the conditional distribution fits of $EC_{avg}$ vs *Node Count* for all four ENMs. The fitting process was as follows: (1) model parameters (e.g., *a, k* for the *Power-Law model* $y = a \cdot x^{-k}$) were estimated using LMA; (2) new $EC_{avg}$ values ($\hat{y}$) were used to predict *Node Count* ($\hat{x}$) from the fitted models, generating the estimated scaling curves; and (3) two plots were generated—one showing the fitted scaling curves of *Node Count* versus $EC_{avg}$, and another log-scaled Q–Q plot comparing the empirical data with the corresponding fitted distributions.

**Figure 13a** shows the *Node Count* versus $EC_{avg}$ fitted to the *Stretched Power-Law* model, while the corresponding log-scaled Q–Q plot in **Figure 13b** shows minor deviations indicating a generally good fit. **Figure 14a** presents the *Gamma* fit, with the Q–Q plot in **Figure 14b** revealing substantial deviations, indicating a poor fit. **Figure 15a** illustrates the *Log-Normal* fit, whose Q–Q plot in **Figure 15b** shows slight but consistent alignment with the empirical data. **Figure 16a** displays the *Power-Law* fit, and the corresponding Q–Q plot in **Figure 16b** again shows notable deviations from the empirical trend. Overall, while multiple models (*Gamma, Log-Normal, Power-Law*, and *Stretched Power-Law*) can visually fit the $EC_{avg}$ vs *Node Count* relationship, the log-scaled Q–Q plots reveal that the *Log-Normal* and *Stretched Power-Law* distributions provide the most consistent fits. Similar patterns are observed for $BC_{avg}$, and $CC_{avg}$, as shown in the Q–Q plots in *Supplementary Text 5* of the *Supporting Information*.

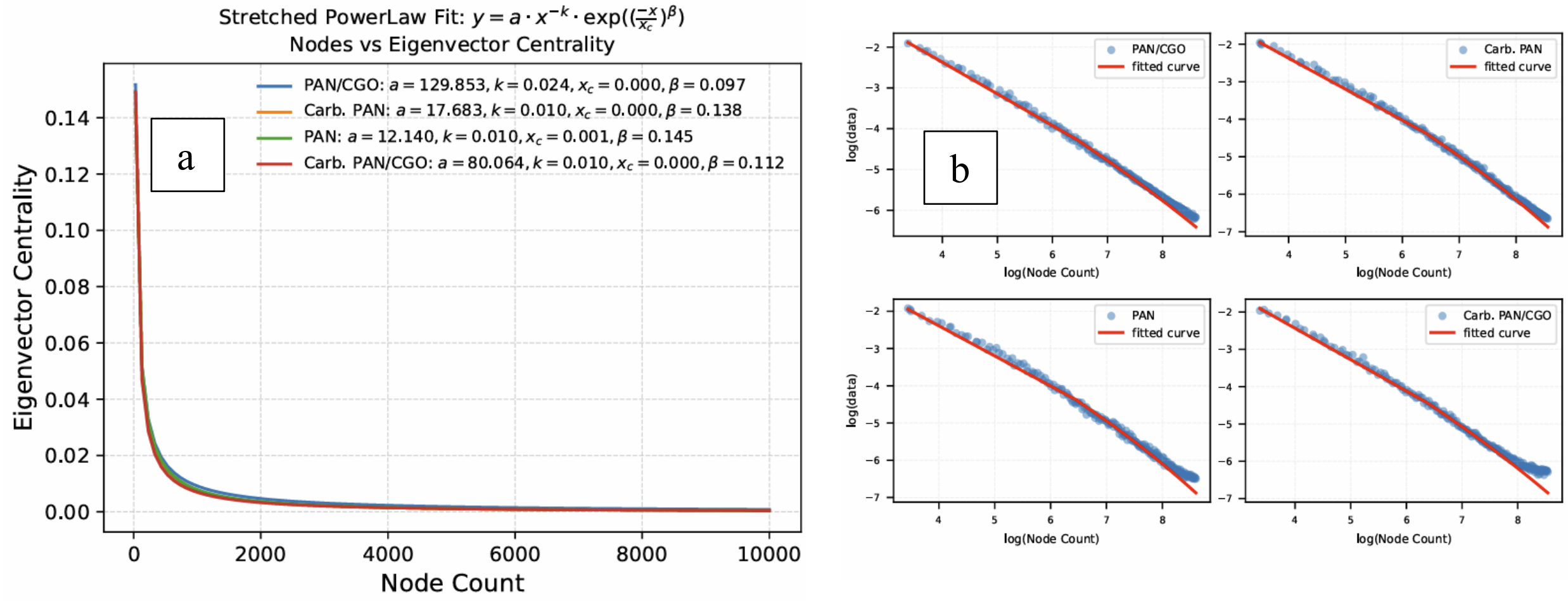

***Figure 13.*** *Conditional Power Law w. Stretched Exponential distribution fit of Node Count versus $EC_{avg}$ for the four ENMs. (a) Generated conditional curves based on the estimated parameters. (b) Log-scale Q–Q plot of Node Count versus $EC_{avg}$.*

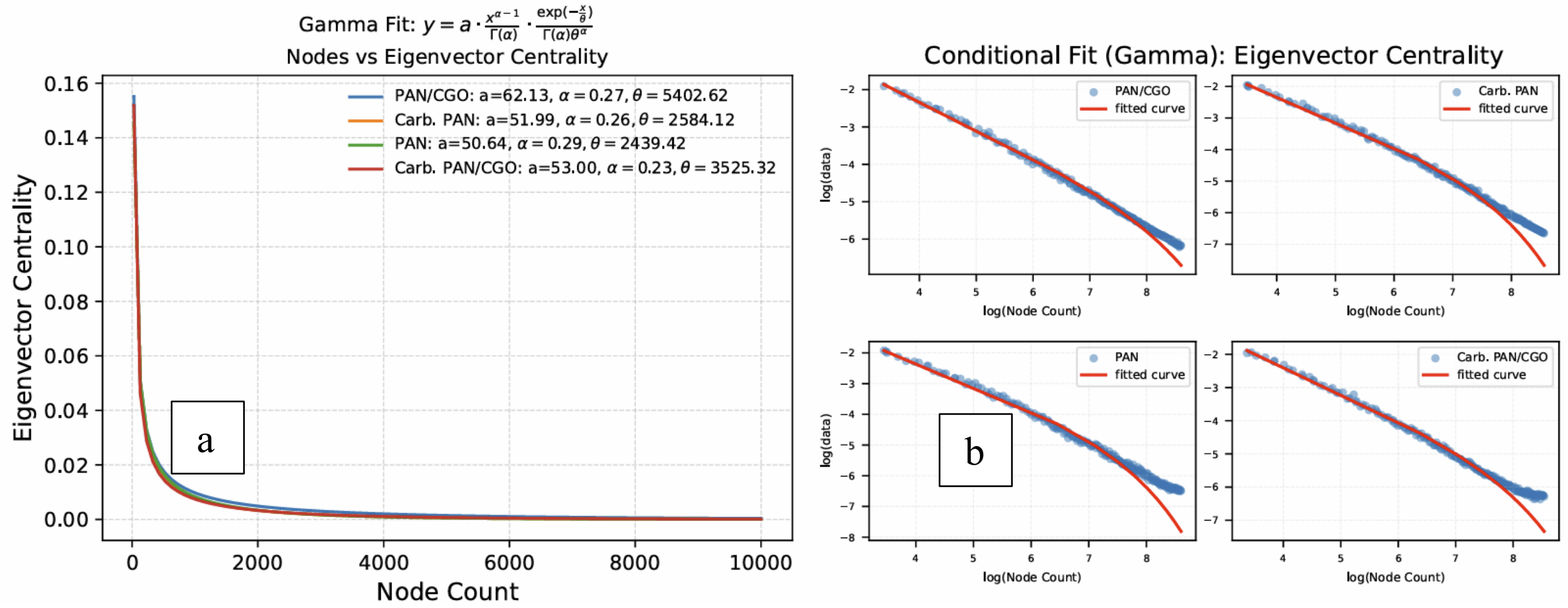

***Figure 14**. Conditional Gamma distribution fit of Node Count versus $EC_{avg}$ ) for the four ENMs. (a) Generated conditional curves based on the estimated Gamma parameters. (b) Log-scale Q–Q plot of Node Count versus $EC_{avg}$.*

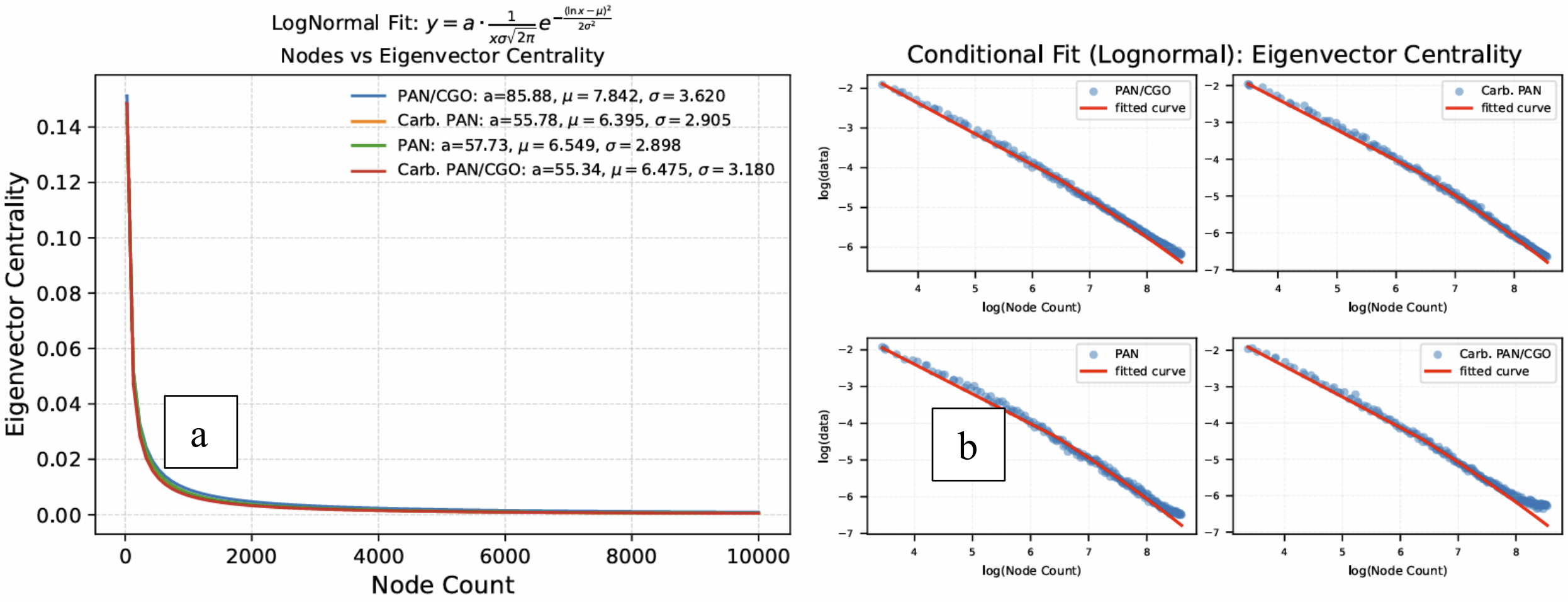

***Figure 15**. Conditional Log Normal distribution fit of Node Count versus $EC_{avg}$ for the four ENMs. (a) Generated conditional curves based on the estimated Log Normal parameters. (b) Log-scale Q–Q plot of Node Count versus $EC_{avg}$.*

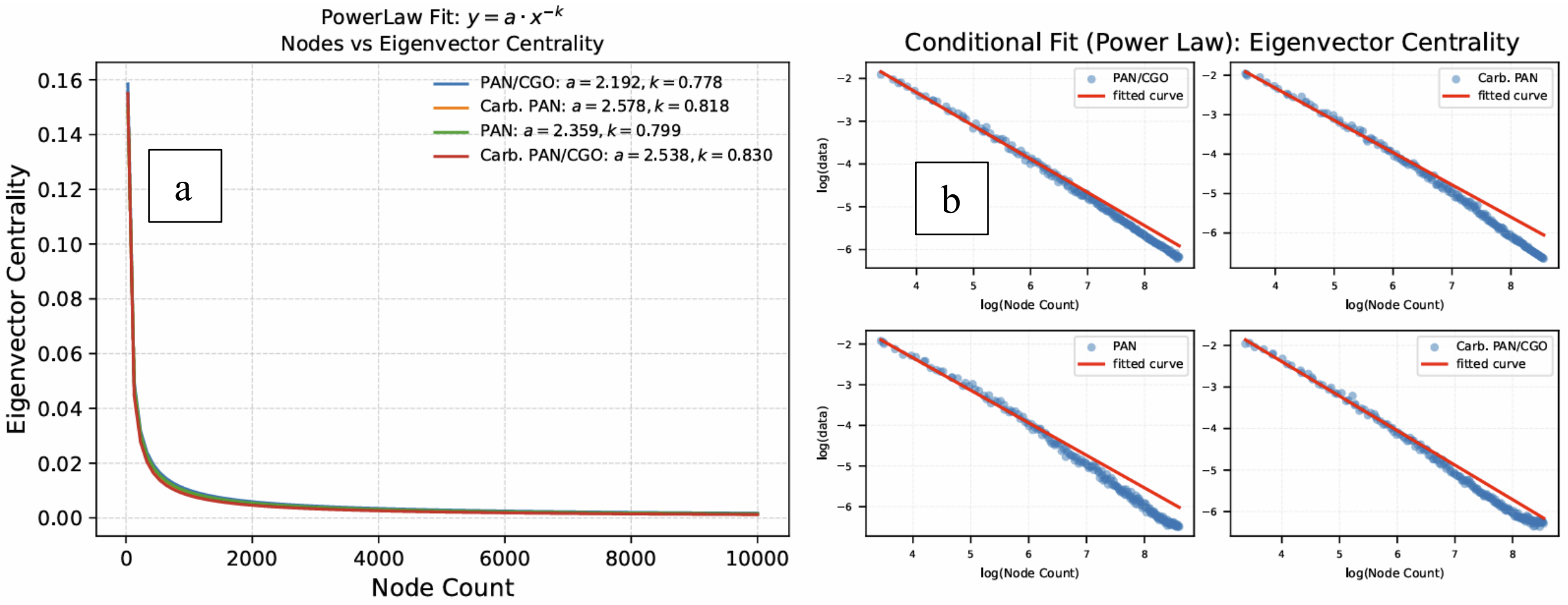

***Figure 16**. Conditional Power Law distribution fit of Node Count versus $EC_{avg}$ for the four ENMs. (a) Generated conditional curves based on the estimated Power Law parameters. (b) Log-scale Q–Q plot of Node Count versus $EC_{avg}$.*

## Power Laws for Centrality Measures

Based on these assessments, with found specific fits for the three centrality measures. Specifically, $BC_{avg}$ follows a *Stretched Power-Law* form:

$$\Pr[BC_{avg} = x] = C(\alpha, \beta, \lambda) \cdot x^{-\alpha} \cdot e^{-\lambda x^{\beta}}, \qquad 0 < \beta < 1 \qquad [7]$$

Here, $\alpha$ controls the polynomial decay of the body, $\lambda$ sets the exponential cutoff scale, and $\beta$ is the stretching exponent that slows the cutoff when $\beta < 1$, yielding heavier tails than a simple exponential. Empirically, smaller values of $\alpha$ or $\lambda$ correspond to broader variance in betweenness centrality, while $\alpha$ appears approximately stable across network sizes $N$.

Our findings align with the data from Wang, Hernandez & Van Mieghem,[65] who showed that when flow concentrates on a small, shortest-path backbone (e.g., a Minimum Spanning Tree or critical subtree), $\mathrm{BC}_{\mathrm{avg}}$ statistics reduce to tree-like load statistics—many of which follow *Power-Law*. Because BC measures shortest-path load, and ENMs inherently form hubs and heterogeneities in effective connectivity, transport tends to concentrate along a limited backbone of shortest paths. Consequently, centrality accumulates multiplicatively across scales. These combined effects naturally yield a heavy, *stretched Power-Law* tail—consistent with the mechanisms described by Barabási & Albert [37].

Similarly, $CC_{avg}$ follows a *Stretched Power-Law* in a form as:

$$\Pr[CC_{avg} = x] = C(\alpha, \beta, \lambda) \cdot x^{-\alpha} \cdot e^{-\lambda x^{\beta}}, \qquad 0 < \beta < 1 \qquad [8]$$

The parameters retain the same interpretation: $\alpha$ controls the polynomial decay of the main body of the distribution, $\lambda$ determines the cutoff scale, and $\beta$ is the stretching exponent that modulates the tail behavior. When $\beta < 1$, the $CC_{avg}$ decays more slowly than exponentially, leading to *a heavy-tailed* distribution.

This *Stretched Power-Law distribution* is associated with the heterogeneous spatial embedding of ENMs. Nodes closer to the backbone of shortest paths exhibit significantly higher accessibility than peripheral nodes. It results in multiplicative scaling of shortest-path efficiencies, which mirrors that found in spatial or small-world networks, where centrality measures often exhibit broad, heavy-tailed distributions. Our results are also consistent with[38,66] who showed that global efficiency measures derived from shortest-path metrics often follow truncated or stretched *Power-Law* statistics due to finite-size effects and hierarchical organization. Finally,

$EC_{avg}$ follows a *Stretched Power-Law* in a form as:

$$\Pr[EC_{avg} = x] = C(\alpha, \beta, \lambda) \cdot x^{-\alpha} \cdot e^{-\lambda x^{\beta}}, \qquad 0 < \beta < 1 \qquad [9]$$

The parameters here retain the same interpretation as above— $\alpha$ or $\lambda$ correspond to broader heterogeneity in node influence, while $\alpha$ appears robust to changes in network size. The emergence of a *Stretched Power-Law* in $EC_{avg}$ is attributed to the recursive reinforcement mechanism inherent in the eigenvector centrality definition: $\lambda x_i = \sum_{j \to i} x_j$ (where $\lambda$ is the eigenvalue, $x_i$ is the eigenvector of node $i$)—centrality propagates multiplicatively through highly connected clusters. In ENMs, this process is amplified by topological heterogeneity and localized connectivity, causing influence to concentrate around a few structurally dominant hubs while decaying nonlinearly across the rest of the network. These hierarchical effects naturally generate *Log-Normal* to *Power-Law*–like distributions, as observed in other self-reinforcing systems.

Our findings about $EC_{avg}$ are consistent with prior studies[67–69], that demonstrated that eigenvector-based measures (such as *PageRank*—a network-based diffusion algorithm) in heterogeneous or scale-free networks often yield heavy-tailed distributions, reflecting the amplification of influence across interconnected hubs.

### *Importance of the Power Laws for ENMs*

Gathering all evidence, i.e., KS tests (see *Supplementary Text 6* of the *Supporting Information*), unconditional fitting, and conditional fitting, we conclude that the *Stretched Power-Law* provides the most consistent fit for the scaling behavior of $BC_{avg}$, $CC_{avg}$, and $EC_{avg}$, exhibit heavy-tailed statistical distributions. This consistent scaling behavior suggests that hierarchical organization, flow concentration, and recursive influence are fundamental organizing principles of ENM connectivity. The persistence of heavy-tailed scaling—regardless of the specific centrality metric—suggests that ENMs share universal structural properties with many real-materials, ranging from biological systems to transportation and communication infrastructures.

Note that *Power-Law* distributions and *fractals* share a key property—scale invariance, meaning they exhibit similar structure across different scales. This observation suggests the presence of self-similar organization within the ENMs. It may also suggest that the structure of the nanofiber network can be described as recursive replication of structural motifs across scales[34], and specifically of the patterns intersecting nanofibers found in kernels of varied sizes.

## Discussions

The connection between the GT descriptors identified in this work and the functional properties of ENMs is grounded in established physical principles and supported by a substantial body of literature. Although the present study focuses on structural characterization, the observed graph-theoretic features provide insights into network attributes that are known to influence mechanical, transport, and electrochemical performance. We discuss these relationships below for the three property categories most strongly affected by carbonization and CGO incorporation.

### *Mechanical Properties*

The mechanical behavior of fiber networks is strongly influenced by network topology, particularly the connectivity and centrality structure of fiber junctions—quantified by our GT descriptors. Previous studies have shown that the elastic modulus and failure strength of fiber networks depend on node degree distributions, network density, and the distribution of load-bearing pathways throughout the network[70,71]. BC, one of the primary scaling descriptors identified in this work, measures the fraction of shortest paths passing through a given node and can therefore be interpreted as a topological indicator of load concentration within the network.

Nodes with high BC often act as structural hubs that carry a disproportionate fraction of transmitted stress. Consequently, their distribution can influence whether a network exhibits localized failure around critical nodes or more distributed failure mechanisms[72,73]. The stretched power-law scaling of BC observed in our analysis therefore reflects the extent to which load-bearing pathways are hierarchically organized within the fiber network, a characteristic that may influence toughness, crack propagation, and fatigue resistance [74,75].

Carbonization is known to significantly increase the stiffness of individual PAN-derived carbon nanofibers[76,77]. However, the macroscopic mechanical response of a membrane also depends on how stresses are redistributed throughout the network. The differing effects of carbonization on the BC scaling behavior of PAN and PAN/CGO membranes therefore suggest distinct load-transfer mechanisms in the two systems, providing experimentally testable hypotheses for future mechanical studies.

### *Transport Properties: Ion Diffusion and Fluid Flux*

CC, another key scaling descriptor identified in this study, measures the average shortest-path distance between a node and all other nodes in the network. As such, it provides a topological measure of the efficiency with which information, mass, charge, or fluid may traverse a network.

Networks with higher CC values generally possess shorter and more direct transport pathways, characteristics that have been associated with improved ionic conductivity, permeability, and transport efficiency in porous and fibrous materials[78,79]. The scaling behavior of CC with network size therefore contains information about how transport efficiency evolves across spatial scales, a consideration that is particularly relevant to applications involving filtration, energy storage, and electrochemical devices.

The relationship between graph-theoretic centrality measures and transport phenomena has been demonstrated in a variety of networked materials. Papadopoulos et al. showed that betweenness and closeness centrality distributions in granular networks are associated with stress propagation and force-chain formation[47]. Wu et al. demonstrated that GT descriptors extracted from SEM images of nanowire networks correlate with electrical conductivity[50]. Similarly, Reyes-Martinez et al. reported that betweenness centrality can be used to identify stress propagation pathways in lattice structures[46]. Within this context, our work extends these concepts to electrospun nanofiber membranes and identifies stretched power-law scaling as a characteristic descriptor of their network organization.

### *Electrochemical Properties: Capacitance and Charge Storage*

Both CGO incorporation and carbonization are widely used strategies for enhancing the electrochemical performance of carbon nanofiber-based electrodes[9,11]. EC, the third primary scaling descriptor identified in this work, measures the influence of a node based not only on its connectivity but also on the connectivity of its neighboring nodes.

From an electrochemical perspective, high-EC nodes belong to highly interconnected subnetworks that may facilitate charge transport and improve access to electrochemically active regions. Consequently, the spatial distribution and scaling behavior of EC provides a topological description of how conductive pathways are organized throughout the membrane.

The stretched power-law scaling of EC observed in this study may therefore serve as a structural fingerprint of the multiscale organization of interconnected conductive regions. Because electrochemical performance depends strongly on the accessibility and connectivity of active surface area, these topological characteristics may be relevant to properties such as specific capacitance, charge-transfer efficiency, and rate capability[80,81]. Future studies combining GT analysis with direct electrochemical measurements could further establish quantitative structure–property relationships linking network topology to device performance.

# Conclusions

The GT analysis demonstrates that graph representations can effectively distinguish structurally similar but chemically or physically different electrospun membranes. By modeling networks extracted from SEM images and analyzing the scaling behavior of their GT descriptors, we differentiate seemingly similar carbonized from non-carbonized membranes. This methodology can potentially provide a generalizable tool for the structural characterization of fibrous materials, whether manufactured or biological.

Our work is the first to successfully capture and describe the microscopic structural networks of PAN, PAN/CGO, and their carbonized counterparts, identifying subtle differences that are nearly indistinguishable using a simple set of classical GT parameters taken for a specific scale. Instead, the analysis of the scaling laws for centrality parameters reveals that carbonization at 900°C enhances structural network formation in non-doped PAN membranes, whereas it reduces this effect in doped PAN/CGO membranes.

The approach is likely to be universally applicable and can be extended beyond electrospun membranes to other types of porous or fibrous materials, including scaffolds, composites, and bioinspired architectures. While our study focuses on 2D image-based graphs, we acknowledge the potential and importance of expanding this methodology into three-dimensional graph analysis—especially for structures characterized using tomography or other volumetric imaging techniques. This would allow for even richer structural insights and a more complete representation of connectivity, porosity, and anisotropy in complex engineered materials.

# Experimental and Computational Methods

## Preparation of PAN and CGO Nanofiber Membranes

Two electrospinning solutions were prepared. The first consisted of 10 wt./v% polyacrylonitrile (PAN, molecular weight approximately 150,000 g/mol) dissolved in $N,N$-dimethylformamide (DMF). The second solution was prepared in the same manner but contained an additional 0.1 wt./v% coal-derived graphene oxide (CGO), resulting in a PAN/CGO composite solution.

Both solutions were magnetically stirred until homogeneous and subsequently loaded into polypropylene syringes for electrospinning. Needle-based electrospinning was performed at a relative humidity of 40%, ambient temperature of 22 ± 1 °C, flow rate of 0.5 mL $h^{-1}$, needle voltage of +20 kV, collector voltage of −5 kV, and collector rotation speed of 200 rpm. Nanofibrous membranes were collected on a rotating drum wrapped with non-stick coated paper to facilitate membrane removal.

The resulting membranes were thermally treated in a tube furnace. Oxidative stabilization was performed at 250 °C for 3 h in ambient air, followed by carbonization at 900 °C for 1 h under a nitrogen atmosphere. During thermal treatment, membranes were sandwiched between graphite plates to maintain dimensional stability and promote uniform heat distribution.

Four membrane types were produced: PAN, PAN/CGO, carbonized PAN, and carbonized PAN/CGO. All samples were fabricated under identical environmental and processing conditions. Consequently, any structural differences identified through the GT scaling-law analysis can be attributed to differences in composition (PAN versus PAN/CGO) and thermal treatment (carbonization) rather than variations in electrospinning conditions.

## SEM Imaging

Membrane morphology was investigated using a Zeiss Gemini 500 field-emission scanning electron microscope (FEGSEM). Secondary electron images were acquired using the In-Lens SE detector. An accelerating voltage of 2–3 kV was employed to minimize charging effects, reduce beam damage, and improve surface sensitivity through a smaller beam–sample interaction volume. Aperture sizes between 15 and 30 μm were used to optimize the signal-to-noise ratio, while the working distance was maintained between 3.5 and 4.1 mm.

For low-magnification imaging, the Everhart–Thornley secondary electron detector was used at an accelerating voltage of 20 kV, a working distance of 9.7–9.8 mm, and a 60 μm aperture.

## Mounting of Membranes

Membranes were carefully cut to avoid disturbing fibers within the region of interest and mounted onto 10 mm aluminum pin-type SEM stubs using 9 mm conductive carbon adhesive tabs. These double-sided conductive discs provided both high conductivity and a smooth mounting surface.

To establish an electrical pathway between the membrane surface and the aluminum stub, three to four small deposits of Leit-C™ CCC conductive carbon cement were applied at the membrane edges[82]. To prevent the carbon cement from being drawn into the membrane through capillary action, a small amount was first removed from the container and allowed to partially dry until approximately 70–80% of the solvent had evaporated, thereby increasing its viscosity before application.

Mounted samples were subsequently dried overnight in a SPI-Dry specimen storage box prior to coating and SEM imaging.

## Coating of the Samples

The primary purpose of coating the samples is to prevent electron charging, which can obscure fine topographical details and degrade SEM image quality. Traditionally, several conductive coating materials have been used for SEM imaging. Gold (Au) and Gold–Palladium (Au/Pd) are among the most common; however, their grain sizes are relatively large, approximately 10–12 nm for Au and 4–8 nm for Au/Pd. For high-resolution imaging, Chromium (Cr) and Iridium (Ir) are generally preferred because of their much smaller grain sizes, typically in the range of 1–2 nm84. In this study, Ir was selected for this reason.

However, we found that Ir coating alone was insufficient to eliminate charging in electrospun fiber matrices. The highly porous fiber network can act as a trap for accumulated electrons, resulting in localized charging effects. Carbon evaporation, which is more commonly employed in TEM sample preparation, provides an effective solution because amorphous carbon particles are typically smaller than 0.5 nm and can penetrate deeper into nanopores and confined spaces within nanostructured materials than evaporated metal coatings.

All membranes were coated using a Quorum Q300T Plus turbomolecular-pumped sputter and carbon coater equipped with a thin-film thickness monitor. Samples were first coated with a 1.0–1.5 nm amorphous carbon evaporated layer, followed by a 1 nm Ir coating. This coating strategy was sufficient in most cases to suppress charge accumulation while minimizing the impact on nanoscale structural measurements. Although effective in most cases, occasional charging was still observed under low-kV imaging conditions, as illustrated in **Figure 1c**. Repeating the coating procedure would largely eliminate this issue; however, it would also increase the apparent fiber diameter by an additional 2.0–2.5 nm.

Following graphitization, the electrical conductivity of the membranes increased substantially. Consequently, only a 1 nm Ir coating was required for imaging the graphitized samples, primarily to improve the signal-to-noise ratio while minimizing any influence on the measured nanostructure.

## SEM-Based Limitations

A common artifact of free-standing electrospun membranes is slight surface curvature resulting from membrane conformation to the substrate during SEM mounting. This effect is occasionally visible in the SEM images (e.g., **Figure 2**). Importantly, the graph-theoretic (GT) analysis is performed on two-dimensional projections of the fiber network. Because the kernel sizes used in our analysis are substantially smaller than the radius of curvature associated with any observable surface undulations, local flatness is effectively preserved within each kernel. Consequently, the influence of membrane curvature on the extracted GT descriptors is expected to be minimal.

To further illustrate the three-dimensional morphology of the membranes, a representative SEM cross-sectional image of a carbon nanofiber membrane is provided in *Supplementary Text 3* of the *Supporting Information*.

## Environmental Conditions During Electrospinning

### *Controlled Conditions*

It is well established that humidity, temperature, and airflow are among the most influential environmental parameters governing ENM morphology. Humidity affects solvent evaporation rate, fiber diameter, and surface porosity: higher humidity slows solvent evaporation and can promote pore formation on fiber surfaces through breath-figure mechanisms, whereas lower humidity accelerates solvent removal and generally produces smoother, denser fibers[83–85]. Temperature influences solution viscosity and surface tension, thereby affecting jet stability and the resulting fiber diameter distribution[86,87]. Similarly, airflow and air turbulence can alter the whipping instability of the electrospinning jet and influence the spatial distribution of deposited fibers[35,88].

During sample preparation, these environmental parameters (humidity, temperature, and airflow) were maintained at identical conditions for all four membrane types. Consequently, the structural differences identified by our GT scaling analysis can be attributed primarily to the intended compositional modifications and carbonization process rather than to variations in electrospinning conditions.

### *Environmental Stochasticity and Network Disorder*

The structural characterization of electrospun membranes is inherently challenging because the electrodynamic fibrillation process produces highly disordered, non-periodic fiber networks. Environmental factors, including humidity, temperature, airflow, and solvent evaporation rate, contribute to this stochasticity by influencing jet instability and fiber deposition patterns[83–89].

Our GT scaling-law framework was developed specifically to characterize such complex, disordered structures. Unlike conventional approaches that rely on periodicity or long-range order, the proposed methodology quantifies how GT descriptors evolve across spatial scales. The observed stretched power-law behavior of the centrality measures therefore reflects the correlated disorder produced by the electrospinning process, including its sensitivity to environmental conditions. This behavior provides a structural signature encoded in the scaling exponents ($\alpha$, $\beta$, $\lambda$) that is difficult to capture using traditional descriptors.

This concept is analogous to the role of fractal dimension as a universal morphological descriptor: it characterizes self-similar structures irrespective of the specific physical mechanisms, including environmental variability, that generated them[90,91].

### *Generalizability of the Framework*

Although this study focuses on electrospun nanofiber membranes, the proposed methodology is not tied to a specific fabrication route or set of environmental conditions. The framework operates directly on graph representations extracted from SEM images and is therefore applicable to a broader class of network-like materials, including biological tissues, aerogels, carbon nanotube networks, and other disordered fibrous systems, none of which share the same fabrication conditions or environmental sensitivities as ENMs.

This is a key strength of the image-based GT approach: the structural fingerprint encoded in the scaling laws is an intrinsic property of the network topology rather than the fabrication route used to generate it[31,32].

### *Scope for Future Work*

We acknowledge that a systematic investigation of environmental variables, including humidity, temperature, airflow, and collector geometry, represents an important direction for future research. Such studies would enable direct mapping between fabrication conditions and GT scaling parameters, potentially establishing quantitative process–structure relationships for electrospun membranes. The methodology introduced here provides a multiscale structural framework that could facilitate such investigations.

Recent studies have begun to establish correlations between specific environmental parameters and fiber morphology[92,93]. The GT scaling-law approach provides a rigorous multiscale structural metric that could help extend these correlations into quantitative process–structure relationships, thereby advancing the predictive engineering of electrospun membranes.

## Scaling Law Methodology

The procedure comprises the following four key steps:

### 1. *Multiscale Image Segmentation*

To capture structural information at multiple spatial resolutions, we analyze the SEM image using a range of kernel sizes. At each resolution level, the SEM image (of dimensions $H \times W$ pixels) is partitioned into multiple overlapping or non-overlapping kernels (square segments) of size $N_i \times N_i$ pixels, where $N_i < H$ and $N_i < W$. The total number of kernel sizes, denoted by $K$, is defined by the user. For each kernel index $i \in \{1, \cdots, K\}$, the kernel size $N_i$ is computed using the following formula:

$$N_i = integer\left((W - 10) * \left(1 - \frac{i}{K}\right)\right) \quad [10]$$

where $W$ is the width of the original image. This allows for linear downscaling, but the formula can be replaced by any user-defined function (e.g., exponential decay or stochastic sampling).

For each kernel size $N_i$, the user specifies the number of image segments $x$ to extract at random (overlapping/non-overlapping) locations within the image. Thus, the total number of image segments is $x \times K$ For instance, with $x = 4$ and $K = 5$, A total of 20 image segments is generated.

### 2. *Graph Construction from Image Segments*

Each image segment is treated as an independent SEM image and binarized. The binarized segment is skeletonized and converted into a graph (also known as *mini-graph*) using the *StructuralGT* software[1]. The graph encodes fiber intersections as nodes and connections as edges. *StructuralGT* methodology was initially proposed by Vecchio et., al.[32]

---

[1] https://pypi.org/project/sgtlib/

### 3. *Computation of GT Descriptors from Graph Segments*

For each mini-graph obtained from independent image kernels, a suite of GT descriptors is computed, including *Node Count*, *Edge Count*, *Average Degree*, *Graph Density*, *Average Betweenness Centrality, Average Closeness Centrality, Average Eigenvector Centrality, Assortativity Coefficient,* and *Average Clustering Coefficient.*

For each kernel size $N_i$, we extract $x$ image kernels from random locations within the high-resolution SEM image and compute the corresponding descriptors for each mini-graph. Thus, for every kernel size $N_i$, we obtain the mean and standard deviation of each descriptor, allowing assessment of their statistical significance. In principle, low standard deviation is expected, as random kernels from the same SEM image should yield structurally similar graphs.

### 4. *Scaling Law (or Multiscale) GT Analysis*

Classical GT analysis evaluates descriptors from the entire high-resolution SEM image. In contrast, *multiscale GT analysis* examines how these descriptors evolve across kernels of progressively increasing size (kernels are generated through segmentation of the high-resolution SEM image). As shown in **Figure S4** in the *Supplementary Text 2* of the *Supporting Information*, *Node Count* increases markedly with *Kernel Size*, serving as a direct proxy for network growth.

*Multiscale GT analysis* treats *Node Count* as the independent variable representing network size. Each GT descriptor (e.g., *Average Betweenness Centrality*) is evaluated as a dependent variable whose behavior is tracked across network sizes. This approach reveals how structural organization changes with network size and enables targeted multiscale analysis of the fiber network.

# Supporting Information

Supporting Information includes the following: *Graphite Structure; Supplementary Comments; Supplementary Figures*.

## Code and Software Availability

The Python source code implementing the proposed methods is publicly available on GitHub at: https://github.com/owuordickson/structural-gt. A versioned release is archived under Owuor39 to support citation and ensure reproducibility.

For ease of installation and reuse, the library is also distributed as a Python package via the Python Package Index (PyPI): https://pypi.org/project/sgtlib. This packaging explains the concise code snippets presented in the manuscript, as core functionalities are imported directly from the library.

All methods introduced in this work are fully accessible in the repository. In particular, the implementation of the scaling analysis is provided in the functions **compute_scaling_data()** and **plot_scaling_behavior()**, available at: https://github.com/owuordickson/structural-gt/blob/main/src/sgtlib/compute/graph_analyzer.py#L1046

In addition, precompiled Graphical User Interface (GUI) applications are provided for Windows, macOS, and Linux (Debian-based) systems. These can be downloaded from the project’s GitHub Releases page: https://github.com/owuordickson/structural-gt/releases, allowing straightforward use without requiring manual installation or configuration.

To ensure full transparency and reproducibility, all source code, documented updates, packaged distributions, and executable tools used in this study are openly available through the above links. The repository includes version control, release histories, and implementation details necessary to reproduce the reported results.

## Author Information

### Corresponding Author

**Nicholas A. Kotov**—*Department of Chemical Engineering, Department of Materials Science and Engineering, Department of Biomedical Engineering, and the BioInterfaces Institute, Center of Complex Particle Systems (COMPASS), University of Michigan, Ann Arbor, Michigan 48109, United States; http://orcid.org/0000-0002-6864-5804; Email: kotov@umich.edu*

### Authors

**Dickson O. Owuor—***Department of Chemical Engineering and the BioInterfaces Institute, Center of Complex Particle Systems (COMPASS), University of Michigan, Ann Arbor, Michigan 48109, United States, and Strathmore University, School of Computing and Engineering Sciences (SCES), Nairobi, Kenya; https://orcid.org/0000-0002-0968-5742*

**Samuel Chigome**—*Nanomaterials Division, Department of Natural Resources and Materials, Botswana Institute for Technology Research and Innovation, Machel Drive, Gaborone, Botswana; https://orcid.org/0000-0002-6196-8467*

**Basadi Ncube**—*Nanomaterials Division, Department of Natural Resources and Materials, Botswana Institute for Technology Research and Innovation, Machel Drive, Gaborone, Botswana*

**Isaac N. Beas**—*Nanomaterials Division, Department of Natural Resources and Materials, Botswana Institute for Technology Research and Innovation, Machel Drive, Gaborone, Botswana, https://orcid.org/0000-0002-8636-7895*

**Stephanus H. Coetzee**—*Nanomaterials Division, Department of Natural Resources and Materials, Botswana Institute for Technology Research and Innovation, Machel Drive, Gaborone, Botswana*

## Acknowledgements

The authors are grateful for the financial support from National Science Foundation (NSF) and specifically for grant #2243104, *Center for Complex Particle Systems (COMPASS)*; grant #2317423 *Lock-and-Key Interactions of Proteins and Chiral Nanoparticles* and grant #2418861 CBET-EPSRC *Chiroptical Second-Harmonic Scattering of Nanostructures and Their Biocomplexes*.

The authors are grateful for the financial support from Royal Society of Chemistry (RSC) Researcher Collaborations Grant (C23-2385102527): *Computational and Theoretical Techniques for Electrospun Nanofiber Membrane Development*, and RSC Research Fund Grant (R21-2380821593): *Electrospun Carbon Nanofiber Membranes from Coal derived precursors*.

**Supporting Information**

# Graph Descriptors and Scaling Laws for Electrospun Nanofibrous Membranes

Dickson Owuor[1,2,3,4], Isaac Beas[5], Basadi Ncube[5], Samuel Chigome[5, *], and Nicholas Kotov[1,2,3, *]

[1] Center of Complex Particle Systems (COMPASS), University of Michigan, Ann Arbor, Michigan 48109 USA.
[2] Bionterfaces Institute, University of Michigan, Ann Arbor, Michigan 48109, USA.
[3] Department of Chemical Engineering, University of Michigan, Ann Arbor, Michigan 48109, USA
[4] Strathmore University, School of Computing and Engineering Sciences (SCES), Madaraka Estate, Nairobi, Kenya.
[5] Nanomaterials Division, Department of Natural Resources and Materials, Botswana. Institute for Technology Research and Innovation, Machel Drive, Gaborone, Botswana.

**This file includes:**

1. Supplementary Texts **1** to **6**
2. Supplementary Figures **Figure S17** to **Figure *S49***
3. Supplementary Tables **Table *S1*** to **Table *S3***

# Supplementary Texts

## Supplementary Text 1: Graphite structure

The atomic structure of electrospun carbon nanofibers is like that of graphite which consists of carbon layers arranged in a regular hexagonal pattern (**Figure S17a**). Depending on the dopant, spinnable polymer and heat treatment procedure, the layer planes in electrospun carbon nanofibers may be either turbostratic, graphitic or a hybrid structure (**Figure S17b, c**).

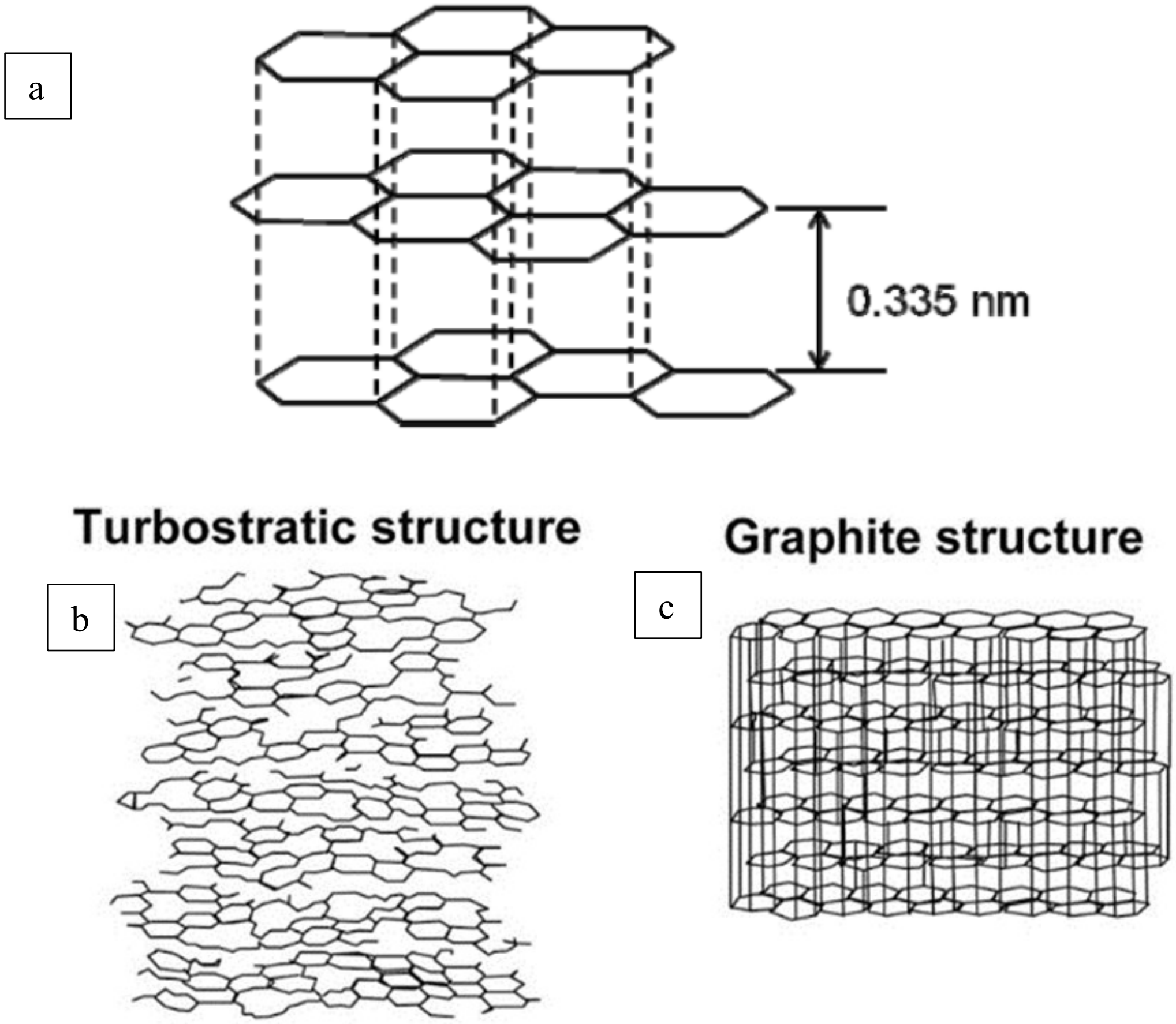

**Figure S17.** (a) The atomic structure of electrospun carbon nanofibers is like that of graphite, which consists of carbon layers arranged in a regular hexagonal pattern. (a—b) Schematic representation of turbostratic, graphitic, or a hybrid structure[1–3].

Because electrospun carbon nanofiber membranes are produced with a free-standing membrane architecture, controllable inter and intra fiber pore structure, controllable microstructure, and amenability to a wide range of functionalization approaches, their potential application areas are broad. Although it has generally been accepted that the important properties that influence the application potential of electrospun carbon nanofiber membranes depend mainly on the composition of the precursor electrospinning solution and the carbonizing processing conditions[4,5], there are still some areas that are not fully understood. The physical and chemical structural transformations that occur during carbonization via heat treatment are still not fully understood. As a result, predicting the most effective way to enhance the performance of electrospun carbon nanofibers for specific applications remains challenging. This underscores the value of graph theoretical analysis, which offers a complementary perspective to deepen our understanding.

# Supplementary Text 2: SEM images of electrospun nanofiber membranes (four samples: PAN/CGO, Carbonized PAN/CGO, PAN, and Carbonized PAN)

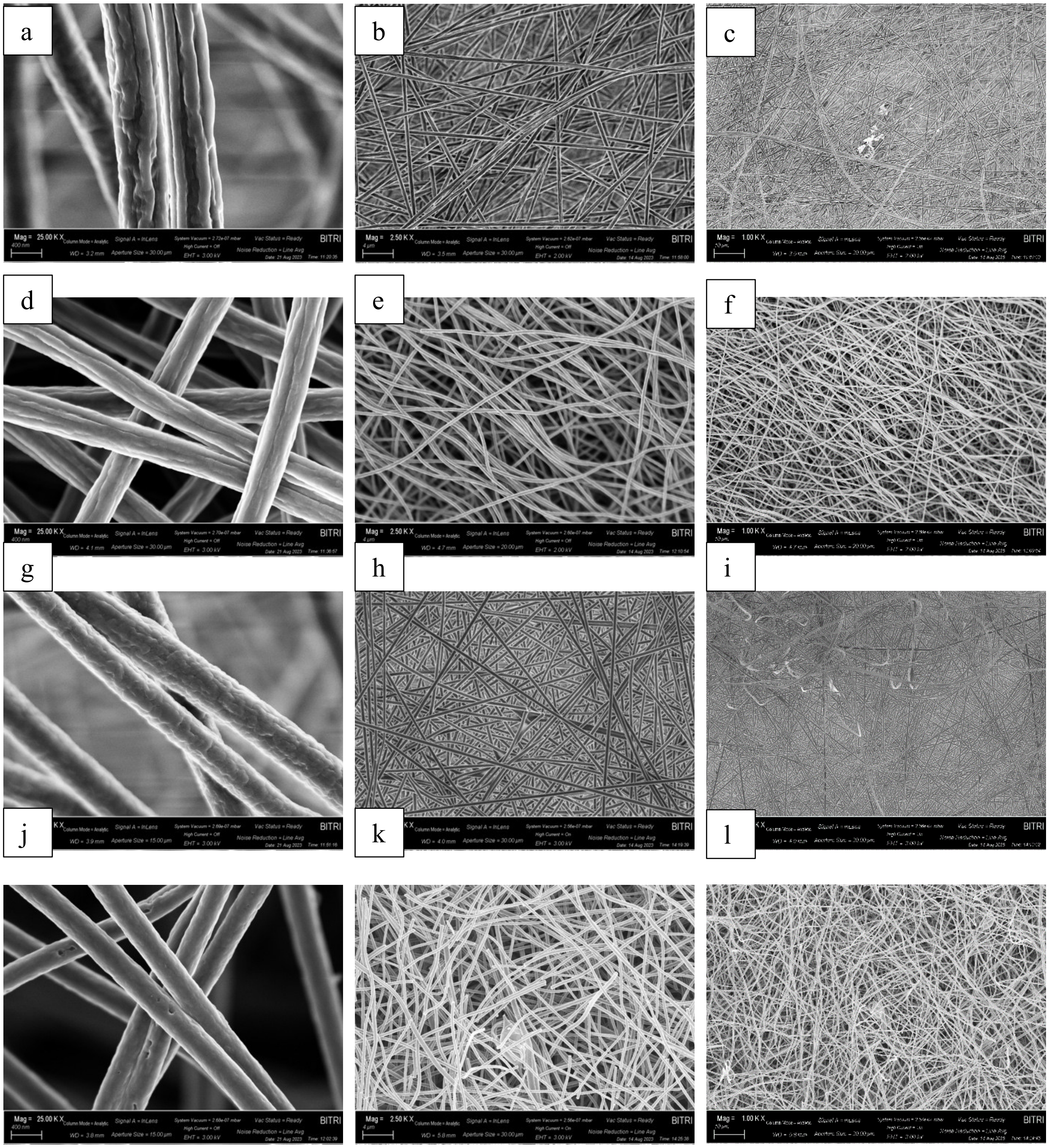

***Figure S18.*** *SEM images of electrospun nanofiber membranes: (a) – (c) PAN/CGO fibers at scales 25kX, 2.5kX and 1kX respectively; (d) – (f) Carbonized PAN/CGO fibers at scales 25kX, 2.5kX and 1kX respectively; (g) – (i) PAN fibers at scales 25kX, 2.5kX and 1kX respectively; (j) – (l) Carbonized PAN at scales 25kX, 2.5kX and 1kX respectively.*

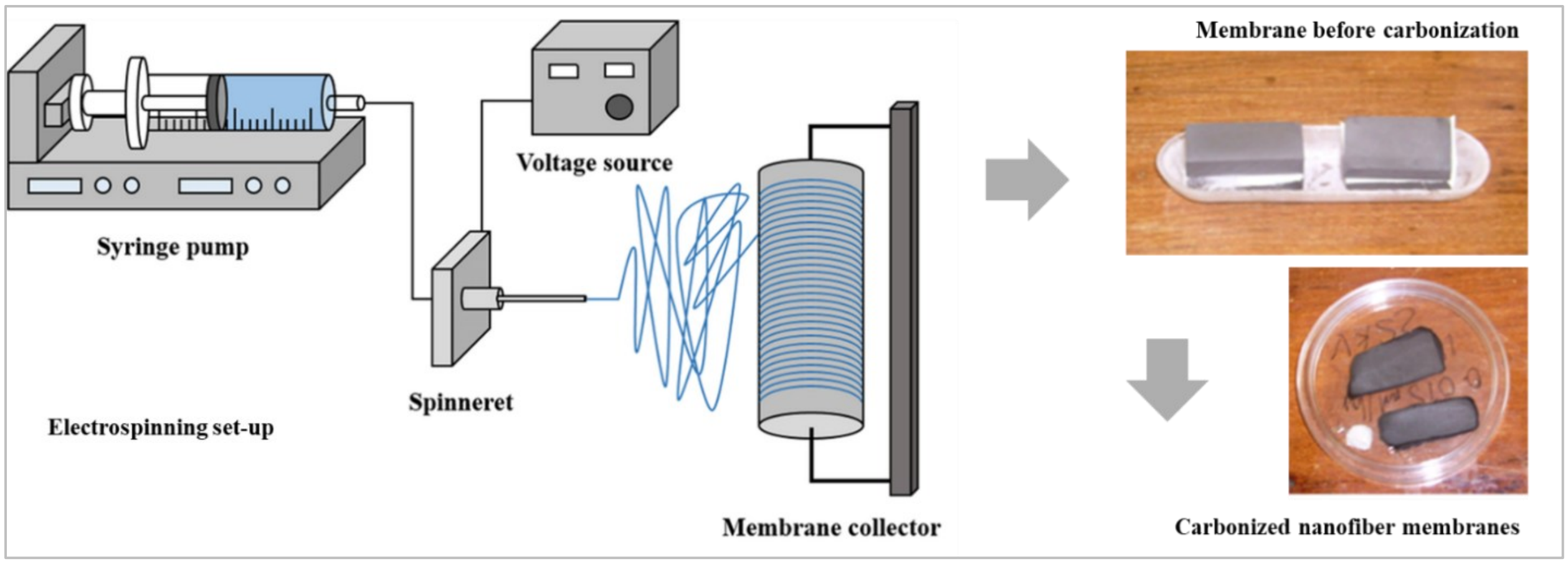

***Figure S19.*** *Flow path for electrospinning and heat treatment. Reproduced with modifications from*[6].

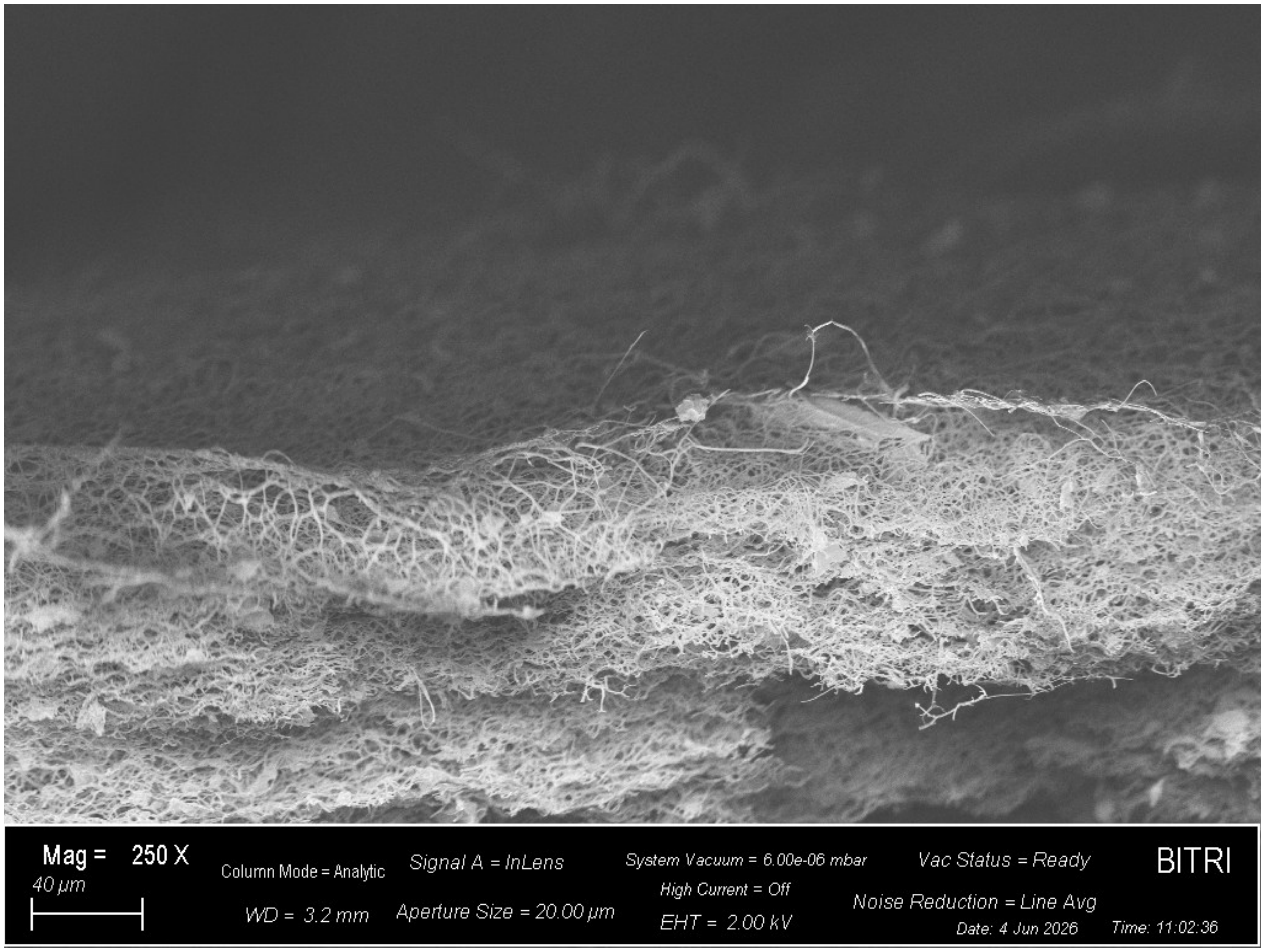

***Figure S3b:*** *1A sample carbon nanofiber membrane SEM cross-section image*

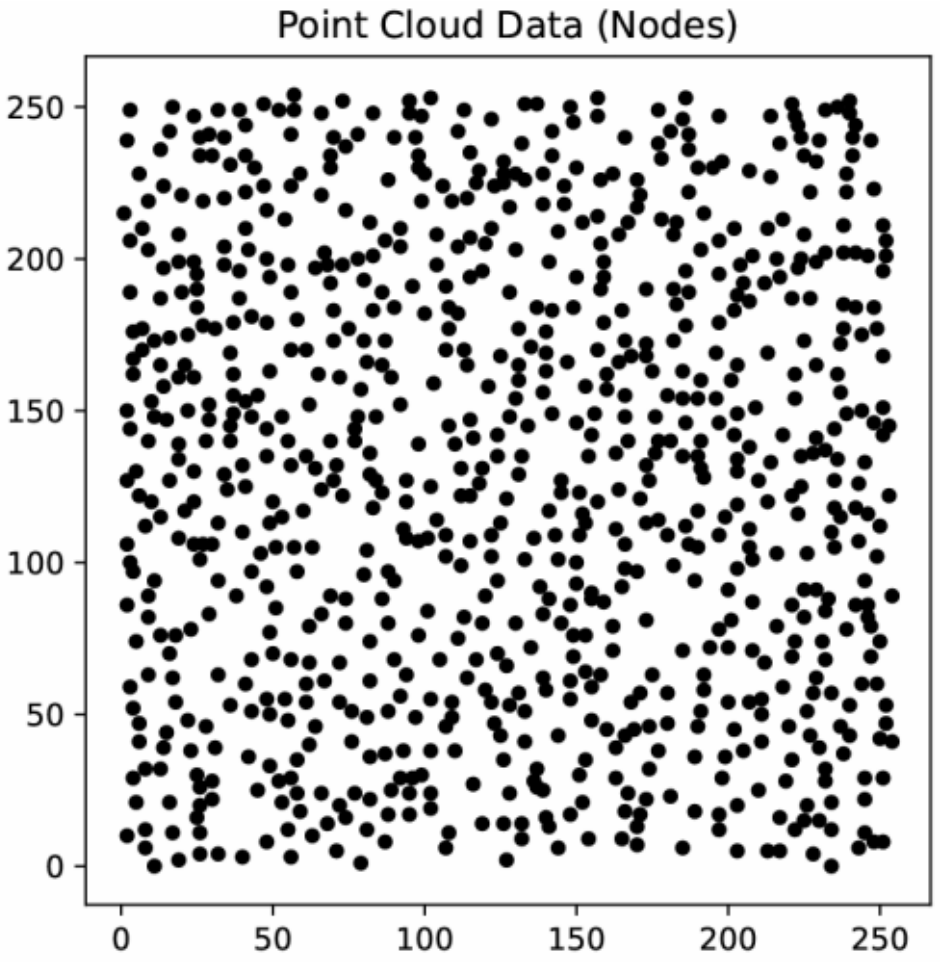

***Figure S3c:*** *Point cloud dataset from a StructuralGT graph extracted from the PAN ENM sample.*

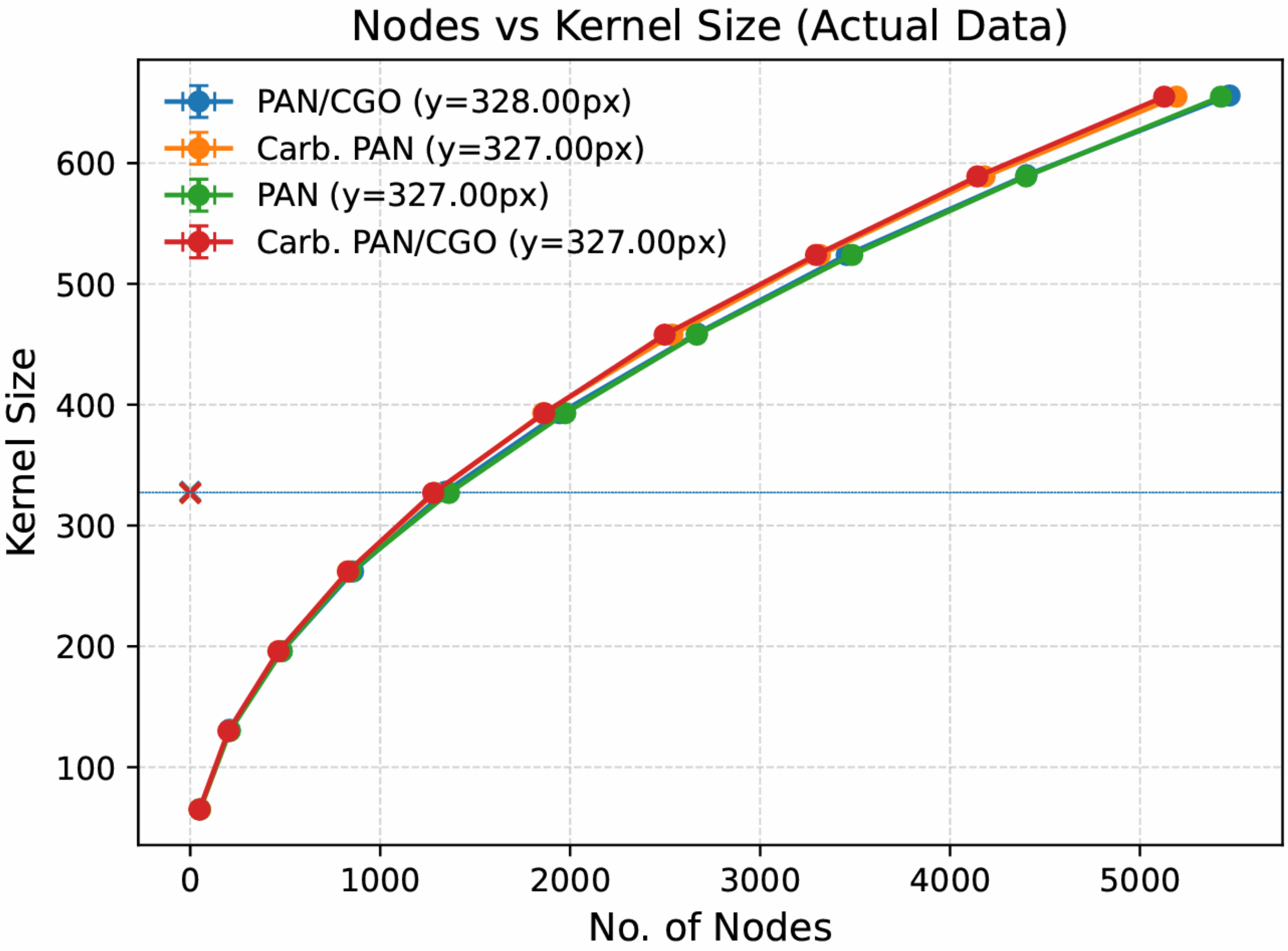

***Figure S20.*** *Plot illustrates how Node Count scales with Kernel Size across the four electrospun nanofibrous membranes (ENMs). The cross (“X”) symbol marks the optimal kernel size (in pixels) at which Node Count no longer increases proportionally with Kernel Size. For*

*PAN/CGO, the optimal scale is 328 pixels, while for PAN, Carbonized PAN, and Carbonized PAN/CGO, it is 327 pixels.*

# Supplementary Text 3: Scaling analysis error-bar plots

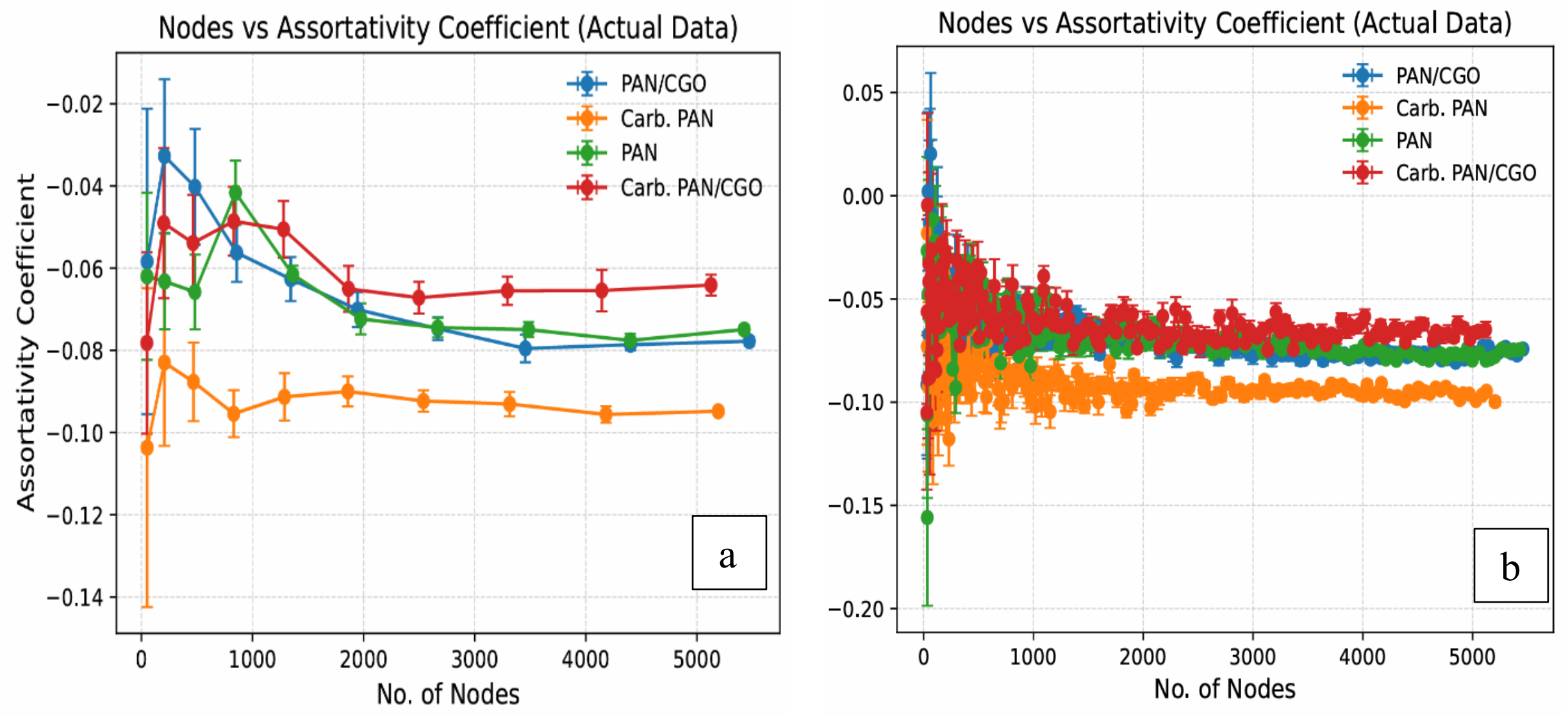

***Figure S21.*** *Scaling curves with error bars of the Average Assortativity Coefficient (ASC) versus Node Count for the four electrospun nanofibrous membranes (ENMs). (a) Scaling curves based on 10 data points, (b) scaling curves based on 200 data points. From visual inspection, the curves do not follow a power-law, exponential, or log-normal distribution. The inability to classify the curves into known distributions may suggest partial disorder in the scaling relationship between ASC and Node Count.*

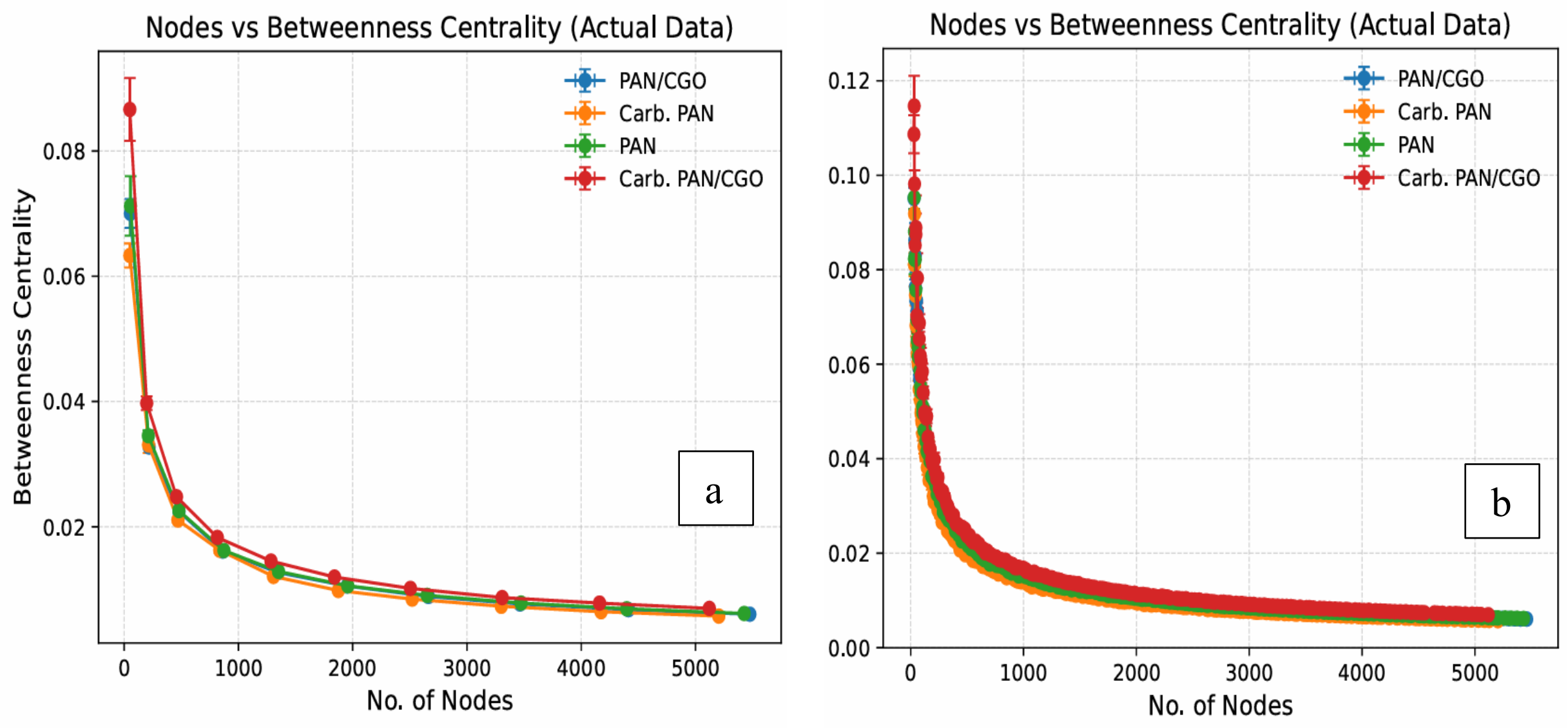

***Figure S22.*** *Scaling curves with error bars of the Average Betweenness Centrality (*$BC_{avg}$*) versus Node Count for the four electrospun nanofibrous membranes (ENMs). (a) Scaling curves based on 10 data points, (b) scaling curves based on 200 data points. Visual inspection reveals that the curves follow a log-normal distribution and not a power-law or exponential distribution.* $BC_{avg}$ *decreases only gradually as Node Count grows, indicating a stagnation of* $BC_{avg}$ *beyond a certain kernel size—suggesting that additional nodes primarily replicate existing connectivity patterns rather than introduce new structural relationships.*

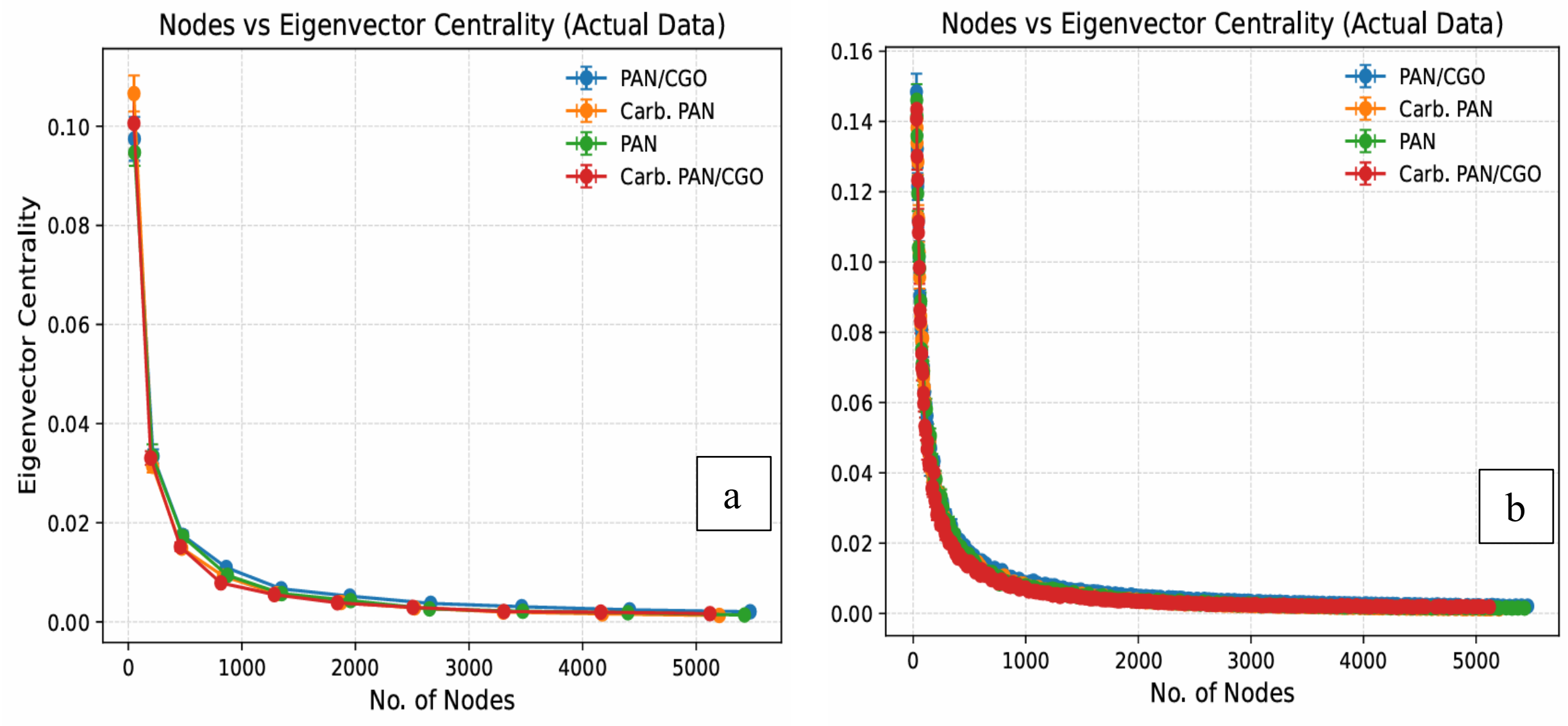

***Figure S23.*** *Scaling curves with error bars of the Average Eigenvector Centrality (*$EC_{avg}$*) versus Node Count for the four electrospun nanofibrous membranes (ENMs). (a) Scaling curves based on 10 data points, (b) scaling curves based on 200 data points. From visual inspection, the curves seem to follow a log-normal distribution and not a power-law or exponential distribution.* $EC_{avg}$ *decreases only gradually as Node Count grows, indicating a stagnation of* $EC_{avg}$ *beyond a certain kernel size—suggesting that additional nodes primarily replicate existing connectivity patterns rather than introduce new structural relationships.*

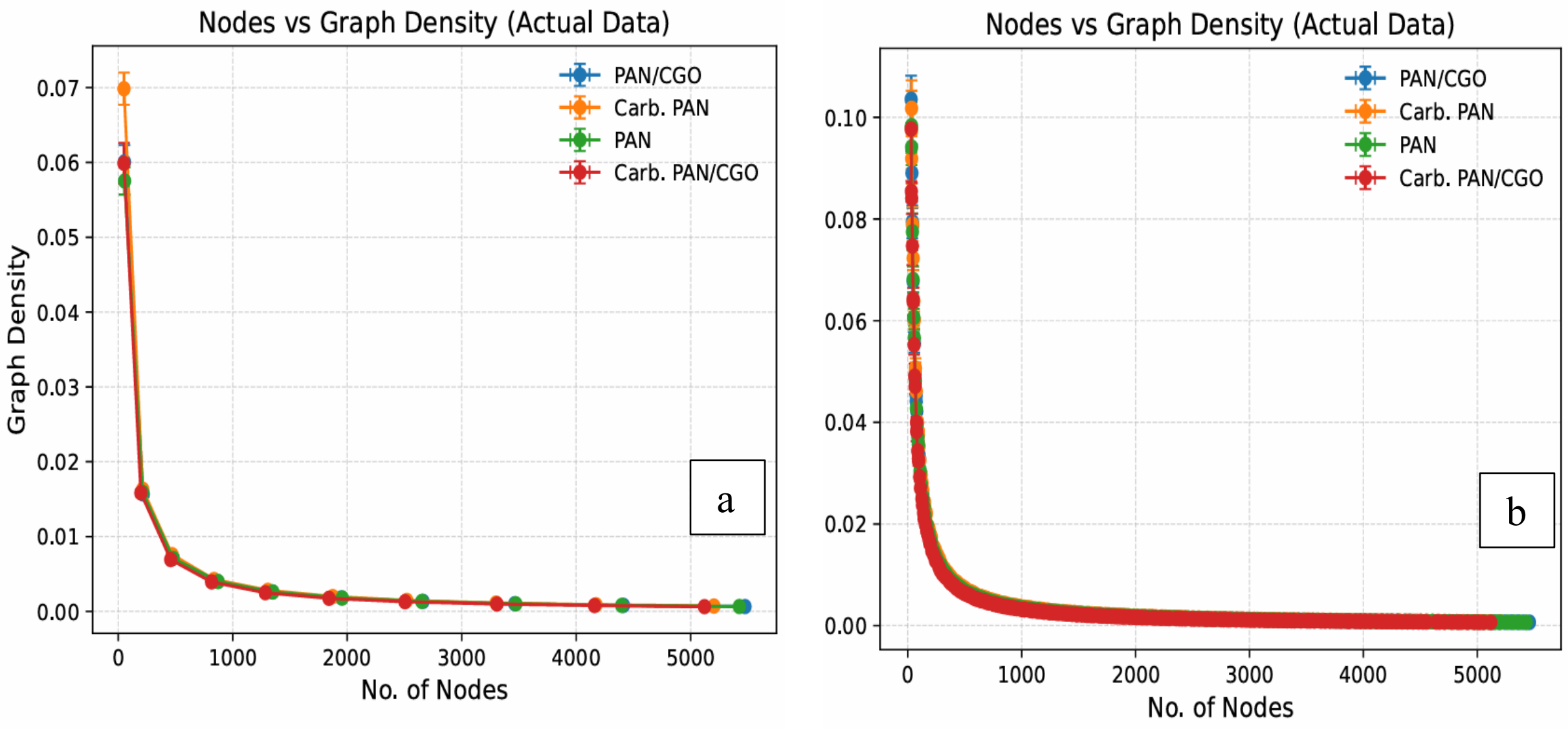

***Figure S24.*** *Scaling curves with error bars of the Graph Density (GD) versus Node Count for the four electrospun nanofibrous membranes (ENMs). (a) Scaling curves based on 10 data points, (b) scaling curves based on 200 data points. From visual inspection, the curves seem to follow a log-normal distribution and not a power-law or exponential distribution. GD decreases only gradually as Node Count grows, indicating a stagnation of GD beyond a certain kernel size—suggesting that additional nodes primarily replicate existing connectivity patterns rather than introduce new structural relationships.*

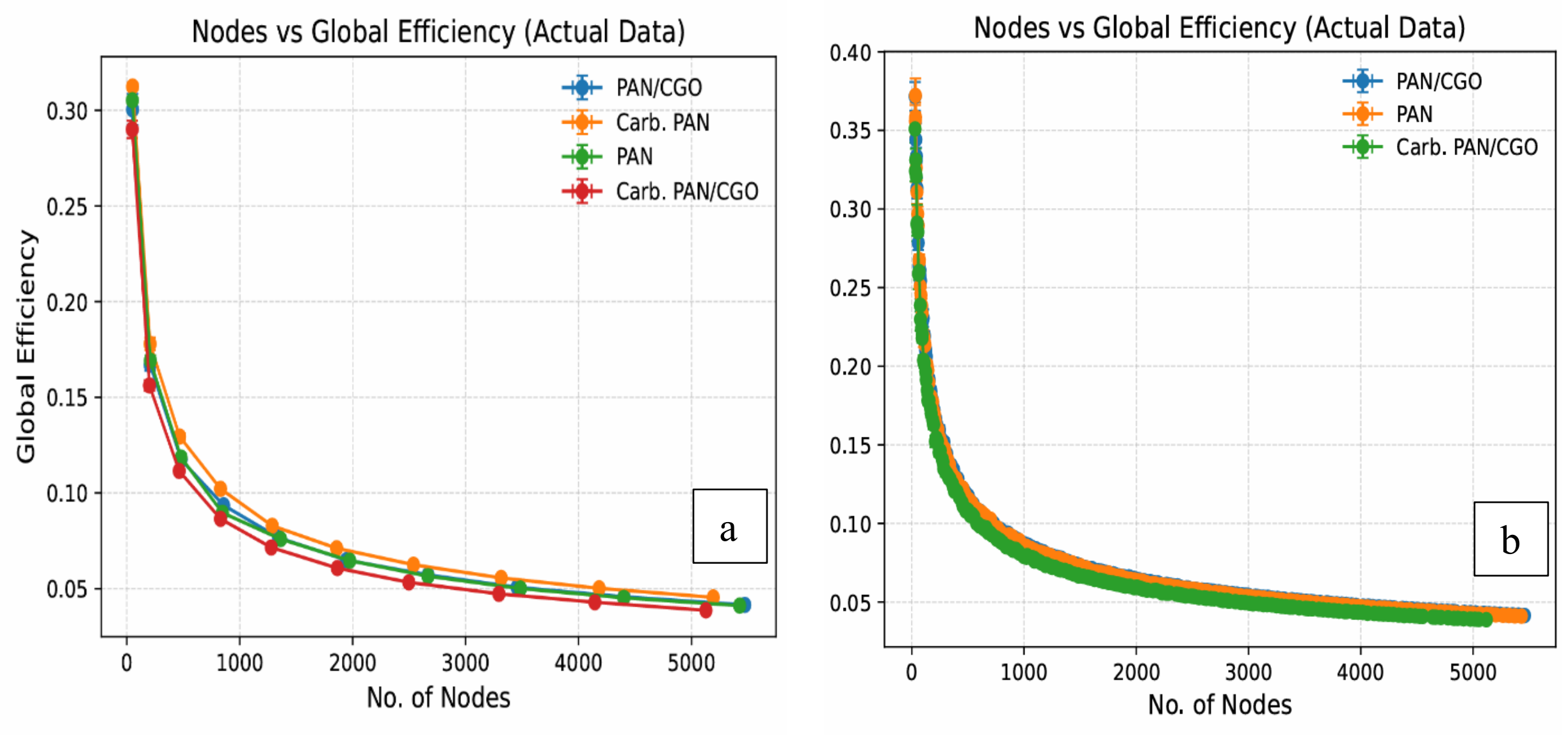

***Figure S25.*** *Scaling curves with error bars of the Global Efficiency (GE) versus Node Count for the four electrospun nanofibrous membranes (ENMs). (a) Scaling curves based on 10 data points, (b) scaling curves based on 200 data points. From visual inspection, the curves seem to follow a log-normal distribution and not a power-law or exponential distribution.*

# Supplementary Text 4: Log-scale Q-Q Plots of scaling-curves data versus theoretical values

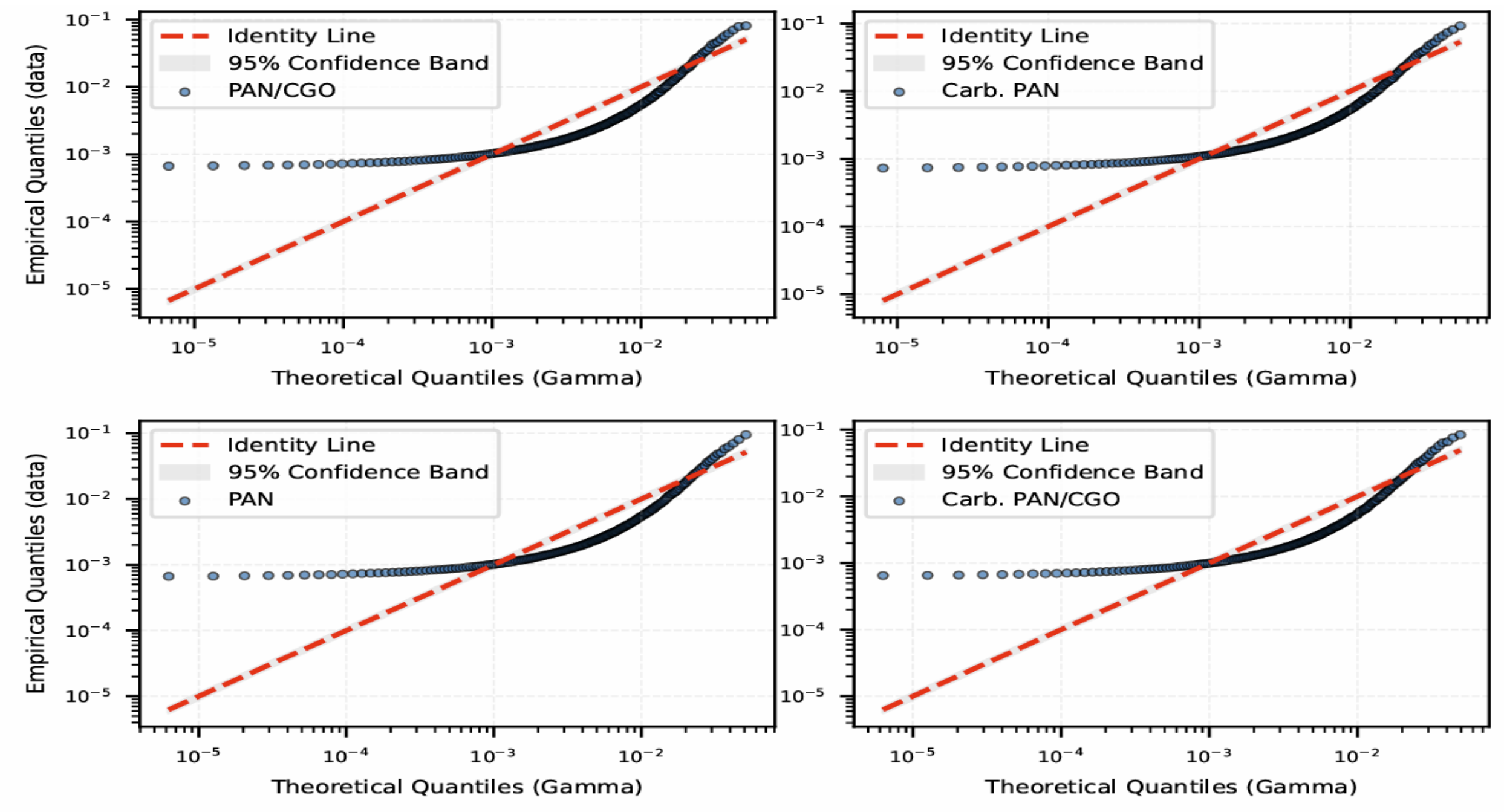

***Figure S26.*** *Log Q–Q plots for the* ***Gamma distribution*** *fitted to the scaling curves of* ***graph density*** *for the four ENMs.*

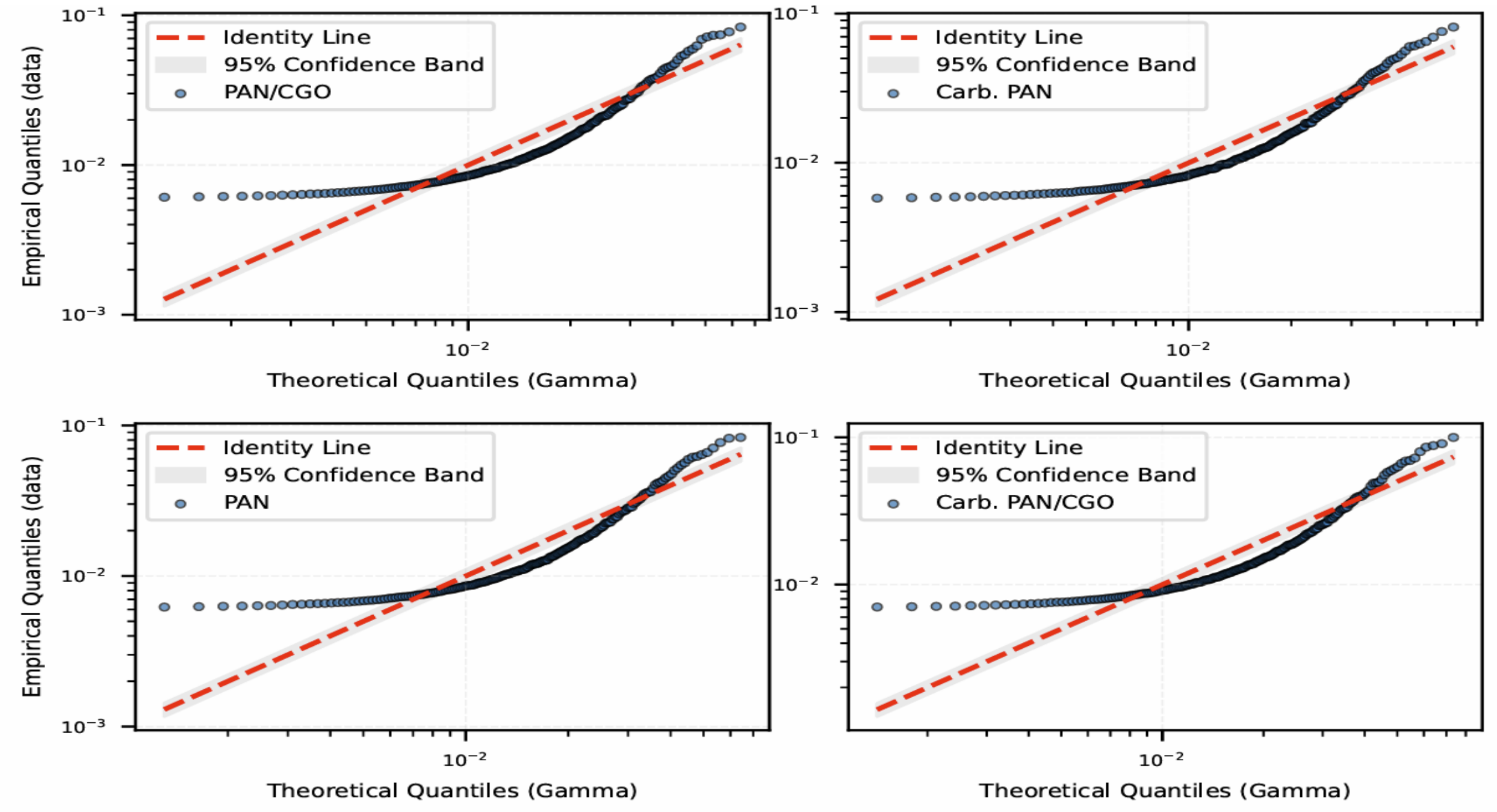

***Figure S27**. Log Q–Q plots for the **Gamma distribution** fitted to the scaling curves of **Average Betweenness Centrality** for the four ENMs.*

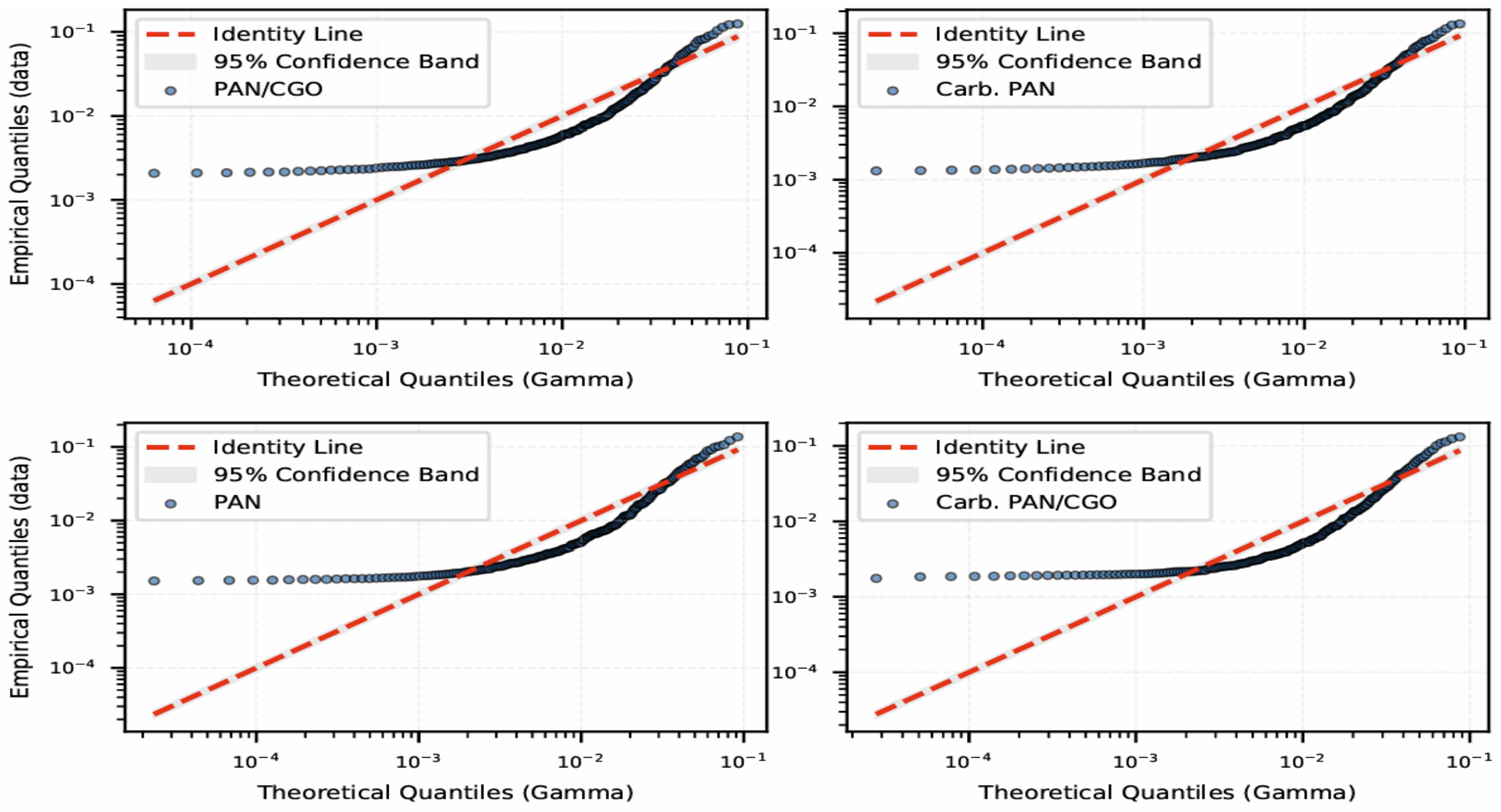

***Figure S28**. Log Q–Q plots for the **Gamma distribution** fitted to the scaling curves of **Average Eigenvector Centrality** for the four ENMs.*

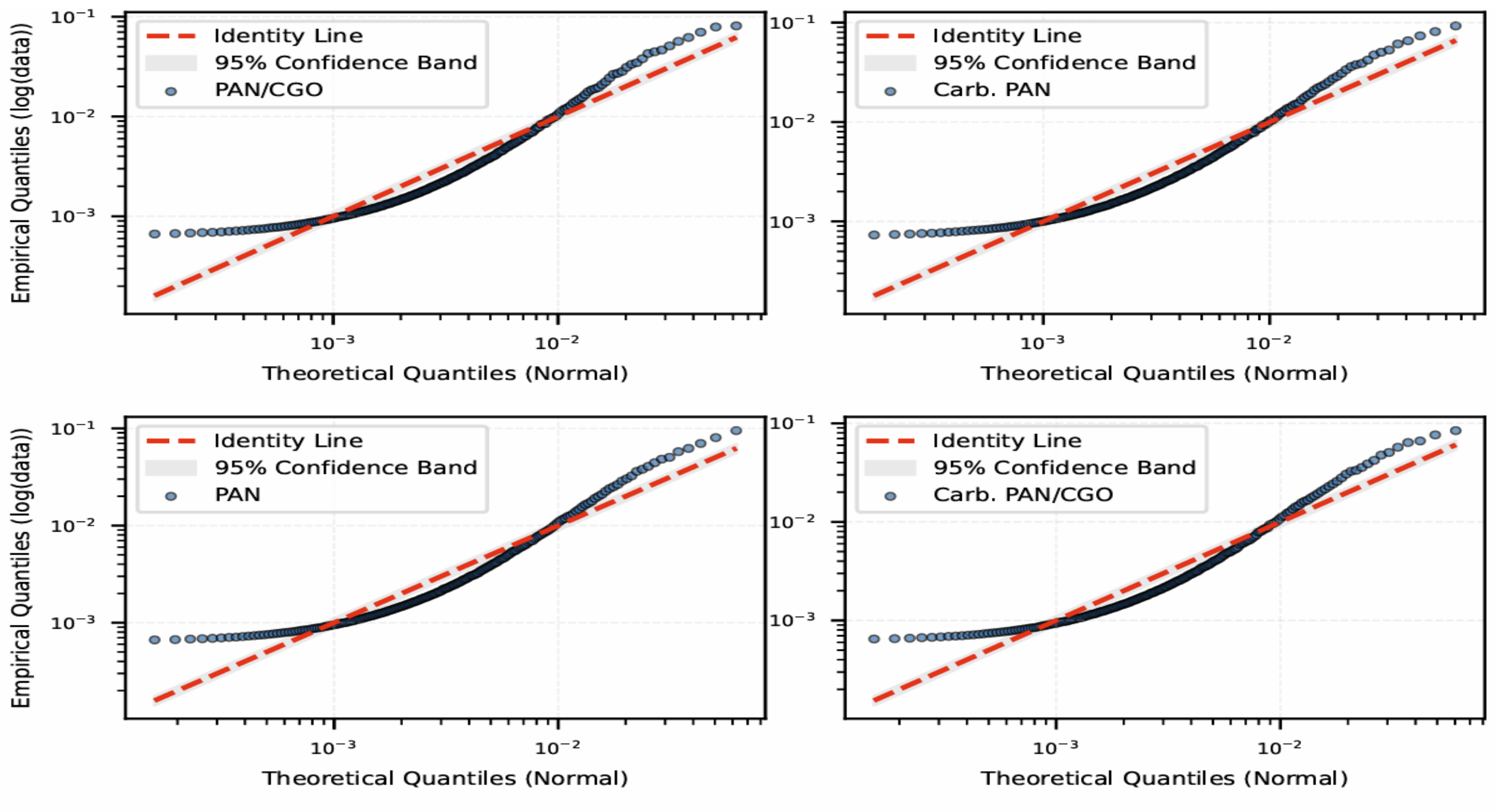

***Figure S29**. Log Q–Q plots for the **Log Normal** distribution fitted to the scaling curves of **Graph Density** for the four ENMs.*

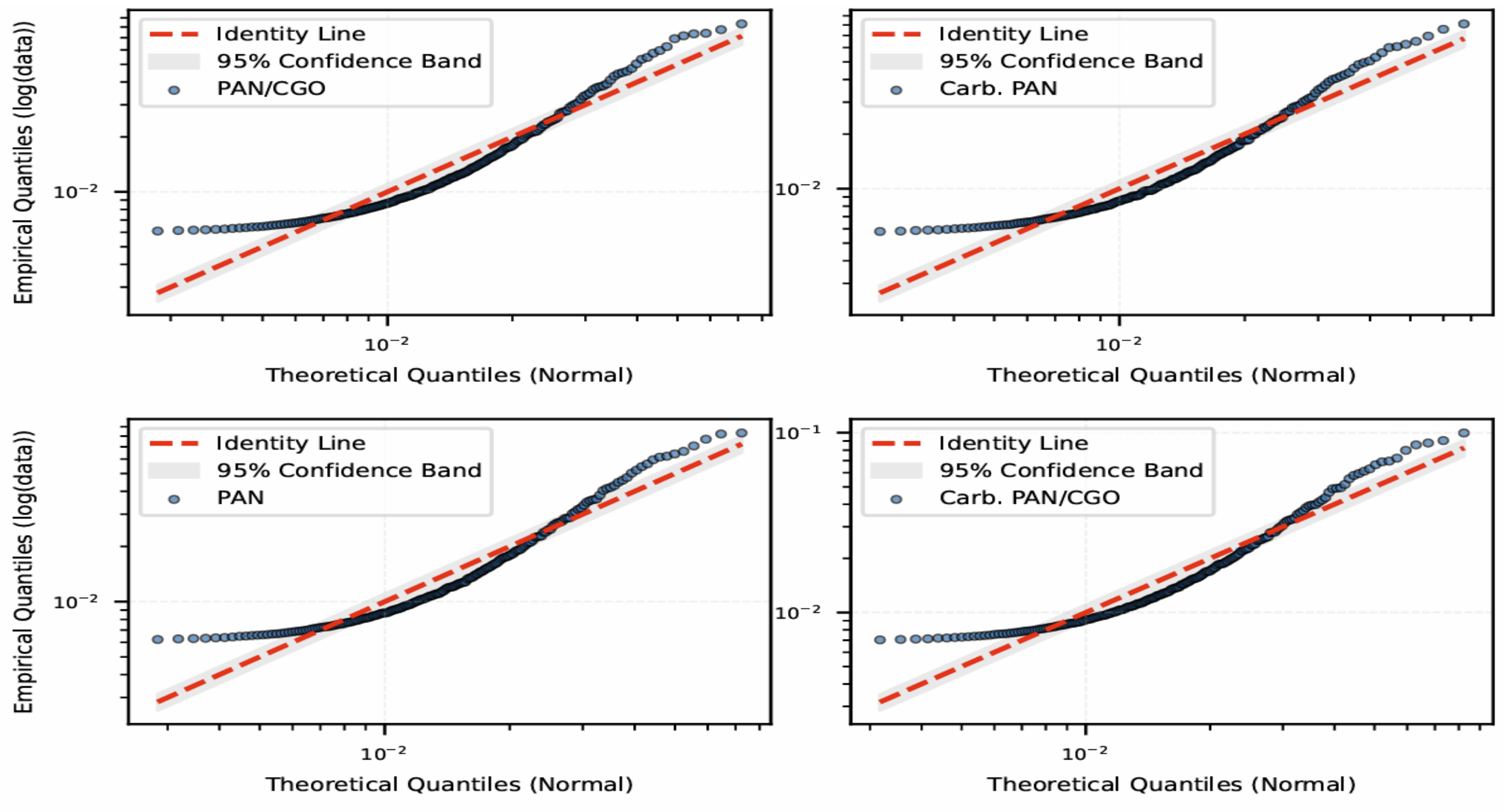

***Figure S30**. Log Q–Q plots for the **Log Normal distribution** fitted to the scaling curves of **Average Betweenness Centrality** for the four ENMs.*

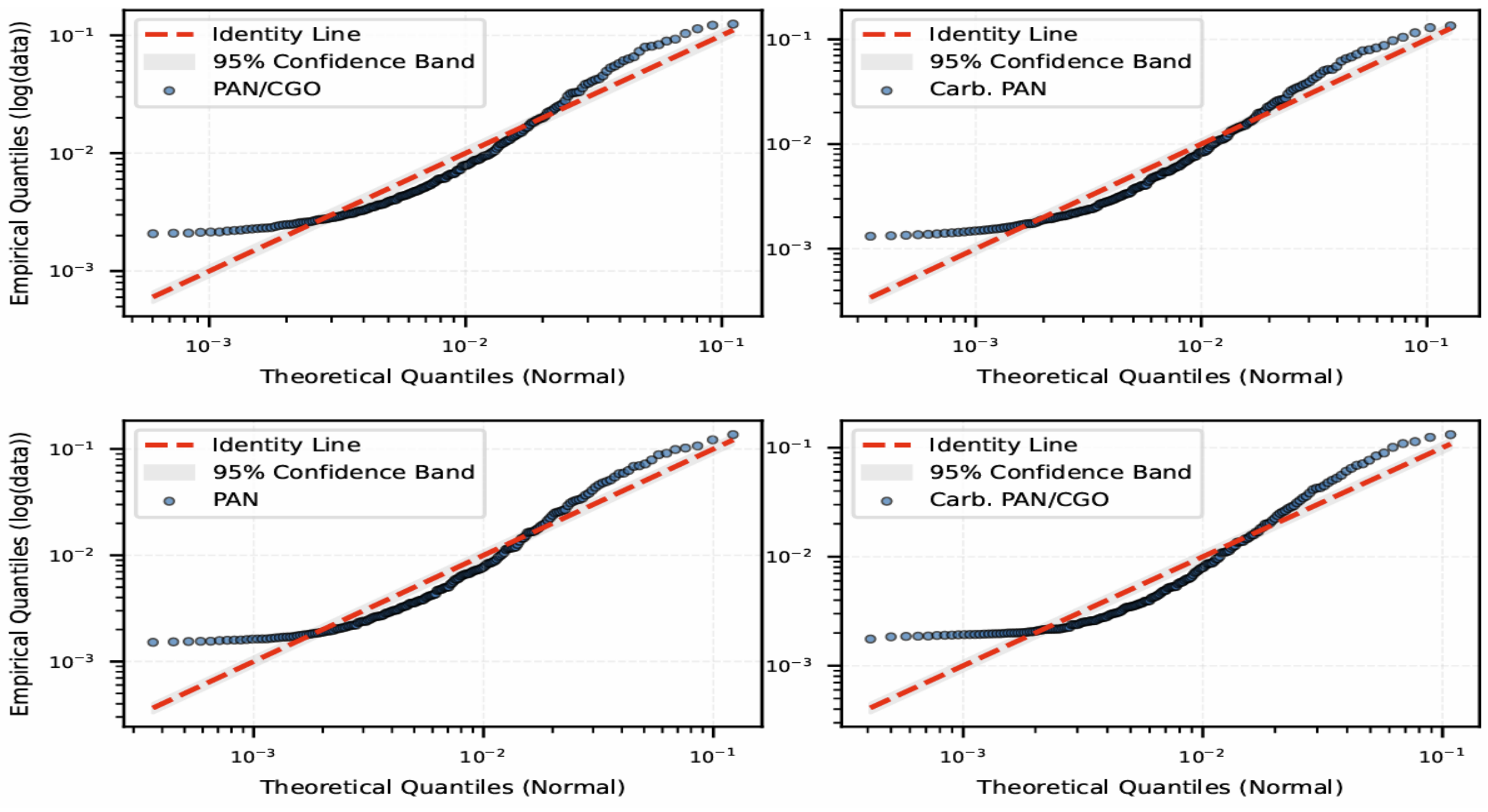

***Figure S31**. Log Q–Q plots for the **Log Normal distribution** fitted to the scaling curves of **Average Eigenvector Centrality** for the four ENMs.*

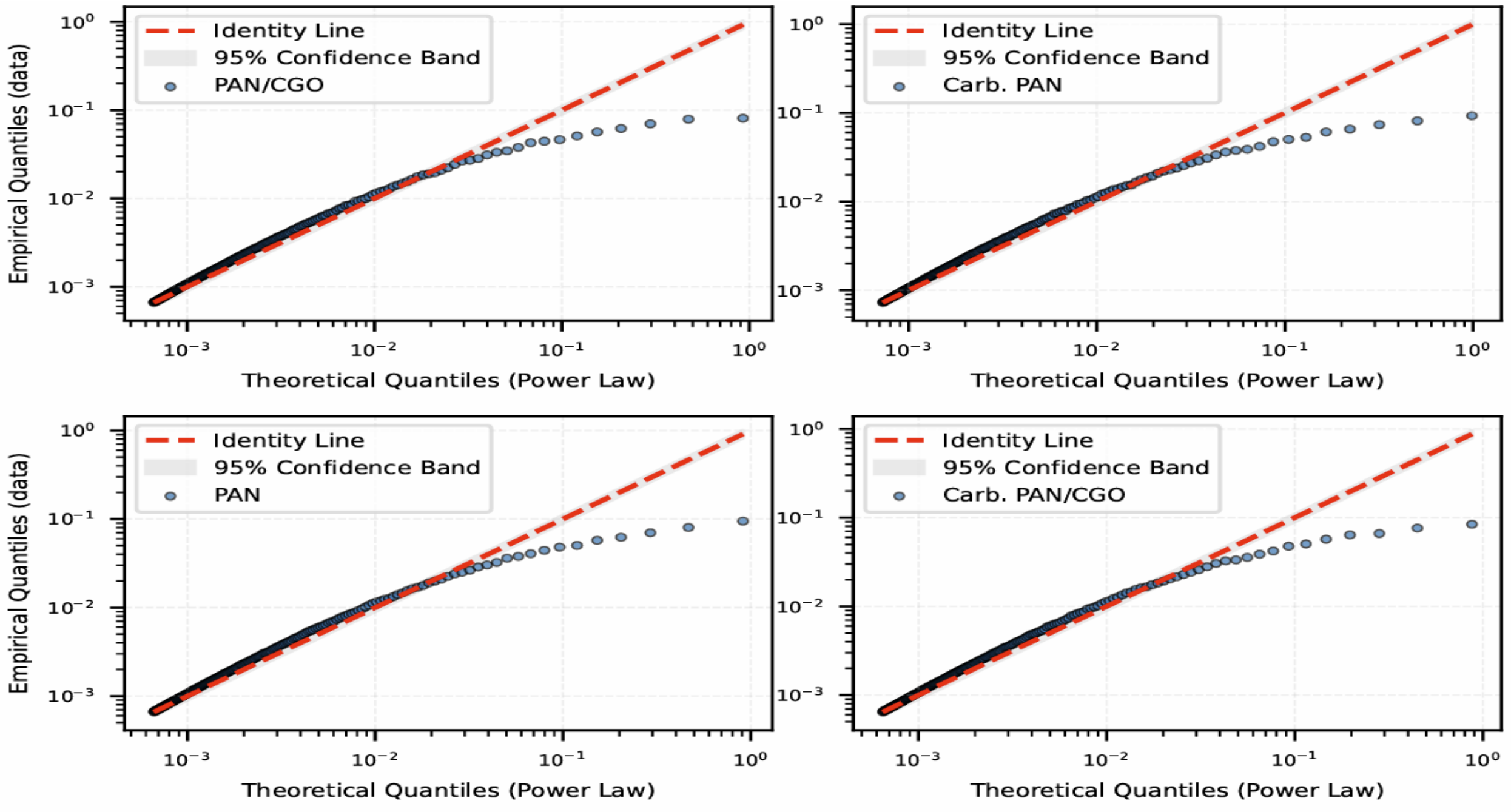

***Figure S32**. Log Q–Q plots for the **Power Law distribution** fitted to the scaling curves of **Graph Density** for the four ENMs.*

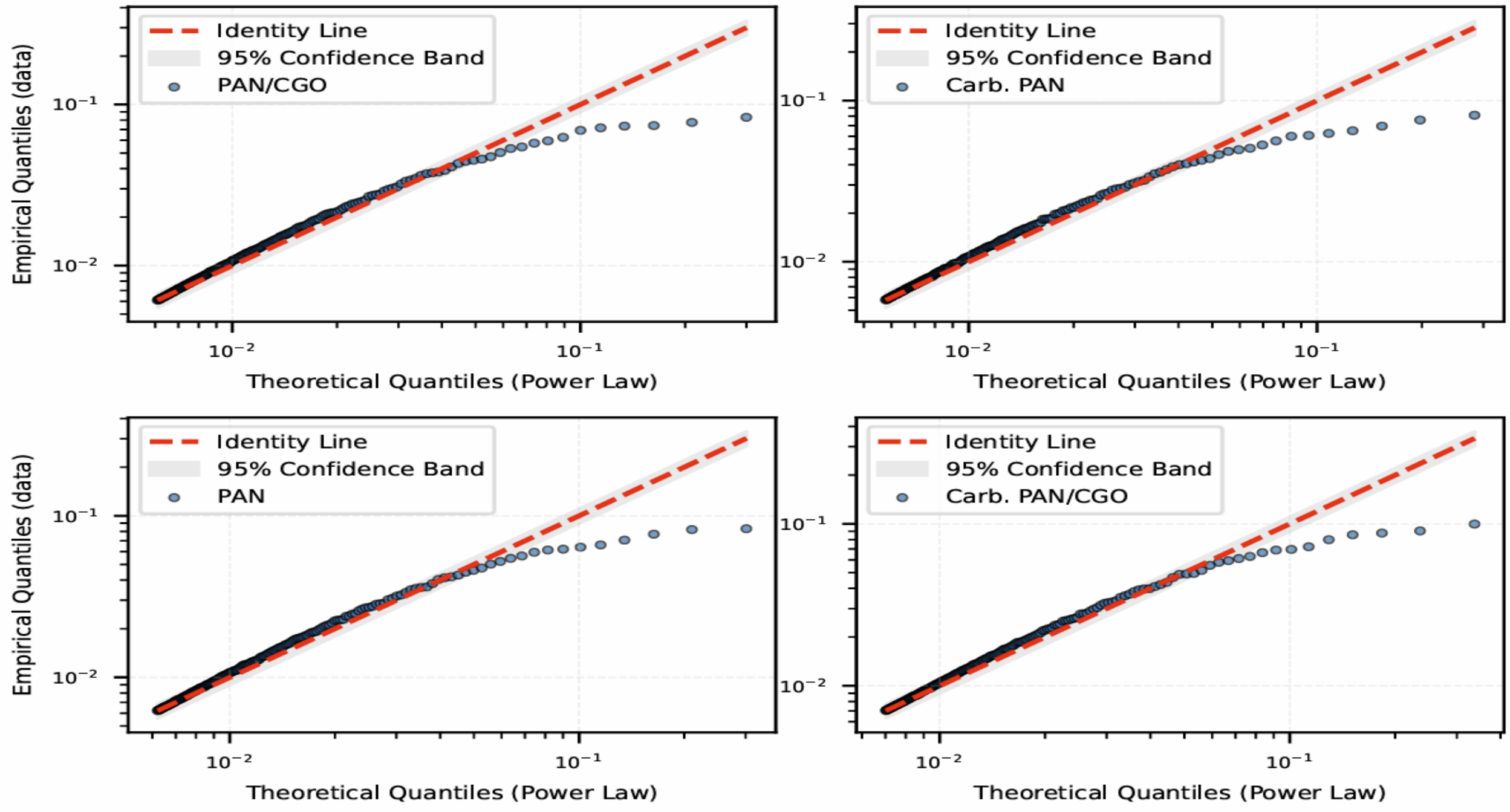

***Figure S33**. Log Q–Q plots for the **Power Law distribution** fitted to the scaling curves of **Average Betweenness Centrality** for the four ENMs.*

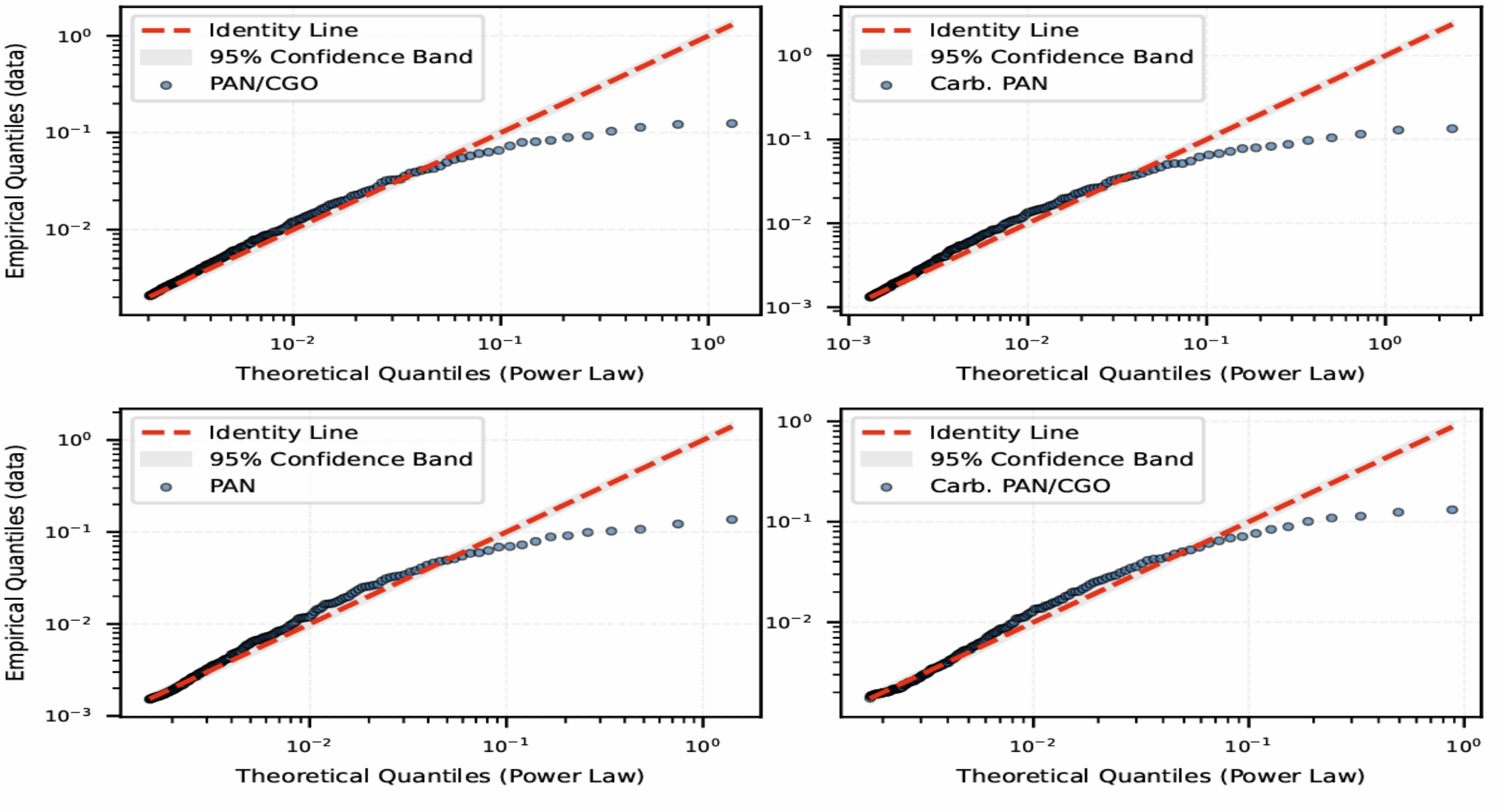

***Figure S34**. Log Q–Q plots for the **Power Law distribution** fitted to the scaling curves of **Average Eigenvector Centrality** for the four ENMs.*

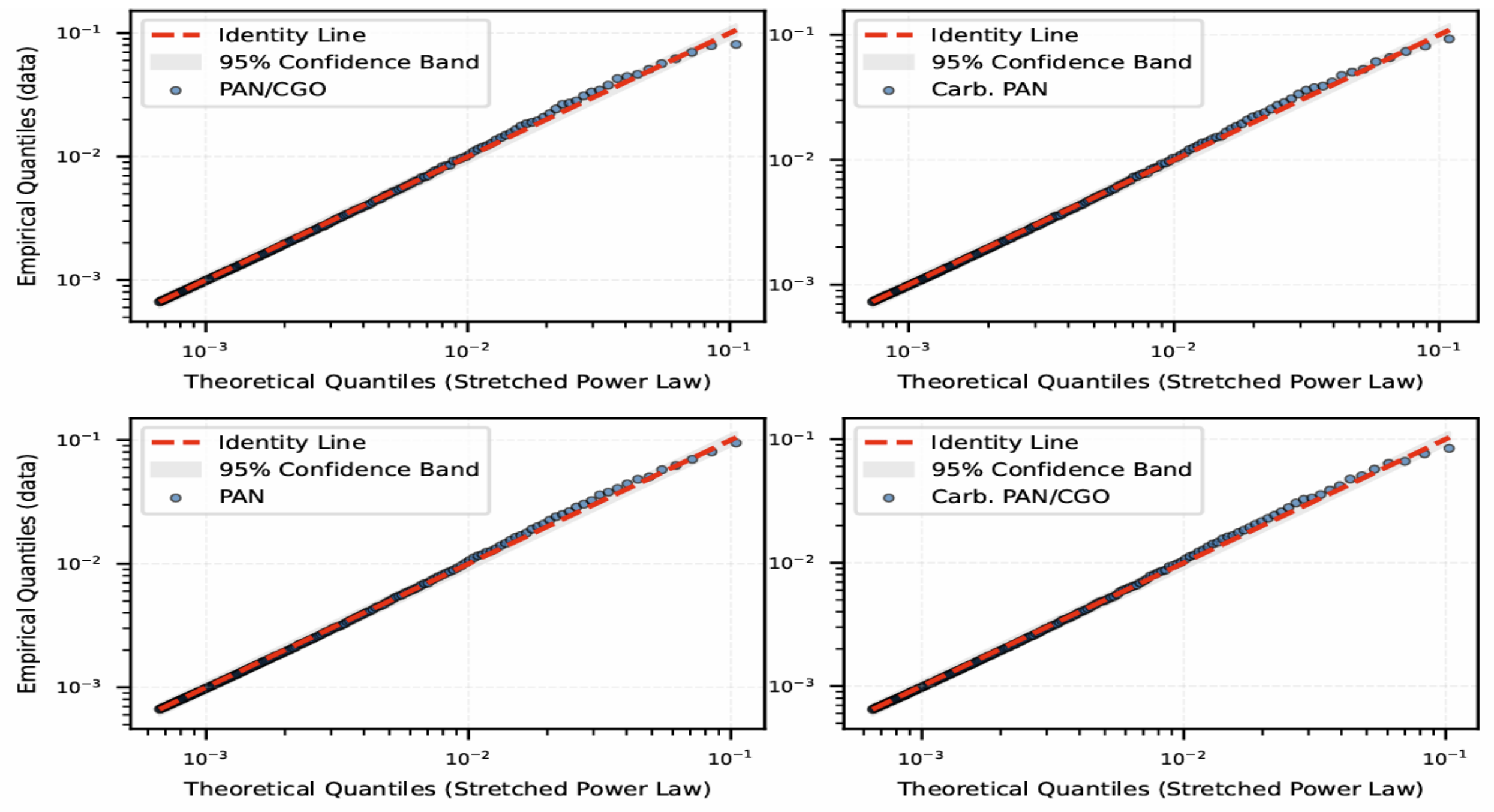

***Figure S35*** *Log Q–Q plots for the* ***Power Law w. Stretched Exponential distribution*** *fitted to the scaling curves of* ***Graph Density*** *for the four ENMs.*

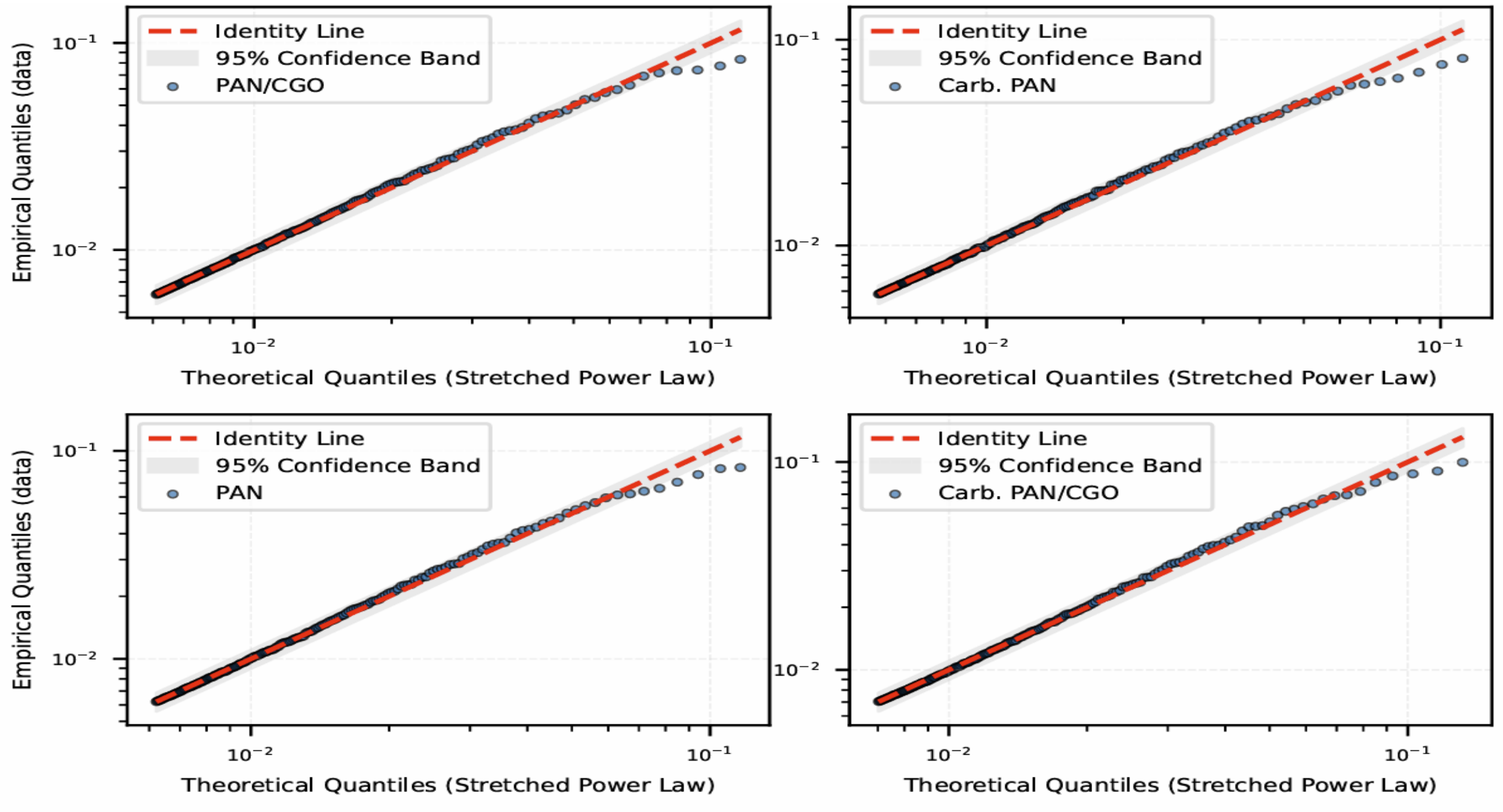

***Figure S36**. Log Q–Q plots for the **Power Law w. Stretched Exponential distribution** fitted to the scaling curves of **Average Betweenness Centrality** for the four ENMs.*

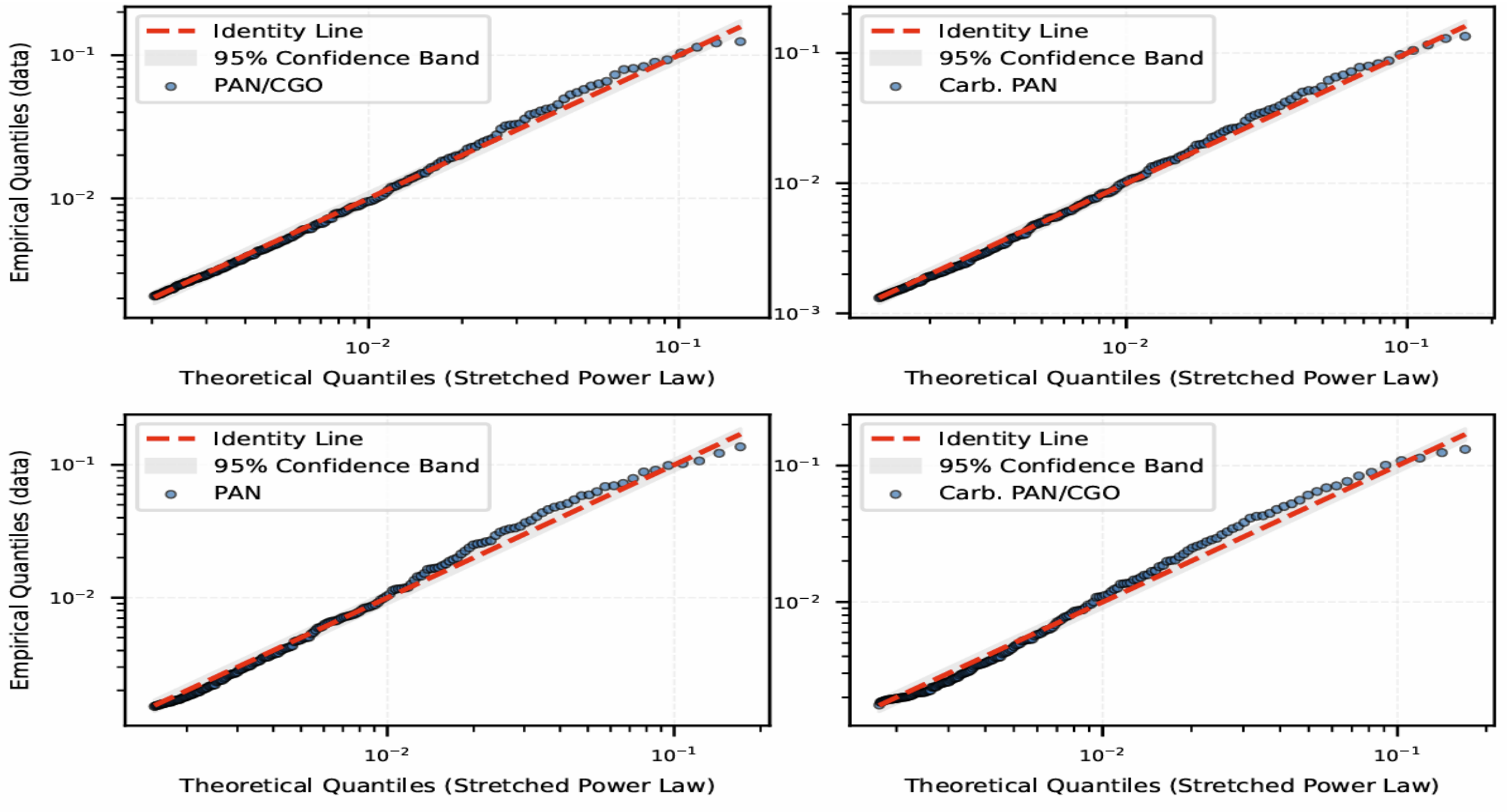

***Figure S37**. Log Q–Q plots for the **Power Law w. Stretched Exponential distribution** fitted to the scaling curves of **Average Eigenvector Centrality** for the four ENMs.*

# Supplementary Text 5: Conditional curve fits based on Node Count

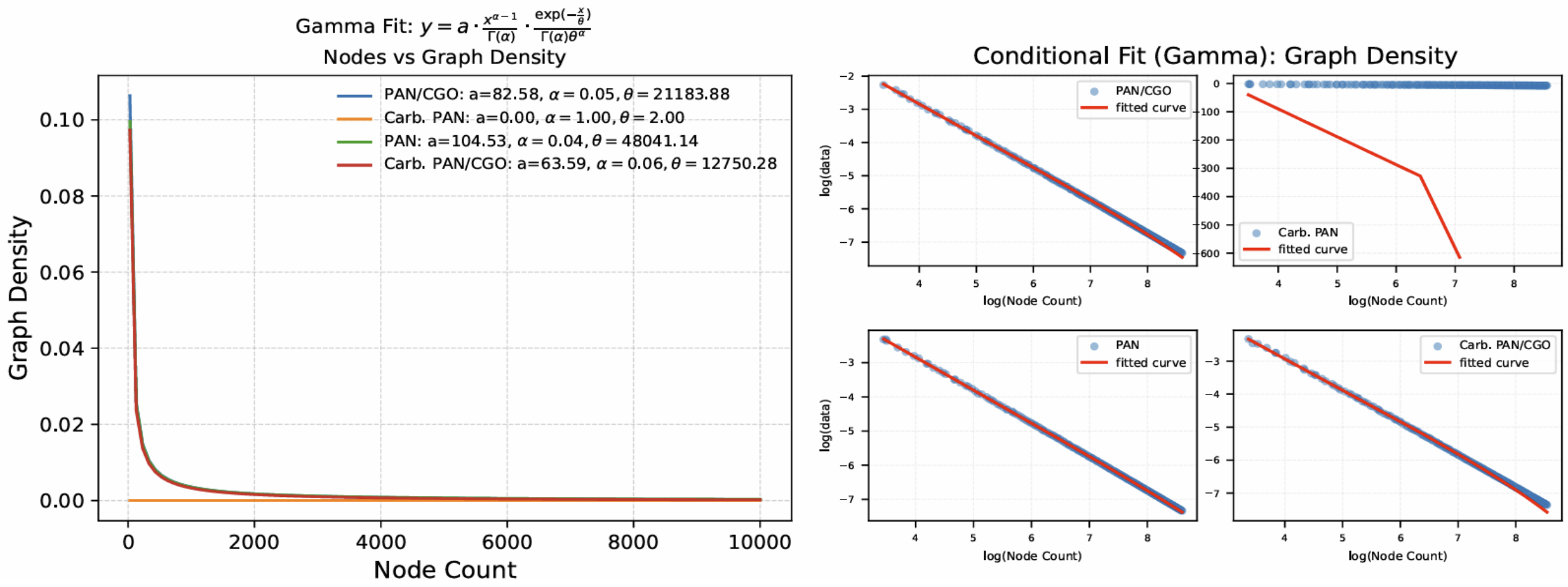

***Figure S38**. **Conditional Gamma distribution** fit of Node Count versus Graph Density (GD) for the four ENMs: Generated conditional curves based on the **estimated parameters** and, Log-scale Q–Q plot of Node Count versus GD.*

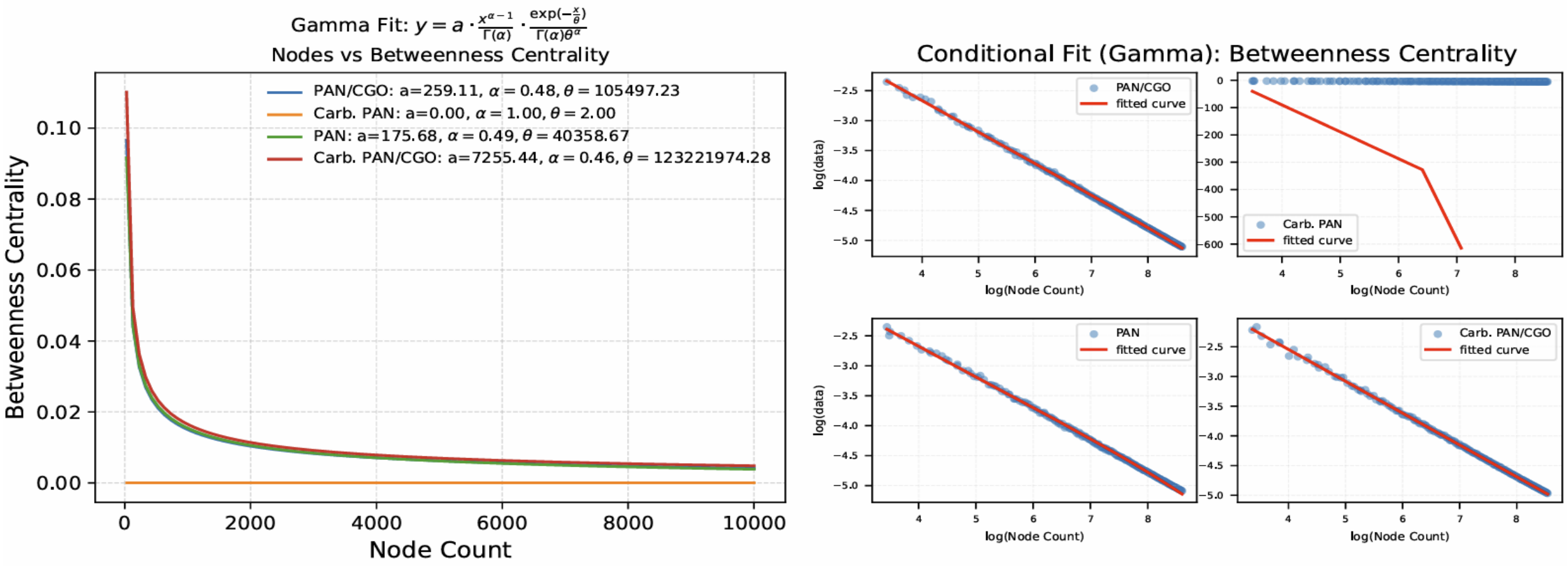

***Figure S39**. **Conditional Gamma distribution** fit of Node Count versus Betweenness Centrality ($BC_{avg}$) for the four ENMs: Generated conditional curves based on the **estimated parameters** and, Log-scale Q–Q plot of Node Count versus $BC_{avg}$.*

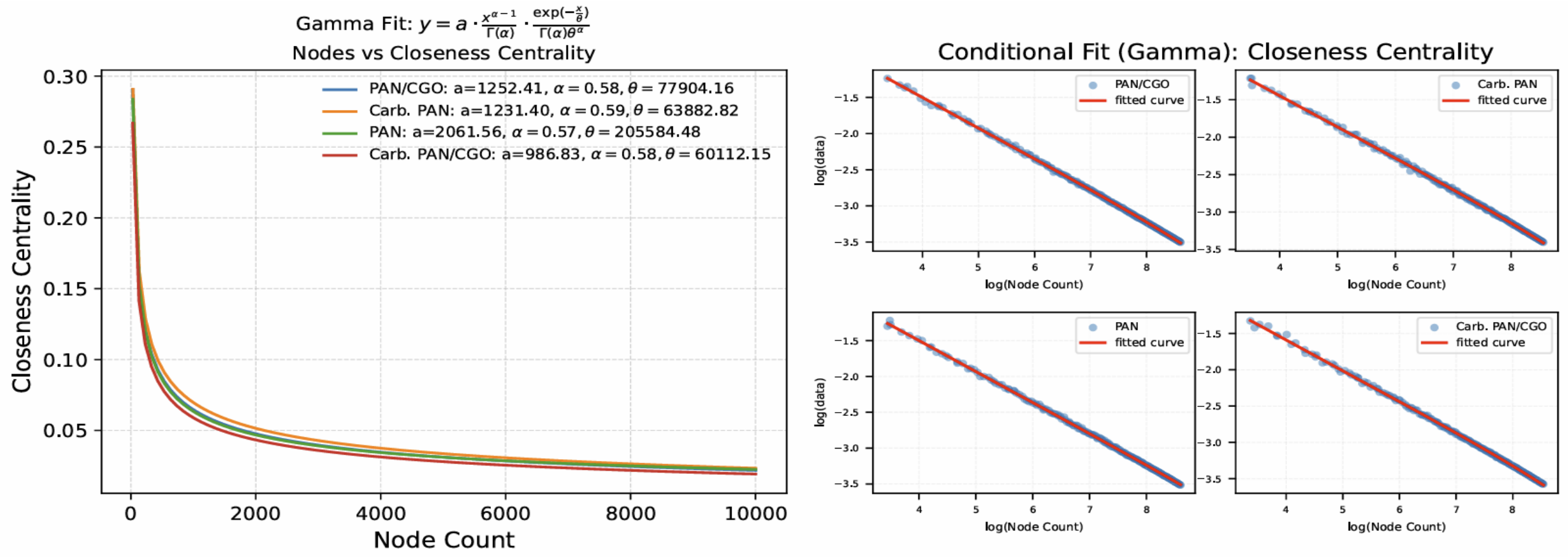

***Figure S40**. **Conditional Gamma distribution** fit of Node Count versus Closeness Centrality ($CC_{avg}$) for the four ENMs: Generated conditional curves based on the **estimated parameters** and, Log-scale Q–Q plot of Node Count versus $CC_{avg}$.*

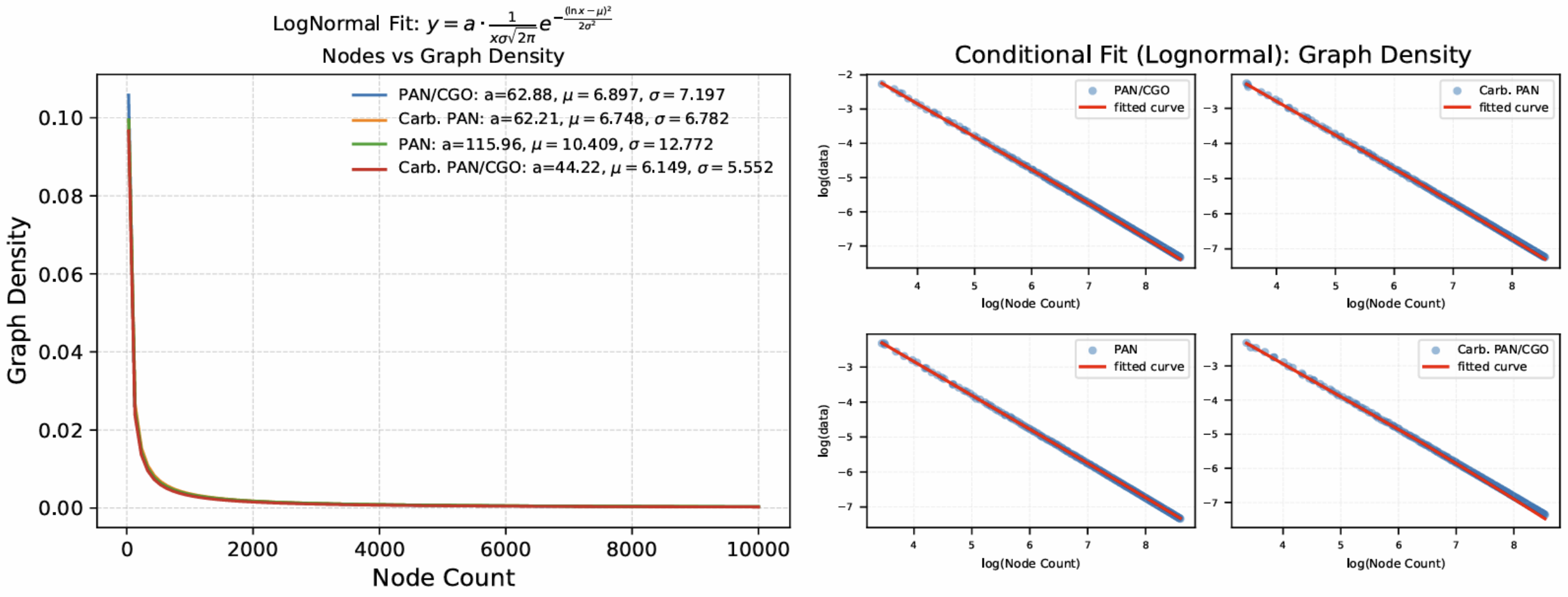

***Figure S41**. **Conditional Log Normal distribution** fit of Node Count versus Graph Density (GD) for the four ENMs: Generated conditional curves based on the **estimated parameters** and, Log-scale Q–Q plot of Node Count versus GD.*

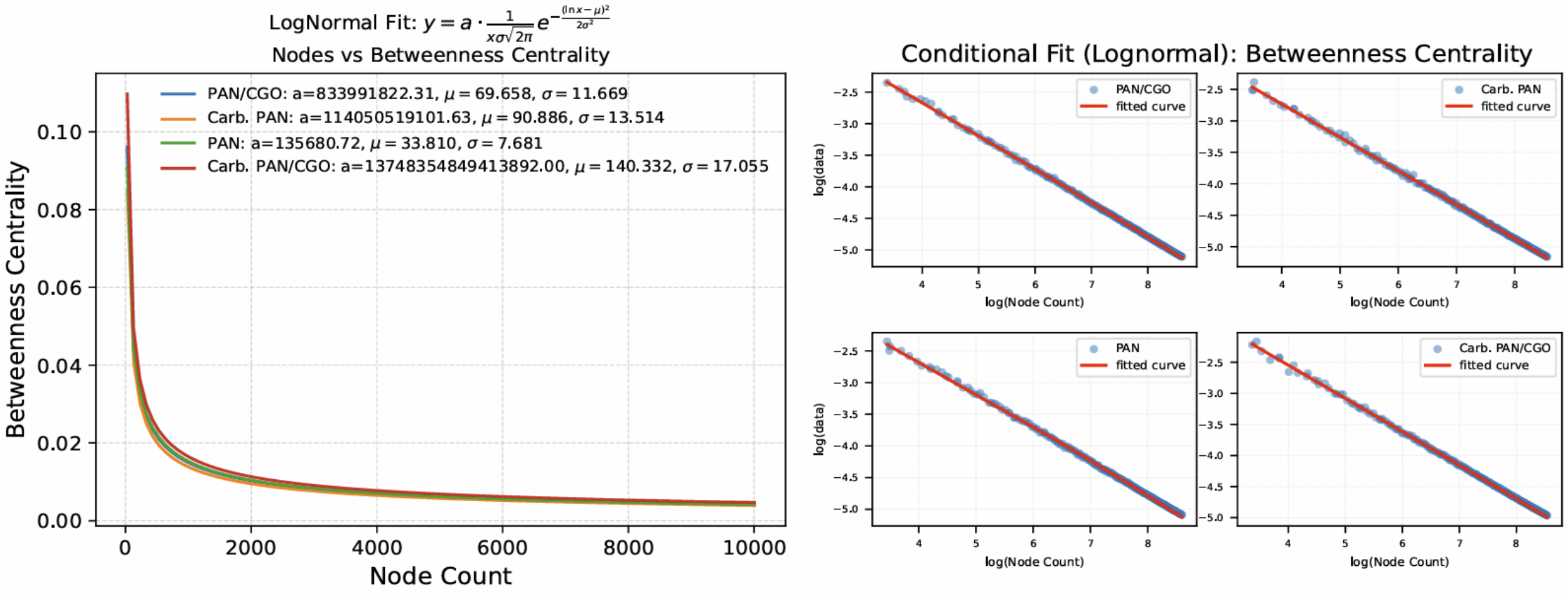

***Figure S42**. **Conditional Log Normal distribution** fit of Node Count versus Betweenness Centrality ($BC_{avg}$) for the four ENMs: Generated conditional curves based on the **estimated parameters** and, Log-scale Q–Q plot of Node Count versus $BC_{avg}$.*

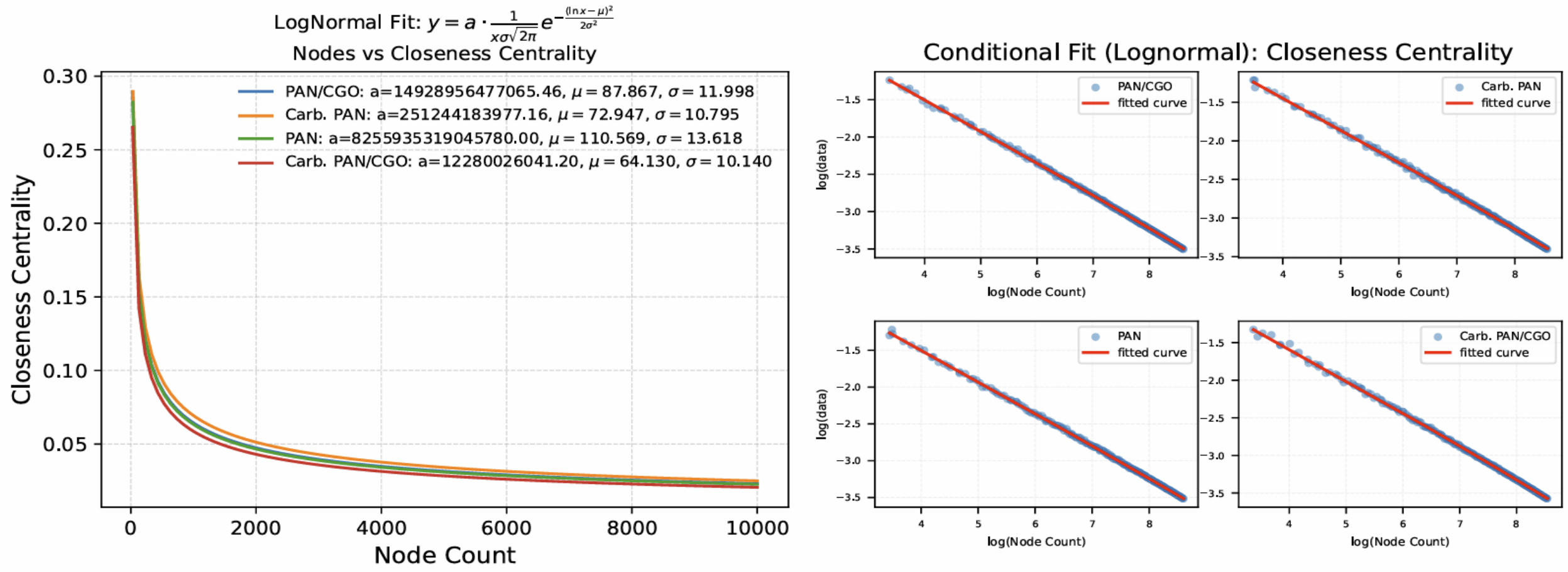

***Figure S43**. **Conditional Log Normal distribution** fit of Node Count versus Closeness Centrality ($CC_{avg}$) for the four ENMs: Generated conditional curves based on the **estimated parameters** and, Log-scale Q–Q plot of Node Count versus $CC_{avg}$.*

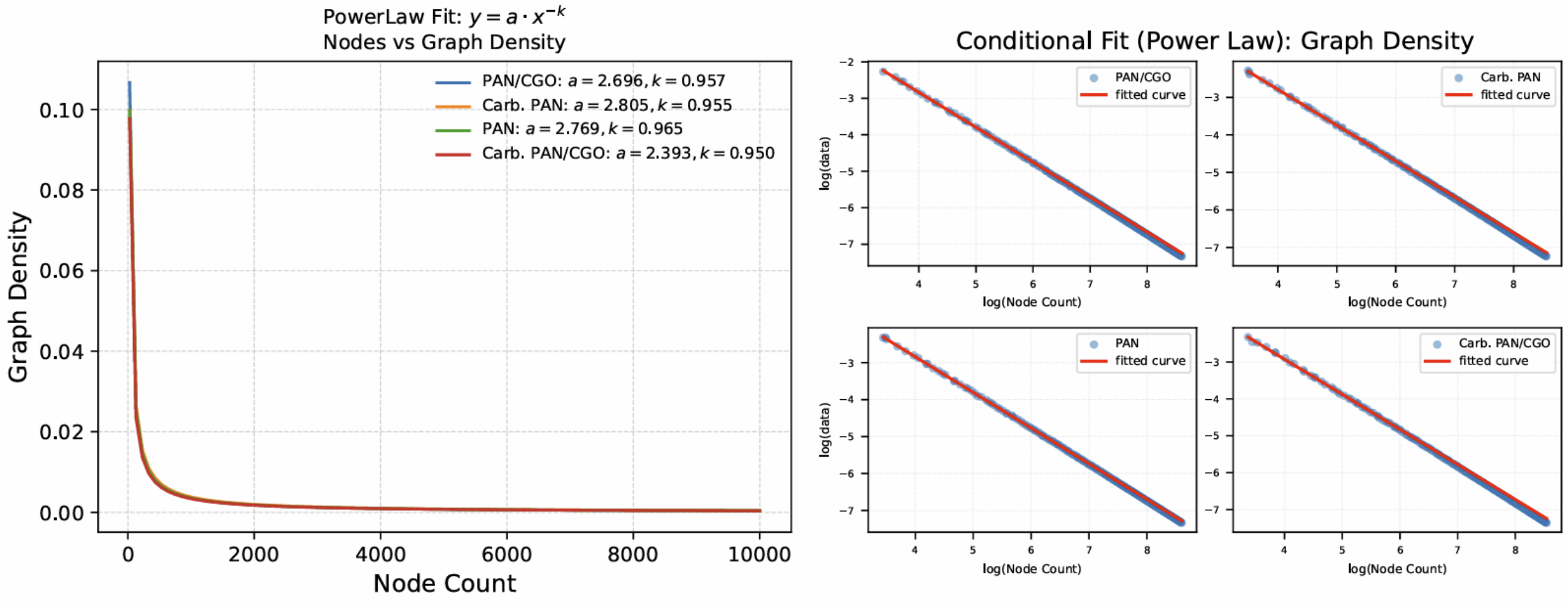

***Figure S44**. **Conditional Power Law distribution** fit of Node Count versus Graph Density (GD) for the four ENMs: Generated conditional curves based on the **estimated parameters** and, Log-scale Q–Q plot of Node Count versus GD.*

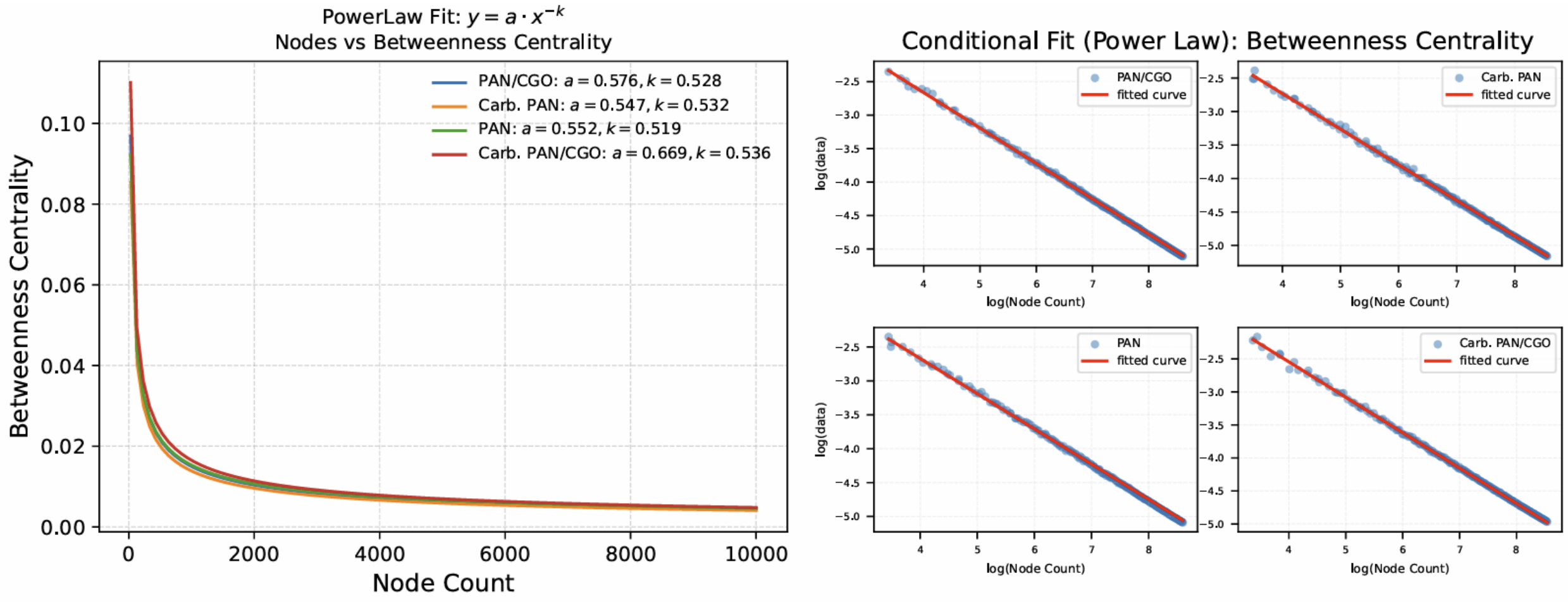

***Figure S45**. **Conditional Power Law distribution** fit of Node Count versus Betweenness Centrality ($BC_{avg}$) for the four ENMs: Generated conditional curves based on the **estimated parameters** and, Log-scale Q–Q plot of Node Count versus $BC_{avg}$.*

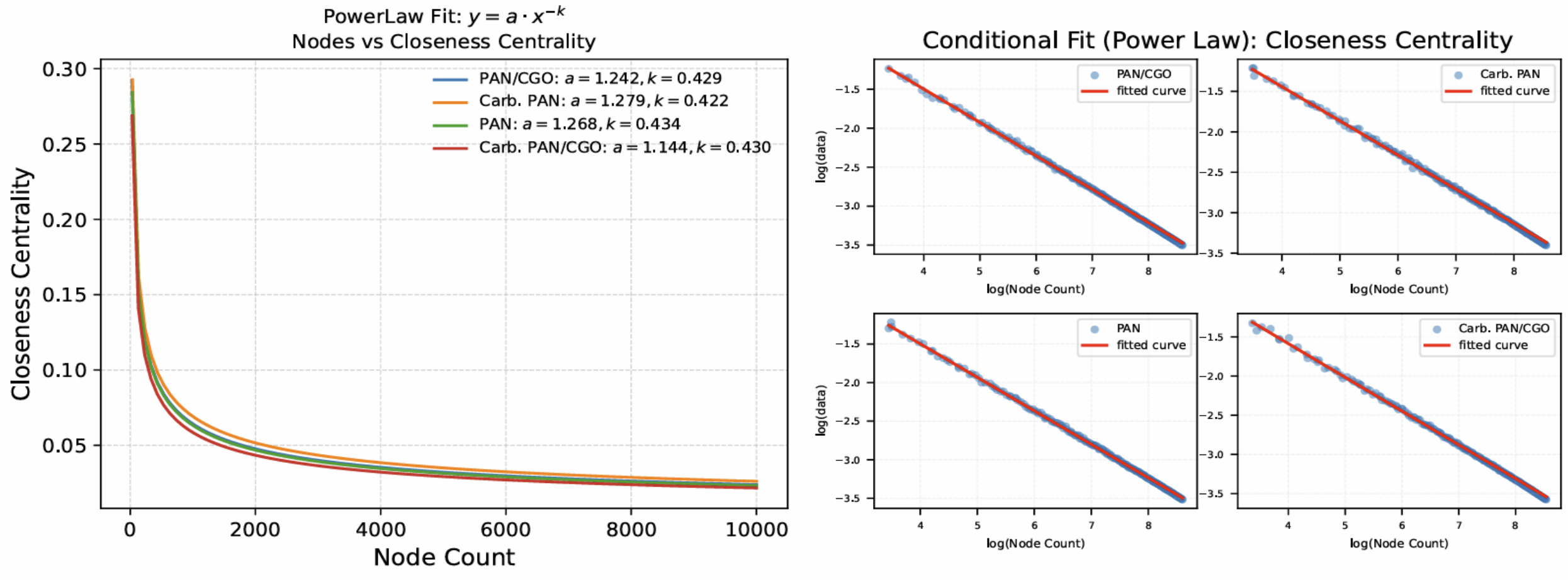

***Figure S46**. **Conditional Power Law distribution** fit of Node Count versus Closeness Centrality ($CC_{avg}$) for the four ENMs: Generated conditional curves based on the **estimated parameters** and, Log-scale Q–Q plot of Node Count versus $CC_{avg}$.*

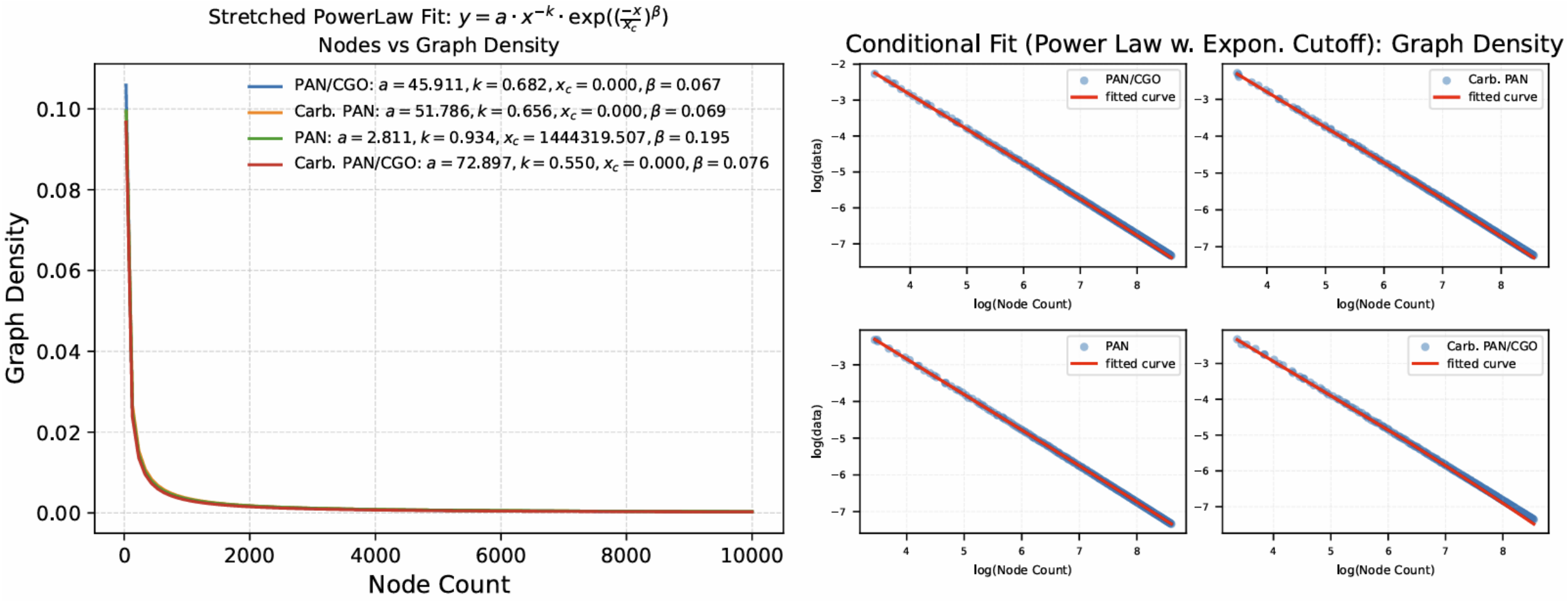

***Figure S47**. **Conditional Stretched Power Law distribution** fit of Node Count versus Graph Density (GD) for the four ENMs: Generated conditional curves based on the **estimated parameters** and, Log-scale Q–Q plot of Node Count versus GD.*

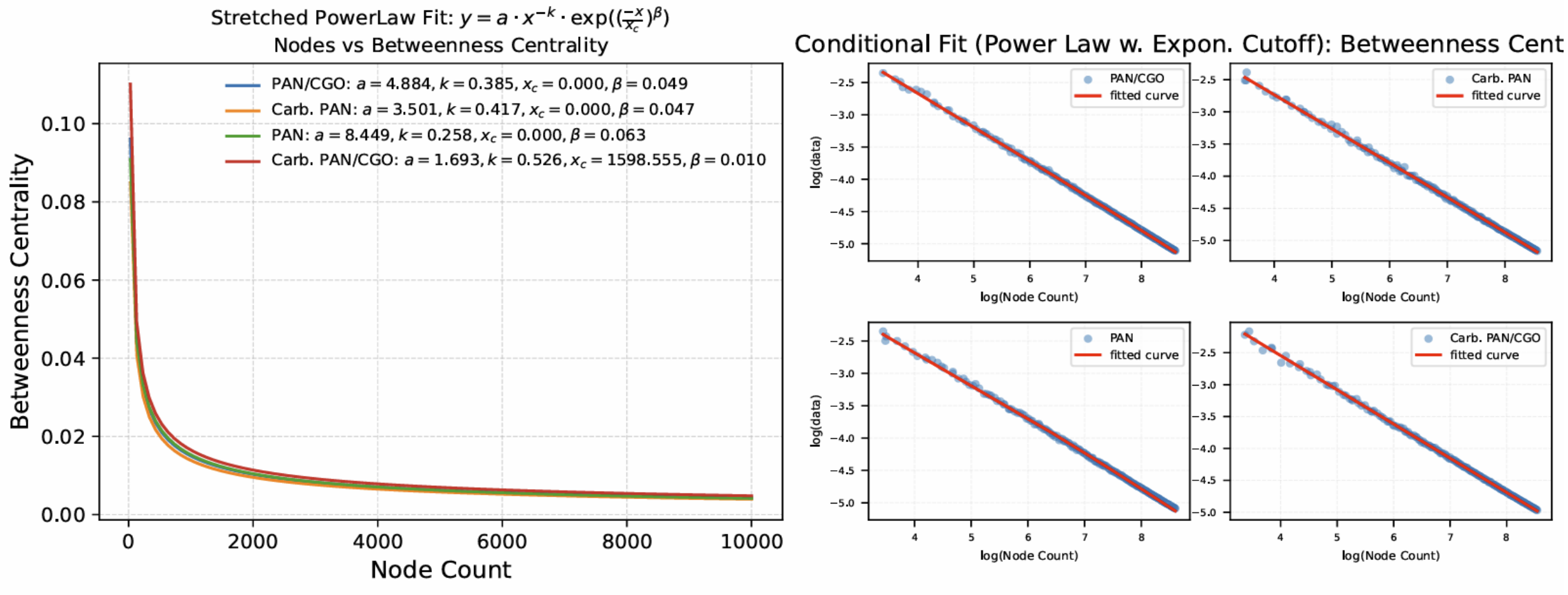

***Figure S48**. **Conditional Stretched Power Law distribution** fit of Node Count versus Betweenness Centrality ($BC_{avg}$) for the four ENMs: Generated conditional curves based on the **estimated parameters** and, Log-scale Q–Q plot of Node Count versus $BC_{avg}$.*

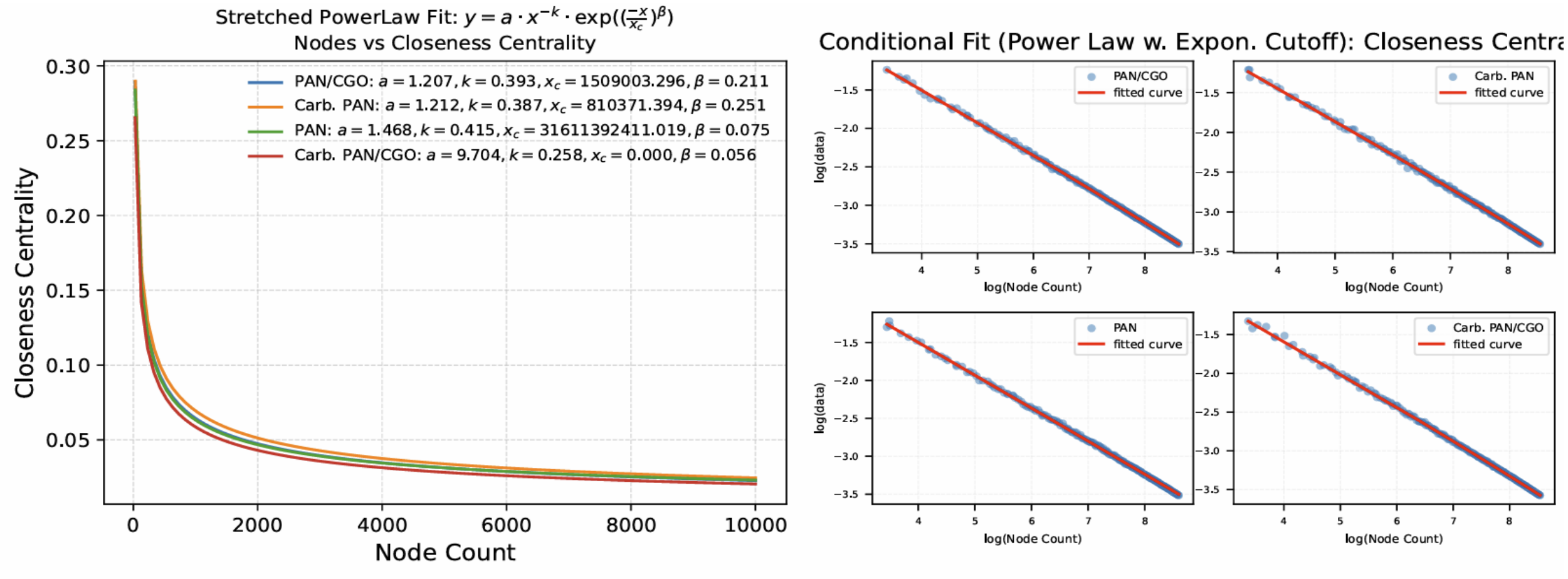

***Figure S49**. **Conditional Stretched Power Law distribution** fit of Node Count versus Closeness Centrality ($CC_{avg}$) for the four ENMs: Generated conditional curves based on the **estimated parameters** and, Log-scale Q–Q plot of Node Count versus $CC_{avg}$.*

# Supplementary Text 6: Kolmogorov–Smirnov Test

To identify which statistical model best fits the scaling curves, we performed Kolmogorov–Smirnov (KS) goodness-of-fit test[7]. The KS test returns a $p$-value quantifying the plausibility of each hypothesis ($p \leq 0.1$ indicates that the distribution is not a statistically adequate fit)[8]. The resulting $p$-values summarized in **Tables Table *S1*—Table *S3*** below.

Scaling behavior of the GT descriptors was extracted from high-resolution SEM images that were segmented into square kernels of varying sizes. For each kernel size $N_i$, $x$ image patches were randomly sampled to enable analysis across multiple spatial resolutions. Each patch was skeletonized and converted into a mini-graph using the StructuralGT framework[9], capturing the fiber network as nodes and edges. For every mini-graph, we computed the following descriptors: *Average Betweenness Centrality, Average Closeness Centrality, Average Eigenvector Centrality, Graph Density, Node Count,* among others.

At each kernel size $N_i$, the resulting $x$ mini-graphs yield $x$ values for each descriptor, which are then averaged so that each $N_i$ corresponds to a single mean descriptor value. Multiscale GT analysis evaluates how these descriptors evolve as *Node Count* increases. We generated three scaling-curve datasets:

a) $N = 10, x = 10$ (yielding $n = 10$ averaged observations),

b) $N = 100, x = 10$ (yielding $n = 100$), and

c) $N = 200, x = 10$ (yielding $n = 200$).

For each $N_i$, 10 image patches produced 10 mini-graphs; descriptors were averaged and accompanied by standard deviation estimates, allowing statistical assessment of variability. Scaling-curve data were collected for *Average Betweenness Centrality, Average Closeness Centrality, Average Eigenvector Centrality,* and *Graph Density* for all four ENMs. Representative curves are provided in Supplementary Text 3: Scaling analysis error-bar plots.

At $n = 100$ (see **Table S1**) the *Gamma* distribution appears to be the best fit, showing higher $p$-values than the *Log-Normal, Exponential, Weibull,* and *Power-Law* statistical models. However, it is noteworthy that the *Log-Normal* and *Power-Law* distributions also yield $p$-values exceeding the 0.1 threshold, indicating that they could similarly provide statistically adequate fits.

At $n = 100$ (see **Table S2**), $\mathrm{BC_{avg}}$, and $\mathrm{EC_{avg}}$, follow *Log-Normal* distributions, while $\mathrm{CC_{avg}}$, follows a *Gamma* distribution, based on their higher $p$-values relative to other statistical models Notably, the *Power-Law* fits yielded $p$-values of 0 across all scaling curves, indicating that they cannot statistically provide adequate fits.

At $n = 200$ (see **Table S3**), the goodness-of-fit tests revealed that *Average Closeness Centrality* and *Average Eigenvector Centrality* follow *Gamma* distributions, while *Betweenness Centrality* follows a *Weibull* distribution, based on their higher $p$-values relative to other distributions. Given the adequately large sample size, we also evaluated additional models, including the *Inverse Gaussian* and *Generalized Pareto* distributions. The *Power-Law*, *Inverse Gaussian*, and *Exponential* distributions yielded $p$-values of 0 across all scaling curves, indicating that they cannot statistically provide adequate fits. The *Log-Normal* distribution produced $p$-values exceeding the 0.1 threshold, suggesting that it could also provide statistically acceptable fits. The *Generalized Pareto* distribution showed mixed results, with some $p$-values exceeding and others falling below the 0.1 threshold. Although not presented in **Table S3,** we also evaluated *Pareto-Lognormal* and *Truncated Power-Law* models, both of which yielded $p$-values of 0 across all scaling curves.

The goodness-of-fit test[7] applied across different sample sizes revealed two important findings: (1) the scaling curves appear to follow different distributions at different sample sizes, suggesting either an evolving distribution or a more complex classification problem; (2) goodness-of-fit tests alone tell only half the story—they identify candidate distributions that may fit the data, but they do not capture tail behavior or structural subtlety of the scaling curves.

For instance, as noted by[10] visual inspection and $p$-value tests may be misleading regarding the presence of true heavy-tail behavior in empirical data distributions[10] and, similarly, [11] observed that goodness-of-fit testing of heavy-tailed distributions often fails to fully describe the underlying distribution, particularly in the tail region. These limitations help explain why our scaling curves yield different distribution fits at different sample sizes.

***Table S1**. Goodness-of-fit test p-values for several statistical distributions applied to the scaling curves based on **10 data points** for the four electrospun nanofibrous membranes (ENMs). Rows highlighted in bold indicate the best-fitting distribution according to the p-value criterion ($p \leq 0.1$ denotes that the distribution is not a statistically adequate fit). The best fits are as follows: **Graph Density**, **Average Betweenness Centrality**, **Average Closeness Centrality** & **Average Eigenvector Centrality – Gamma distributions**.*

| **Graph Density** | | | | |
|---|---|---|---|---|
| | **PAN** | **Carb. PAN** | **PAN/CGO** | **Carb. PAN/CGO** |
| *Exponential* | 0.00 | 0.00 | 0.00 | 0.00 |
| *Weibull* | 0.16 | **0.48** | 0.37 | 0.12 |
| *Power Law* | 0.44 | 0.43 | 0.43 | 0.40 |
| *Log Normal* | 0.10 | 0.11 | 0.10 | 0.10 |
| ***Gamma*** | **0.90** | 0.04 | **0.92** | **0.94** |
| **Betweenness Centrality** | | | | |
| | **PAN** | **Carb. PAN** | **PAN/CGO** | **Carb. PAN/CGO** |
| *Exponential* | 0.00 | 0.00 | 0.00 | 0.00 |
| *Weibull* | 0.01 | 0.82 | 0.44 | 0.42 |
| *Power Law* | 0.29 | 0.26 | 0.28 | 0.29 |
| *Log Normal* | 0.11 | 0.11 | 0.12 | 0.12 |
| ***Gamma*** | **0.83** | **0.72** | **0.61** | **0.84** |
| **Closeness Centrality** | | | | |
| | **PAN** | **Carb. PAN** | **PAN/CGO** | **Carb. PAN/CGO** |
| *Exponential* | 0.00 | 0.00 | 0.00 | 0.00 |
| *Weibull* | 0.04 | 0.42 | 0.51 | 0.34 |
| *Power Law* | 0.22 | 0.21 | 0.21 | 0.22 |
| *Log Normal* | 0.15 | 0.14 | 0.15 | 0.14 |
| ***Gamma*** | **0.72** | **0.94** | **0.55** | **0.83** |
| **Eigenvector Centrality** | | | | |
| | **PAN** | **Carb. PAN** | **PAN/CGO** | **Carb. PAN/CGO** |
| *Exponential* | 0.00 | 0.00 | 0.00 | 0.00 |
| *Weibull* | 0.46 | 0.94 | 0.57 | 0.42 |
| *Power Law* | 0.40 | 0.38 | 0.36 | 0.45 |
| *Log Normal* | 0.12 | 0.13 | 0.11 | 0.12 |
| ***Gamma*** | **0.96** | **0.88** | **0.92** | **0.94** |

***Table S2.*** *Goodness-of-fit test p-values for several statistical distributions applied to the scaling curves based on* ***100 data points*** *for the four electrospun nanofibrous membranes (ENMs). Rows highlighted in bold indicate the best-fitting distribution according to the p-value criterion (*$p \leq 0.1$ *denotes that the distribution is not a statistically adequate fit). The best fits are as follows:* ***Graph Density, Average Betweenness Centrality*** *&* ***Average Eigenvector Centrality – Log-Normal distribution****, and* ***Average Closeness Centrality– Gamma distributions****.*

| **Graph Density** | | | | |
| --- | --- | --- | --- | --- |
| | **PAN** | **Carb. PAN** | **PAN/CGO** | **Carb. PAN/CGO** |
| *Exponential* | 0.00 | 0.00 | 0.00 | 0.00 |
| *Weibull* | 0.20 | 0.02 | 0.02 | 0.04 |
| *Power Law* | 0.00 | 0.00 | 0.00 | 0.00 |
| ***Log Normal*** | **1.00** | **1.00** | **1.00** | **1.00** |
| *Gamma* | 0.76 | 0.32 | 0.30 | 0.25 |
| **Betweenness Centrality** | | | | |
| | **PAN** | **Carb. PAN** | **PAN/CGO** | **Carb. PAN/CGO** |
| *Exponential* | 0.00 | 0.00 | 0.00 | 0.00 |
| *Weibull* | 0.74 | 0.64 | 0.79 | 0.67 |
| *Power Law* | 0.00 | 0.00 | 0.00 | 0.00 |
| ***Log Normal*** | **0.89** | **0.92** | **0.92** | **0.93** |
| *Gamma* | 0.59 | 0.27 | 0.48 | 0.80 |
| **Closeness Centrality** | | | | |
| | **PAN** | **Carb. PAN** | **PAN/CGO** | **Carb. PAN/CGO** |
| *Exponential* | 0.00 | 0.00 | 0.00 | 0.00 |
| *Weibull* | 0.92 | 0.05 | 0.57 | 0.72 |
| *Power Law* | 0.00 | 0.00 | 0.00 | 0.00 |
| *Log Normal* | 0.74 | 0.74 | 0.77 | 0.70 |
| ***Gamma*** | **0.71** | **0.89** | **0.82** | **0.81** |
| **Eigenvector Centrality** | | | | |
| | **PAN** | **Carb. PAN** | **PAN/CGO** | **Carb. PAN/CGO** |
| *Exponential* | 0.00 | 0.00 | 0.00 | 0.00 |
| *Weibull* | 0.09 | 0.02 | 0.18 | 0.24 |
| *Power Law* | 0.00 | 0.00 | 0.00 | 0.00 |
| ***Log Normal*** | **0.84** | **0.99** | **1.00** | **0.33** |
| *Gamma* | 0.43 | 0.41 | 0.29 | 0.47 |

***Table S3.*** *Goodness-of-fit test p-values for several statistical distributions applied to the scaling curves based on **200 data points** for the four electrospun nanofibrous membranes (ENMs). Rows highlighted in bold indicate the best-fitting distribution according to the p-value criterion ($p \leq 0.1$ denotes that the distribution is not a statistically adequate fit). The best fits are as follows: **Graph Density – Log-Normal**, **Average Betweenness Centrality – Weibull**, and **Average Closeness Centrality** & **Average Eigenvector Centrality – Gamma distributions**.*

| **Graph Density** | | | | |
| --- | --- | --- | --- | --- |
| | **PAN** | **Carb. PAN** | **PAN/CGO** | **Carb. PAN/CGO** |
| *Exponential* | 0.00 | 0.00 | 0.00 | 0.00 |
| *Inverse Gaussian* | 0.00 | 0.00 | 0.00 | 0.00 |
| *Weibull* | 0.09 | 0.79 | 0.01 | 0.01 |
| *Generalized Pareto* | 0.05 | 0.71 | 0.05 | 0.87 |
| *Power Law* | 0.00 | 0.00 | 0.00 | 0.00 |
| ***Log Normal*** | **1.00** | **1.00** | **0.99** | **1.00** |
| *Gamma* | 0.28 | 0.30 | 0.27 | 0.24 |
| **Betweenness Centrality** | | | | |
| *Exponential* | 0.00 | 0.00 | 0.00 | 0.00 |
| *Inverse Gaussian* | 0.00 | 0.00 | 0.00 | 0.00 |
| ***Weibull*** | **0.61** | **0.37** | **0.47** | **0.69** |
| *Generalized Pareto* | 0.05 | 0.41 | 0.11 | 0.00 |
| *Power Law* | 0.00 | 0.00 | 0.00 | 0.00 |
| *Log Normal* | 0.34 | 0.43 | 0.39 | 0.42 |
| *Gamma* | 0.50 | 0.53 | 0.41 | 0.44 |
| **Closeness Centrality** | | | | |
| *Exponential* | 0.00 | 0.00 | 0.00 | 0.00 |
| *Inverse Gaussian* | 0.00 | 0.00 | 0.00 | 0.00 |
| *Weibull* | 0.22 | 0.97 | 0.30 | 0.14 |
| *Generalized Pareto* | 0.00 | 0.65 | 0.67 | 0.63 |
| *Power Law* | 0.00 | 0.00 | 0.00 | 0.00 |
| *Log Normal* | 0.23 | 0.16 | 0.18 | 0.17 |
| ***Gamma*** | **0.30** | **0.14** | **0.65** | **0.83** |
| **Eigenvector Centrality** | | | | |
| *Exponential* | 0.00 | 0.00 | 0.00 | 0.00 |
| *Inverse Gaussian* | 0.00 | 0.00 | 0.00 | 0.00 |
| *Weibull* | 0.78 | 0.56 | 0.04 | 0.15 |
| *Generalized Pareto* | 0.02 | 0.23 | 0.70 | 0.02 |
| *Power Law* | 0.00 | 0.00 | 0.00 | 0.00 |
| *Log Normal* | 0.33 | 0.73 | 0.90 | 0.04 |
| ***Gamma*** | **0.42** | **0.34** | **0.38** | **0.32** |